\documentclass[journal]{IEEEtran}  

\usepackage{amsmath,amsfonts,amssymb}  
\usepackage{graphicx}  
\usepackage{cite}  
\usepackage{url}  
\usepackage{bm}  
\usepackage{algorithm}  
\usepackage{algorithmic}  
\usepackage{booktabs}  
\usepackage{multirow}  
\usepackage{makecell}  
\usepackage{cleveref}
\usepackage{xurl}
\crefname{section}{Section}{Sections}\Crefname{section}{Section}{Sections}
\crefname{subsection}{Section}{Sections}\Crefname{subsection}{Section}{Sections}
\crefname{subsubsection}{Section}{Sections}\Crefname{subsubsection}{Section}{Sections}
\crefname{figure}{Fig.}{Figs.}\Crefname{figure}{Fig.}{Figs.}
\crefname{table}{Table}{Tables}\Crefname{table}{Table}{Tables}

\usepackage{dsfont}  

\newcommand{\x}{\bm{x}}  
  
\newcommand{\C}{\bm{C}}  
\newcommand{\z}{\bm{z}}  
\newcommand{\p}{\bm{p}}  
  
\newcommand{\acorr}{\bm{r}}  
  
\newcommand{\W}{\mathit{W}}  
  
\newcommand{\argmax}{\operatorname{argmax}}  
  
\newcommand{\mode}{\operatorname{mode}}

\newcommand{\cosinesim}{\mathrm{sim}}  

\title{Cross-Dataset EEG Independent Component Classification Using Bag-of-Waves Features}  

\author{Carlos~H.~Mendoza-Cardenas, Austin~Meek, and Austin~J.~Brockmeier%
	\thanks{C.\ H.\ Mendoza-Cardenas is with Twitch Interactive Inc., San Francisco, CA, U.S., and with the Department of Electrical and Computer Engineering, University of Delaware, Newark, DE, U.S. Correspondence to \\ cmendoza@udel.edu.}%
	\thanks{A.\ Meek is with the Department of Computer and Information Sciences, University of Delaware, Newark, DE, U.S.}%
	\thanks{A.\ J.\ Brockmeier is with the Department of Electrical and Computer Engineering and the Department of Computer and Information Sciences, University of Delaware, Newark, DE, U.S.}%
}

\begin{document}  
	
	\maketitle  
	
	\begin{abstract}  
		Classifying independent components of electroencephalogram (EEG) enables  artifact removal and denoised brain signal analysis. Trained on a diversity of datasets with expert and crowd-sourced labels, ICLabel is the default tool for labeling independent components (ICs); however, ICLabel relies on an IC's spatial features (scalp map), and its temporal features are limited to the spectrum and autocorrelation. Here we explore using only temporal features that capture waveform morphology with classifiers trained on one dataset and a covariate shift correction to generalize across different recording conditions and equipment. We propose an interpretable Bag-of-Waves (BoWav) feature representation for robust cross-dataset IC classification, which captures waveform morphology through shift-invariant clustering. To adapt the source-trained feature weighting to a new dataset, we introduce an unsupervised, per-subject feature reweighting that matches the target feature statistics to the source. Our method achieves competitive performance with ICLabel on cross-dataset evaluation, even though the BoWav classifier is trained on a single dataset of 27 subjects, with expert labels for only 16\% of its ICs, and does not use the spatial topographic map features, demonstrating the potential of BoWav for EEG independent component labeling.
		
	\end{abstract}  
	
	\begin{IEEEkeywords}  
		EEG, independent component analysis, domain adaptation, optimal transport, machine learning  
	\end{IEEEkeywords}  
	
	\section{Introduction}  
	\label{sec:introduction}  
	
	Independent Component Analysis (ICA) decomposes multichannel EEG signals into statistically independent components, enabling separation of brain activity from artifacts~\cite{delorme_enhanced_2007,chaumon2015practical}. Automatic classification of the independent components (ICs) into categories such as brain, muscle, eye, and noise has received attention~\cite{winkler2011automatic,frolichClassificationIndependentComponents2015,Pion-Tonachini2019,mendoza-cardenasLabelingEEGComponents2023} due to the ability to accelerate clinical and research applications. However,  existing methods trained on limited datasets face challenges when applied across different datasets due to variations in recording equipment, electrode configurations, and environmental conditions. The popular ICLabel~\cite{Pion-Tonachini2019} approach was trained on a large dataset~\cite{pion2019iclabel} combining expert and crowd-sourced labels of independent components enabling general-purpose application. The ICLabel classifier uses three sets of features for classification: the topographic scalp map (spatial information depicting how an IC source distributes across the scalp), and the power spectral density (PSD) and autocorrelation sequence. While these features can efficiently summarize ICs, the time-domain waveform shape is an important feature of EEG time series~\cite{Cole2017} and has been largely unexplored in IC classification.
	

	This paper presents a comprehensive study of the Bag-of-Waves (BoWav) feature for automatic IC classification, an idea we previously introduced~\cite{mendoza-cardenasLabelingEEGComponents2023}. Analogous to the bag-of-words model in natural language processing and information retrieval, where a document is represented by the frequency of words present in it~\cite{salton1988term}, the BoWav is a vector of occurrence rates of prototypical waveforms learned from the time series of a set of ICs. While~\cite{mendoza-cardenasLabelingEEGComponents2023} provided preliminary evidence of within-dataset generalization for the BoWav on classifying three IC classes (brain, muscle, and eye), and subsequent work showed its ability to enable genotypic classification in mouse EEG~\cite{achuri_interpretable_2025}, here we show BoWav's ability to discriminate brain from non-brain components both within- and out-of-dataset. In particular, our contributions are (i) an unsupervised per-subject feature reweighting for transfer across datasets; (ii) evaluation on two held-out datasets that differ in montage, sampling rate, and recording locale (Europe versus U.S.); (iii) an analysis of performance versus prediction-window length; and (iv) SHAP-based analysis of the waveforms that drive the brain-class predictions. The code to reproduce our results is available at \url{https://github.com/cniel-ud/ICWaves}.

	\section{Related Work}
	\label{sec:related-work}
	
	\subsection{Automatic IC Classification}
	Many approaches for IC classification combine hand-crafted features with thresholds or shallow models. ADJUST~\cite{mognon2011adjust} pairs spatial and temporal
	features tuned to blinks, eye movements, and discontinuities.
	FASTER~\cite{nolan2010faster} flags outlier channels and components by
	statistical thresholding. MARA~\cite{winkler2011automatic} and
	IC\_MARC~\cite{frolichClassificationIndependentComponents2015} train classifiers on spatial, spectral, and temporal features, and Sai et al.~\cite{sai2018automated} classify
	artifacts with a support vector machine on wavelet-ICA features. Tamburro et al.~\cite{tamburro2018fingerprint}
	identify ocular, muscle, and cardiac components from a fingerprint of 14
	features, and SASICA~\cite{chaumon2015practical} gathers several of
	these detectors in one tool. Other methods rely on the scalp map alone.
	CORRMAP~\cite{viola2009corrmap} correlates each map with a user-defined
	template, and EyeCatch~\cite{bigdelyshamlo2013eyecatch} compares maps with a
	database of eye components mined from more than half a million ICs.
	
	Now, ICLabel~\cite{Pion-Tonachini2019} is the default choice due to its large-scale training and robust performance. It assigns probabilities over seven classes from the scalp topography, power spectral density, and autocorrelation. It was trained on 5,937 crowd-labeled
	ICs drawn from a pool of 6,352 recordings~\cite{Pion-Tonachini2019,pion2019iclabel}, and Python implementations are now
	available~\cite{Li2022,delorme2024iclabelpython}. More recent
	classifiers use deep networks, applying CNNs to scalp
	topographies~\cite{placidi2021fast} or an ensemble trained on long-term
	epilepsy recordings~\cite{lopes2022ensemble,Lopes2022}. For MEG,
	MEGnet~\cite{treacher2021megnet} classifies components from both the time
	course and the spatial map, but only for three artifact classes.
	
	Most of these methods depend on spatial information, spectral summaries, or both. Interpretable features that describe the shape of the IC waveform
	itself have received little attention. Our preliminary work introduced
	BoWav to fill this gap~\cite{mendoza-cardenasLabelingEEGComponents2023}. Trained on 27 subjects from a single dataset, it outperformed
	ICLabel in two of the three expert-labeled classes on held-out subjects. The
	present paper extends that work to classification across datasets.
	
	\subsection{Generalization Across Datasets}
	
	Many IC classifiers were trained on small private datasets of a few hundred
	ICs, each typically labeled by a single expert~\cite{soghoyan2021alice}.
	Winkler et al.~\cite{winkler2014robust} found that their artifact classifier improved its performance across EEG paradigms, but only after re-training with a smaller  electrode setup or dataset. Transfer to populations not represented in training has proved harder. The ICLabel authors report anecdotal underperformance on infant data~\cite{Pion-Tonachini2019}, pediatric and infant EEG have required retuned or retrained classifiers~\cite{leach2020adjusting,marriottharesign2021imara}, and in the ALICE study an eye-component classifier trained on one pediatric dataset performed at chance on a second (ROC-AUC 0.5) and poorly on adults (ROC-AUC 0.61) until it was retrained~\cite{soghoyan2021alice}. Recording conditions also
	change the decomposition itself. Channel count, movement, and high-pass
	filtering all affect ICA quality~\cite{klug2021identifying}, so a single
	source can produce ICs with different statistics in different datasets.
	
	These observations match the wider EEG literature, in which variability
	across subjects, sessions, and devices is a central obstacle to
	transfer~\cite{wu2022transfer,li2026crosssubject}. IC classification,
	however, is largely absent from those surveys. The closest prior work applies convolutional Monge mapping
	normalization (CMMN)~\cite{gnassounouConvolutionMongeMapping2023}, first
	proposed for learning on sleep data, to IC labeling. It normalizes target
	spectra to the source with one filter per subject~\cite{meek2025convolutional}. Our reweighting acts instead on waveform occurrence rates and
	requires no change to the source-trained classifier.
	
	\subsection{Waveform Dictionaries and Bag-of-Words Representations}
	
	Shift-invariant sparse coding represents a time series as a sparse
	combination of short kernels placed at arbitrary positions
	\cite{lewicki1999coding,smith2006efficient,grosse2007shift,ekanadham2011recovery}.
	Learning the kernels is the shift-invariant or convolutional dictionary
	learning problem~\cite{jost2005learning,mailhe2008shift,garciacardona2018convolutional}.
	Applied to neural recordings, these methods recover recurrent EEG
	waveforms~\cite{Brockmeier2016}, waveforms whose shape and timing vary across
	occurrences~\cite{principe2015representing,hitziger2017adaptive}, and artifact-robust or multivariate
	atoms from M/EEG, including non-sinusoidal mu
	rhythms~\cite{Jas2017,duprelatour2018multivariate}. This matters because
	waveform shape carries physiological information that spectral summaries
	miss~\cite{Cole2017,cole2017nonsinusoidal,cole2019cycle}. Shift-invariant
	clustering of time series, as in k-Shape~\cite{paparrizos2015kshape} and our
	earlier ECoG work~\cite{Mendoza-Cardenas2021}, offers a cheaper alternative
	to full sparse coding, with a cost per iteration that grows linearly with the
	number of windows, as in classical k-means. Representative waveforms can also be selected directly from the signal, but
	existing methods scale poorly or pursue a different goal.
	Snippet-Finder~\cite{imani2020introducing,gharghabi2020ultra} needs memory
	quadratic in the number of subsequences~\cite{mendozacardenas2026qsmp}, motif
	discovery~\cite{yeh2016matrix} ignores how much of the series a pattern
	covers, and shapelets~\cite{ye2009time} require predefined candidate
	waveforms~\cite{imani2020introducing}. Our recent method,
	QSMP~\cite{mendozacardenas2026qsmp}, reduces memory to linear while keeping
	quadratic time, and its modes are actual subsequences of the signal rather
	than averages. We use shift-invariant k-means here because its linear cost
	suits our training data of up to about 45 hours of IC activity per class.
	
	Turning learned patterns into features by counting them follows the
	bag-of-words model and its TF--IDF weighting in information retrieval
	\cite{sparckjones1972statistical,salton1988term,robertson2004understanding}. The same model was adapted
	to images as bags of visual words~\cite{sivic2003video,csurka2004visual}.
	For time series, SAX-VSM~\cite{senin2013saxvsm} builds TF--IDF-weighted bags
	of discretized patterns for each class.
	
	Bag-of-waves (BoWav) representations combine the two ideas. A dictionary of
	waveforms is learned from the signal, and the counts of matched waveforms
	serve as features. Cui et al.~\cite{cui2018learning} first proposed bag-of-wave
	features for EEG, learning class-specific codebooks with k-means to predict
	epileptic seizures. Our earlier contribution made the codebook learning invariant to local
	time shifts with shift-invariant k-means and applied it to preictal versus
	interictal ECoG~\cite{Mendoza-Cardenas2021}. We then used it to label EEG
	ICs~\cite{mendoza-cardenasLabelingEEGComponents2023}. BoWav has since been used to find interpretable EEG biomarkers in mouse models of neurological disease~\cite{achuri_interpretable_2025}, with a recent extension~\cite{papastathopoulos2026interpretable} to use atom-to-atom transitions ($n$-grams) and multichannel spatial atoms. Like our workshop paper, however, these studies do not test transfer between datasets,
	which we address here across datasets that differ in montage, sampling rate, and recording locale.
	
	\subsection{Unsupervised Domain Adaptation}
	
	Covariate shift describes a feature distribution change while the conditional distribution of the desired output (label or regression target) given the features remains fixed. The classical correction for covariate shift reweights training samples by the target-to-source density ratio
	\cite{shimodaira2000improving} when fitting the model. That ratio can be estimated by kernel mean
	matching~\cite{huang2006correcting} or by direct estimation
	\cite{sugiyama2008direct}. Other methods align feature distributions
	instead. Subspace alignment~\cite{fernando2013subspace} matches principal
	subspaces, CORAL~\cite{sun2016coral} matches second-order statistics, and
	AdaBN~\cite{li2018adabn} re-estimates normalization statistics on the target
	without retraining. Optimal transport maps samples or joint
	feature--label distributions between domains
	\cite{courty_optimal_2017,courty2017joint}. In EEG, unsupervised alignment is
	usually applied per subject or session to spatial covariance matrices,
	through Riemannian re-centering~\cite{zanini2018transfer}, Euclidean alignment~\cite{he2020euclidean}, or Riemannian Procrustes analysis
	\cite{rodrigues2019riemannian}, and Riemannian alignment has been extended to
	predictive shift across EEG datasets~\cite{mellotGeodesicOptimizationPredictive2024}.
	Deep and source-free domain adaptation have also been applied to EEG decoding
	across subjects and datasets~\cite{hangCrossSubjectEEGSignal2019,
		jimenez-guarnerosCustomDomainAdaptation2020,liuDomainAdaptationCrossSubject2021,
		imtiaz_towards_2025}.
	
	Our per-subject reweighting also matches second-order statistics, but does so under a binomial count model that ignores inter-feature covariance, operating in feature space while leaving the classifier and dictionaries unchanged. Unlike CORAL and AdaBN, it does not estimate target variances
	empirically. Instead, it derives them from a binomial count model and applies the scale of the resulting one-dimensional Gaussian
	optimal-transport map~\cite{dowson1982frechet,gelbrich1990formula}. Because BoWav features are computed per IC, the correction also does not
	depend on the electrode montage. Covariance-based EEG alignment methods, by
	contrast, operate on channel-space covariance matrices and therefore require a common set of channels, or an additional step that maps datasets with different montages onto one~\cite{rodrigues2021dimensionality,mellot2024physics}.
	
	\subsection{Learning from Noisy and Weak Labels}
	
	Training with imperfect labels is a form of weak
	supervision~\cite{zhou2018brief}; its effects, and the methods that address them, are well
	surveyed~\cite{frenay2014classification,song2023learning}. Many of these methods, such as loss correction~\cite{natarajan2013learning,patrini2017making,hendrycks2018using},
	assume that labels are flipped with probabilities that depend only on the
	true class. When the labels come from another model, however, its errors
	depend on the input itself, so the noise is instance-dependent~\cite{frenay2014classification,song2023learning}. Two
	settings fit this case more closely. In one, a small trusted set accompanies
	the noisy one and is used to clean the noisy labels~\cite{veit2017learning}
	or to learn per-example weights~\cite{ren2018learning}. In the other, a student model is trained on a separate teacher's
	predictions, as in knowledge distillation~\cite{hinton2015distilling} and
	Noisy Student Training~\cite{xie2020selftraining}.
	
	Our training data combine both settings. The ICLabel-assigned labels are a
	teacher's predictions, and that teacher was itself trained on noisy labels.
	Its training labels aggregate crowd annotations with
	CL-LDA~\cite{piontonachini2017crowd}, which, like the classical Dawid--Skene
	model~\cite{dawid1979maximum}, estimates a confusion matrix for each
	annotator and weights their votes accordingly, giving designated experts a
	stronger prior toward accuracy. The expert labels form the trusted subset.
	Rather than using them to clean labels or learn per-example weights, we
	up-weight all expert-labeled ICs in the training loss by a single factor,
	tuned as a hyperparameter during cross-validation.
	
	\section{Methods}  
	\label{sec:methods}  
	
	\subsection{Preprocessing and Data Preparation}  
	\label{subsec:preprocessing}  
	
	The preprocessing pipeline addresses the challenge of IC classification across seven categories defined by ICLabel: brain, muscle, eye, heart, line noise, channel noise, and other. Given the limited availability of expert annotations, we employ a weakly supervised learning framework that combines expert labels with ICLabel predictions.  
	
Let $\mathcal{D} = \{(\x_i, y_i)\}_{i=1}^N$ denote the complete dataset of $N$ independent components, where $\x_i \in \mathbb{R}^{n_i}$ represents the $i$-th IC time series of length $n_i$, and $y_i \in \mathcal{Y}$ is the corresponding class label from the set $\mathcal{Y} = \{\text{brain}, \text{muscle}, \text{eye}, \text{heart}, \text{line noise}, \text{channel noise}, \text{other}\}$. The dataset is partitioned into an expert-labeled subset $\mathcal{D}_{\text{exp}}=\{(\x_i, y_i):i\leq N_{\text{exp}}\}$ with $N_{\text{exp}}$ expert-annotated components and an automatically labeled subset $\mathcal{D}_{\text{auto}} = \{(\x_i, y_i) : i > N_{\text{exp}}\}$ with components labeled using ICLabel predictions.
	
	Each IC time series is segmented into non-overlapping windows to build the data used to learn the waveform dictionaries and the IC classifier. To address class imbalance and emphasize expert annotations during training, we apply sample weighting where expert-labeled components receive weight $w_{\text{exp}} \ge 1$, while automatically labeled components receive unit weight. This weighting strategy ensures that the limited expert knowledge is properly leveraged while still benefiting from the larger automatically labeled dataset.  
	
	\subsection{Shift-Invariant k-Means Algorithm}  
	\label{subsec:sikmeans}  
	
	The shift-invariant k-means algorithm \cite{Mendoza-Cardenas2021} learns class-specific dictionaries of prototypical waveforms (centroids) that capture recurring temporal patterns in IC time series. Given $M$ windows of length $L$, $\{\tilde{\x}_i\}_{i=1}^M$, the algorithm learns a dictionary $\C = [\bm{c}_1, \ldots, \bm{c}_K]^T \in \mathbb{R}^{K \times P}$ of $K$ waveforms of length $P < L$, by minimizing the reconstruction error while allowing for temporal shifts and amplitude scaling: 
	\begin{equation}  
		\min_{\C} \frac{1}{M}\sum_{i=1}^M \min_{\alpha,k,\tau} \|\alpha\W_\tau^P(\tilde{\x}_i) - \bm{c}_k\|_2^2, 
	\end{equation}  
	where $\alpha \in \mathbb{R}_{\geq 0}$ is the scaling factor,  $\W_\tau^P(\x) = [\x[\tau], \x[\tau+1], \ldots, \x[\tau+P-1]]^T \in \mathbb{R}^P$ extracts a $P$-length window starting at time $\tau$, $\tau \in \{0,\ldots,L-P\}$ is the temporal shift, and $k \in \{1,\ldots,K\}$ is the centroid index.  
	
	The algorithm alternates between three steps:  
	
	\textbf{Assignment Step:} Each window is assigned to the most similar centroid using cosine similarity:  
	\begin{equation}  
		(k_i, \tau_i) = \argmax_{k,\tau} \cosinesim(\W_\tau^P(\tilde{\x}_i), \bm{c}_k) , 
	\end{equation}  
	where $\cosinesim(\bm{a}, \bm{b}) = \frac{\langle \bm{a}, \bm{b} \rangle}{\|\bm{a}\|_2 \|\bm{b}\|_2}$ is the cosine similarity.  
	
	\textbf{Collection Step:} Windows assigned to each centroid are grouped:  
	\begin{equation}  
		\mathcal{I}_k = \{i \in \{1,\ldots,M\} : k_i = k\}  .
	\end{equation}  
	
	\textbf{Update Step:} Each centroid is updated as the average of assigned windows:  
	\begin{equation}  
		\bm{c}_k = \frac{1}{|\mathcal{I}_k|}\sum_{i \in \mathcal{I}_k} \W_{\tau_i}^P(\tilde{\x}_i)  .
	\end{equation}  
	
	The use of cosine similarity provides robustness to amplitude variations while preserving waveform morphology, making the algorithm particularly suitable for EEG signals with varying amplitudes across subjects and recording conditions.  
	
	\subsection{Bag-of-Waves Feature Extraction}  
	\label{subsec:bowav}  
	
	The Bag-of-Waves (BoWav) representation extends the bag-of-words paradigm to EEG time series analysis, capturing waveform morphology through occurrence statistics of learned prototypical patterns. For each of the $J$ IC classes, we learn a class-specific dictionary $\C_j = [\bm{c}_{1,j},\ldots,\bm{c}_{K,j}]^T \in \mathbb{R}^{K \times P}$ using the shift-invariant k-means algorithm.  
	
	A segment of an IC time series $\x$ is partitioned into $N_\text{win}$ non-overlapping windows of length $L$, $\{\tilde{\x}_i\}_{i=1}^{N_\text{win}}$. The BoWav feature extraction proceeds as follows:
	
	\textbf{Multi-Dictionary Assignment:} Each window is assigned to the best-matching waveform in each class dictionary:  
	\begin{equation}  
		(k_{i,j}, \tau_{i,j}) = \argmax_{k,\tau} \cosinesim(\W^P_\tau(\tilde{\x}_i), \bm{c}_{k,j}) , 
	\end{equation}  
	for $i \in \{1,\ldots,N_\text{win}\}$, $k \in \{1,\ldots,K\}$, and $j \in \{1,\ldots,J\}$.  
	
	\textbf{Count Aggregation and Normalization:} For each centroid $\bm{c}_{k,j}$, we compute occurrence counts:  
	\begin{equation}  
		z_{k,j} = \sum_{i=1}^{N_\text{win}} \mathds{1}(k_{i,j} = k)  ,
	\end{equation}  
	where $\mathds{1}(\cdot)$ is the indicator function. To handle varying segment lengths, counts are normalized by the number of windows per segment:  
	\begin{equation}  
		\hat{z}_{k,j} = \frac{z_{k,j}}{N_\text{win}}  ,
	\end{equation} The BoWav feature vector consists of normalized counts from all dictionaries:  
	\begin{equation}  
		\hat{\z}  = [\hat{z}_{1,1}, \ldots, \hat{z}_{K,1}, \hat{z}_{1,2}, \ldots, \hat{z}_{K,J}]^T \in [0,1]^{JK},
	\end{equation}  
	representing the fraction of windows assigned to each centroid.  
	
	\textbf{TF-IDF Weighting:} To downweight overly common  waveforms, we apply inverse `document' frequency (IDF) weighting~\cite{robertson2004understanding}:  
\begin{align}  
	\text{idf}_t &= \log\left(\frac{1 + N_{\text{seg}}}{1 + N_t}\right) + 1, \label{eq:idf} \\  
	\tilde{\z} &= \textbf{idf} \odot \hat{\z}  ,
	\label{eq:bowav-tfidf}  
\end{align}  
where  $N_\text{seg}$ is the total number of training  segments, $N_t$ is the number of training segments with waveform $t \in \{1, \ldots, JK\}$, and $\odot$ denotes element-wise product.  
	
	This representation captures temporal patterns beyond spectral content, providing interpretable features that align with clinical EEG analysis practices while maintaining computational efficiency for large-scale applications.  
	
	\subsection{Cross-Dataset Feature Reweighting}  
	\label{subsec:idf-calibration}  
	
	The inverse-document-frequency (IDF) weights in \eqref{eq:idf}  
	are estimated on the source dataset and encode how discriminative each  
	waveform is \emph{in the source domain}. A waveform that is rare in the  
	source receives a large weight; one that is common receives a small  
	weight. When the trained classifier is transferred to a target dataset  
	with different recording conditions, however, the occurrence statistics  
	of the learned waveforms shift, and a source-rare waveform may be common  
	in the target (or vice versa), resulting in lower  
	cross-dataset performance (\cref{subsec:idf-calibration-results}).  To handle covariate shift, we rescale  
	each BoWav feature of a target subject by $w_t = \sqrt{\rho_t}$, where $\rho_t$  
	is the ratio of its source to target occurrence rate. Since multiplying  
	$\hat{z}_t$ by $w_t$ is the same as scaling the source IDF weight, we fold it  
	into the stored IDF vector,  
	\begin{equation}  
		\text{idf}_t^{\,\text{rw}} = \sqrt{\rho_t} \cdot \text{idf}_t ,  
		\label{eq:calibrated-idf}  
	\end{equation}  
	and obtain the reweighted TF-IDF vector from \eqref{eq:bowav-tfidf} by  
	replacing $\mathrm{idf}_t$ with $\mathrm{idf}_t^{\,\mathrm{rw}}$. This acts on  
	the feature values, outside the logarithm that defines the IDF statistic. It  
	is computed per target subject from unlabeled recordings only, and leaves the  
	source classifier and dictionaries unchanged.  
	
	\textbf{Rate Ratio:} Within a segment, each window is assigned to exactly one of  
	the $K$ centroids of a class dictionary, so the count $z_t$ of centroid $t$ is  
	marginally $\mathrm{Binomial}(N_\text{win}, p(t))$, where $p(t)$ is the  
	probability that a window is assigned to centroid $t$. The BoWav feature  
	$\hat{z}_t = z_t / N_\text{win}$ thus has mean $p(t)$. We estimate  
	$p^{\mathrm{src}}(t)$ as the mean of $\hat{z}_t$ over all source training  
	segments, and $p^{\mathrm{tgt}}(t)$ as its mean over the full-length ICs of a  
	target subject. Then  
	\begin{equation}  
		\rho_t = \frac{p^{\mathrm{src}}(t)}{p^{\mathrm{tgt}}(t)},  
		\label{eq:rate-ratio}  
	\end{equation}  
	with $\rho_t = 1$ for features absent from the target  
	($p^{\mathrm{tgt}}(t) = 0$). It is large when a waveform is rare in the  
	target relative to the source, and small when it is common.  
	
	To understand the $\sqrt{\rho_t}$ term, we note that the binomial model gives the variance  
	\begin{equation}  
		\mathrm{Var}(\hat{z}_t) = \frac{p(t)\,\big(1 - p(t)\big)}{N_\text{win}}  
		\approx \frac{p(t)}{N_\text{win}} \propto p(t),  
		\label{eq:count-variance}  
	\end{equation}  
	where the approximation uses $p(t) \ll 1$, since each dictionary has $K = 128$ centroids. The variance is thus tied to the marginal  
	rate. Multiplying a feature by a constant $c$ scales its variance by $c^2$, so  
	$w_t = \sqrt{\rho_t}$ scales the target variance by exactly $\rho_t$ and  
	matches it to the source's:  
	\begin{equation}  
		\begin{split}  
			\mathrm{Var}\!\big(w_t\,\hat{z}_t^{\,\mathrm{tgt}}\big)  
			&= \rho_t\,\mathrm{Var}(\hat{z}_t^{\,\mathrm{tgt}})  
			\propto \rho_t\,p^{\mathrm{tgt}}(t) \\  
			&= p^{\mathrm{src}}(t)  
			\propto \mathrm{Var}(\hat{z}_t^{\,\mathrm{src}}).  
		\end{split}  
		\label{eq:var-match}  
	\end{equation}  
	Equivalently, under a Gaussian approximation of each feature, $w_t$ is the
	slope of the one-dimensional optimal-transport map from the target to the
	source distribution, $x \mapsto p^{\mathrm{src}}(t) + \sqrt{\rho_t}\,
	\big(x - p^{\mathrm{tgt}}(t)\big)$~\cite{dowson1982frechet,gelbrich1990formula};
	we keep only its multiplicative part so that it can be folded into the IDF
	weights. 
	
	\subsection{PSD and Autocorrelation Features}  
	\label{subsec:psd_autocorr}  
	
	As a baseline for comparison with the BoWav representation, we implement a feature set based on Power Spectral Density (PSD) and autocorrelation, inspired by the ICLabel methodology. For each IC time series segment, we compute two complementary feature vectors.  
	
	\textbf{Power Spectral Density (PSD):} The PSD feature, $\p \in \mathbb{R}^{100}$, is calculated using a variation of Welch's method that employs the median instead of the mean across spectral estimates from overlapping windows. This enhances robustness to transient artifacts. The resulting spectrum, representing frequencies up to 100 Hz, is post-processed with line noise correction at 50 Hz and 60 Hz. Finally, to ensure scale-invariance, the vector is min-max scaled to the range $[-0.99, 0.99]$. In contrast to the original ICLabel implementation, which divides the log-scale PSD by its maximum absolute value, min-max scaling is invariant to both the offset and the scale of the log-PSD\footnote{In preliminary experiments with a random forest, min-max normalization improved the Brain F1 on Cue by 0.06--0.09, at the cost of up to 0.03 on the Emotion Study.}.  
	
	\textbf{Autocorrelation:} The autocorrelation feature, $\acorr \in \mathbb{R}^{100}$, is derived by first computing the average power spectrum over overlapping 3-second windows within the segment. The autocorrelation sequence is then obtained via the inverse Fast Fourier Transform (IFFT) of this average spectrum, truncated to the first second, normalized by its zero-lag value, resampled to 100 Hz, and scaled by 0.99. The zero-lag value is subsequently removed to yield the final feature vector $\acorr$.  
	
	The complete feature vector for the segment is the concatenation of the processed PSD and autocorrelation vectors:  
	\begin{equation}  
		\tilde{\z}_{\text{psd-acorr}} = [\p^T, \acorr^T]^T \in \mathbb{R}^{200}.
	\end{equation}  
	This representation captures the primary spectral and temporal correlation characteristics of the IC, providing a strong baseline against which the proposed BoWav features are evaluated.  
	
	\subsection{Classification and Evaluation Framework}  
	\label{subsec:classification}  
	
	We use a leave-one-subject-out cross-validation strategy to find the best hyperparameters for the classifier. Within each fold of this process, a model is trained using all ICs from the training subjects, which includes a mix of expert-annotated and automatically labeled data. To get a reliable validation score for that set of hyperparameters, we evaluate its performance exclusively on the ICs with expert-annotated labels from the single held-out subject. The hyperparameters that achieve the best average validation score across all folds are then selected to train the final model.  
	
	Since we want to learn a classifier that can be used to make predictions on the first minutes of an IC, we train on feature vectors extracted from IC segments of length $l_{\text{train}}$, but for validation we generate predictions on longer segments of length $l_{\text{val}} \ge l_{\text{train}}$. To achieve this, we explore two aggregation strategies. Let an IC be divided into consecutive short segments of length $l_{\text{train}}$, and let $N_{\text{agg}} = \lfloor l_{\text{val}} / l_{\text{train}} \rfloor$ be the number of short segments that make up a long validation segment. 
	
	\textbf{Input Aggregation (Count Pooling):} In this approach, we aggregate the input segments before computing a single feature vector. For BoWav features, this is equivalent to summing the unnormalized count vectors from each of the $N_{\text{agg}}$ short segments before applying the final normalization. The aggregated feature vector $\z_j^{\text{agg}}$ for the $j$-th validation segment is then used to make a single prediction.  
	
	\textbf{Prediction Aggregation (Majority Vote):} Alternatively, we compute predictions for each of the $N_{\text{agg}}$ short segments and then aggregate the outputs. The final class label $\hat{y}_j$ for the $j$-th validation segment is determined by a majority vote over the individual predictions:  
	\begin{equation}  
		\hat{y}_j = \mode\bigl(\mathcal{C}(\z_{(j-1)N_{\text{agg}}+1}), \dots, \mathcal{C}(\z_{jN_{\text{agg}}})\bigr),  
	\end{equation}  
	where $\mathcal{C}(\cdot)$ returns the class label predicted by the trained classifier, $\z_i$ is the feature vector of the $i$-th short segment, and ties are broken in favor of the Brain class.  
	
	We use the F1 score for the brain class for validation and as our primary evaluation metric:  
	\begin{equation}  
		\mathrm{F1}_{\text{brain}} = \frac{2 \cdot \text{Precision}_{\text{brain}} \cdot \text{Recall}_{\text{brain}}}{\text{Precision}_{\text{brain}} + \text{Recall}_{\text{brain}}}.  
	\end{equation}  
	
	The Brain F1 balances recall (the fraction of brain ICs labeled Brain) and precision (the fraction of ICs labeled Brain that are brain), so it penalizes both discarding brain components and retaining artifacts for downstream analysis.
	
	\subsection{Feature Importance Analysis}  
	\label{subsec:feature-importance}  
	
	To identify which waveforms drive a classifier's Brain predictions, we compute SHAP values~\cite{lundberg2020local} for the Brain class of a trained BoWav classifier (logistic regression or random forest, cross-validated with $l_\text{val}=5$ or $50$~minutes) evaluated on a dataset. Each of the $JK = 7 \times 128$ features corresponds to one centroid of one class-specific codebook, so every SHAP value can be traced back to a waveform.  
	
	\textbf{SHAP Computation:} We use the interventional TreeSHAP explainer for the random forest and the linear explainer for the logistic regression. Both estimate each feature's contribution to the Brain-class output relative to a background distribution. The background set consists of 100 segments sampled uniformly at random from the source (Emotion Study) training segments, scaled with the IDF scaler learned during training. The explained set consists of 1,000 segments sampled uniformly at random from the 5-minute segments of the evaluation dataset, scaled with the IDF-reweighted scaler (\cref{subsec:idf-calibration}) when the dataset differs from the source; for this analysis, the reweighting is estimated once on all ICs of the evaluation dataset, rather than per subject. SHAP values are in units of probability for the random forest, and in logit units for the logistic regression. Classifiers validated on 50-minute segments aggregate their predictions by majority vote; for these, the explained model is the underlying classifier that predicts on each 5-minute segment, not the aggregated decision.  
	
	\textbf{Centroid Selection:} Let $\phi_{n,t}$ be the SHAP value of feature $t$ for sample $n$, $\bar{\phi}_t$ its mean over the explained samples in which centroid $t$ is present ($\hat{z}_{n,t} > 0$), and $b_n = \mathds{1}[y_n = \text{brain}]$. We split centroids by the sign of $\bar{\phi}_t$:  
	\begin{itemize}  
		\item \textbf{SHAP-positive centroids} ($\bar{\phi}_t \ge 0$): on average, the presence of the centroid pushes the prediction towards Brain.  
		\item \textbf{SHAP-negative centroids} ($\bar{\phi}_t < 0$): on average, the presence of the centroid pushes the prediction away from Brain.  
	\end{itemize}  
	Centroids that are never present in the explained set are excluded. Within each group, we rank centroids by the covariance $c_t = \mathrm{Cov}(\phi_{\cdot,t}, b)$ between their SHAP values and the brain indicator, largest first. Since $b$ is binary, $c_t \approx p(1-p)\,(\mu_t^{\text{brain}} - \mu_t^{\text{other}})$, where $p$ is the fraction of Brain segments and $\mu_t^{\text{brain}}, \mu_t^{\text{other}}$ are the mean SHAP values of feature $t$ on Brain and non-Brain segments. A positive $c_t$ thus means that the centroid's contribution follows the true label (it is larger on Brain segments than on the rest). 
	
	
	\textbf{Example Windows:} To illustrate what each centroid matches in the data, we also draw example windows. For each dataset, we choose one test subject at random (among those with both a brain and a non-brain expert-annotated IC), shared by all figures of the dataset. For each centroid, we draw at random one window of the subject's annotated ICs that was assigned to that centroid by the shift-invariant assignment (\cref{subsec:bowav}), separately for brain and non-brain ICs. For EPIC, the ``subject'' is a ten-minute EEG segment, which has its own ICA decomposition and contains both brain and artifact ICs.  
	
	\section{Experiments}  
	\label{sec:experiments}  
	
	\subsection{Data}  
	\label{subsec:datasets}  
	
	We evaluated our approach using three publicly available EEG datasets with expert-labeled independent components, enabling cross-dataset validation of the proposed methodology.  
	
	\textbf{Imagined Emotion Study Dataset~\cite{Onton2022}:} Eyes-closed emotion imagination task. 34 subjects (14 male, 20 female, age $25.2\pm4.8$ years). Sampled at 256 Hz with 134--235 channels; recordings of 53--136 minutes; decomposed with extended Infomax ICA~\cite{onton2009high}. We use 27 subjects for training, yielding 5,786 ICs (935 expert-labeled: 570 brain, 306 muscle, 59 eye; the remaining 4,851 labeled with ICLabel predictions), and 7 subjects for testing, yielding 1,469 ICs (227 expert-labeled: 128 brain, 85 muscle, 14 eye).  
	
	\textbf{Cue Dataset~\cite{ds006563}:} Visual search task. 12 subjects (10 male, 2 female, age 21--25 years). Sampled at 500 Hz with 64 channels; recordings of 56--66 minutes; decomposed with the Infomax ICA of Brain Vision Analyzer~\cite{frolichClassificationIndependentComponents2015}. We use all 12 subjects for testing, yielding 756 ICs (389 expert-labeled: 261 brain, 102 muscle, 22 eye, 4 heart).  
	
	\textbf{EPIC Dataset~\cite{Lopes2022}:} EEG from the European Epilepsy Database (EPILEPSIAE), processed to develop and benchmark IC classifiers. 25 patients with epilepsy (13 male, 12 female, age $39.6\pm16.8$ years). Sampled at 256 Hz with 19 channels; split into 10-minute segments, each decomposed with its own extended Infomax ICA. EPIC is distributed with a training and a test split; we evaluate only on the test split, yielding 16,334 ICs from 910 segments (all expert-labeled: 11,437 brain, 4,897 artifact). The demographics refer to the whole dataset. Two experts labeled each IC as brain or artifact by correcting ICLabel's predictions where needed~\cite{Lopes2022}; how often they overrode ICLabel is not reported, so comparisons with ICLabel on EPIC are likely biased in ICLabel's favor. In 111 segments, the signals contain zero padding on all channels at the start and end. We exclude all-zero windows from the BoWav counts and from the median of the PSD; the autocorrelation needs no change, since zero windows only scale the average spectrum and the autocorrelation is normalized by its zero-lag value. We run ICLabel on the non-zero samples only, since a majority of zero samples makes ICLabel's spectral features undefined.

	\textbf{Cross-Dataset Challenge:} We use the Cue and EPIC datasets as the targets for cross-dataset evaluation, testing generalization from the Emotion Study training data. The datasets present significant domain shift challenges: different recording equipment, electrode configurations (134--235 vs. 64 vs. 19 channels), sampling rates (256 vs. 500 Hz), and geographical locations (Imagined Emotion Study in U.S. vs. Cue and EPIC in Europe) resulting in distinct line noise characteristics (60 Hz vs. 50 Hz). These differences make cross-dataset generalization particularly challenging and realistic for clinical deployment scenarios.  
	
	\subsection{Training Procedures and Hyperparameter Details}  
	\label{subsec:training}  
	
	\textbf{Dictionary Learning:} For each IC class, we learn a dictionary with~$K=128$~centroids of length~$P=256$~samples (1 second at 256 Hz) using shift-invariant k-means on windows of length~$L=384$ samples (1.5 seconds). ICs are assigned to classes using the expert labels where available (Brain, Muscle, and Eye) and the ICLabel labels otherwise; the Heart, Line Noise, Channel Noise, and Other dictionaries are therefore learned from ICLabel-labeled ICs only. To reduce computational complexity, we select at random up to two ICs of the class from each of the 27 train subjects, and use the first 50 minutes of each IC.  
	
	\textbf{Feature Extraction:} Both the BoWav and \texttt{psd\_autocorr} features are computed using the first 50 minutes of the ICs. For cross-dataset evaluation, we resample dictionaries from 256 Hz to 500 Hz to match the Cue dataset sampling rate.  
	
	\textbf{Classifier Training:} We employ two distinct classification models: a multinomial logistic regression with elastic net regularization and a random forest classifier, both implemented using scikit-learn~\cite{scikit-learn}.  
	
	For the logistic regression model, let $h_{\boldsymbol{\Theta}}: \mathcal{Z} \rightarrow [0, 1]^J$ be the multi-class classifier with parameters $\boldsymbol{\Theta} \in \mathbb{R}^{d \times J}$, where $d$ is the feature dimension and $J$ is the number of classes. The classifier maps a feature vector $\z \in \mathcal{Z}$ to a vector of class probabilities $\p = [p_1, \ldots, p_J]^\text{T}$, where $p_j = \mathbb{P}(Y=j \mid \z)$. We train the model by finding the parameters $\boldsymbol{\Theta}$ that minimize a weighted cross-entropy loss with elastic net regularization:  
	\begin{align}  
		\mathcal{L}(\boldsymbol{\Theta}) = \sum_{i=1}^N w_i \left( -\log p_{i, y_i} \right) + \frac{1}{2} \alpha \lVert \mathrm{vec}(\boldsymbol{\Theta}) \rVert_2^2 + \beta\lVert \mathrm{vec}(\boldsymbol{\Theta}) \rVert_1,  
		\label{eq:multiclass_loss}  
	\end{align}  
	where $p_{i, y_i}$ is the model's predicted probability for the true class $y_i$ of the $i$-th sample. The regularization term combines the $\ell_2$ norm ($\lVert \cdot \rVert_2$) and $\ell_1$ norm ($\lVert \cdot \rVert_1$) of the flattened parameter vector $\mathrm{vec}(\boldsymbol{\Theta})$, with strengths controlled by $\alpha, \beta \ge 0$.  
	
	The sample weight $w_i$ is a product of two components: an expert weight and a class balance weight. The expert weight emphasizes ground-truth labels ($w_{\text{exp}} \ge 1$ for expert-labeled samples, and 1 otherwise). The class balance weight is inversely proportional to the class frequency to counteract class imbalance.  
	
	For the random forest model, an ensemble of 300 decision trees is trained. Although it does not optimize a loss function in the same way as the logistic regression classifier, it employs a similar sample weighting strategy during the tree-building process to prioritize expert-labeled samples and balance class representation.  
	
	\textbf{Hyperparameter Optimization:} We perform grid search over training segment lengths $l_\text{train} \in \{9, 30, 60, 120, 300\}$ seconds, expert weights $w_\text{exp} \in \{1, 16, 32, 64\}$, and aggregation methods $\{\text{count\_pooling}, \text{majority\_vote}\}$. For logistic regression, we search for regularization parameters $C \in \{0.01, 0.1, 1\}$, and $\texttt{l1\_ratio} \in \{0.1, 0.5, 1\}$, where $\alpha = (1-\texttt{l1\_ratio})/C$ and $\beta = \texttt{l1\_ratio}/C$. For random forest, we search for $\texttt{min\_samples\_split} \in \{10, 20, 40, 80, 160\}$.  
	
	\textbf{Cross-Validation Strategy:} As mentioned in \cref{subsec:classification}, we use leave-one-subject-out cross-validation on the train subjects of the Emotion Study dataset to determine the classifier's optimal hyperparameters, with a validation segment length $l_\text{val} \in \{5, 50\}$ minutes. The validation metric was the F1 score on expert-labeled brain components.  
	
	\section{Results}  
	\label{sec:results}  
	
	We evaluate our proposed BoWav representation against both ICLabel and the \texttt{psd\_autocorr} baseline in both within-dataset and cross-dataset scenarios. For the BoWav and \texttt{psd\_autocorr} features, we trained logistic regression and random forest classifiers, one for each validation segment length $l_\text{val} \in \{5, 50\}$ minutes. \cref{tab:best-hyperparams} shows the best hyperparameters found during cross-validation.  
	
	\begin{table}[htb]  
		\centering  
		\caption{Best hyperparameters found by cross-validation. For logistic regression, \texttt{l1\_ratio}\,$=1$ in all cases. The selected score-aggregation method was count pooling for all classifiers with $l_\mathrm{val}=5$\,min and majority vote for all those with $l_\mathrm{val}=50$\,min.}  
		\label{tab:best-hyperparams}  
		\small  
		\setlength{\tabcolsep}{5pt}  
		\resizebox{\columnwidth}{!}{%
			\begin{tabular}{llccccc}  
				\toprule  
				Classifier & Feature & \makecell{$l_\text{val}$ (min)} & $C$ & \makecell{min\\split} & \makecell{$w_\text{exp}$} & \makecell{$l_\text{train}$ (min)} \\  
				\midrule  
				\multirow{4}{*}{\shortstack[l]{Logistic\\Regression}}  
				& \texttt{bowav}         &  5 & 0.1  & --  & 16 & 5 \\  
				& \texttt{bowav}         & 50 & 1    & --  & 16 & 5 \\  
				& \texttt{psd\_autocorr} &  5 & 0.01 & --  & 64 & 2 \\  
				& \texttt{psd\_autocorr} & 50 & 0.01 & --  & 64 & 2 \\  
				\midrule  
				\multirow{4}{*}{\shortstack[l]{Random\\Forest}}  
				& \texttt{bowav}         &  5 & -- & 160 & 32 & 5 \\  
				& \texttt{bowav}         & 50 & -- &  80 & 16 & 5 \\  
				& \texttt{psd\_autocorr} &  5 & -- & 160 & 64 & 2 \\  
				& \texttt{psd\_autocorr} & 50 & -- & 160 & 64 & 1 \\  
				\bottomrule  
			\end{tabular}  
		}  
	\end{table}

	For the Emotion Study and Cue datasets, we evaluate classifier performance on the first  
	$l_\text{pred}$ minutes of the IC, where $l_\text{pred} \in \{0.15, 0.325, 0.5, 0.65, 0.825\} \cup \{1,\ldots,5\} \cup \{10,15,\ldots,50\}$. For classifiers whose optimal aggregation method is count pooling (those cross-validated on $l_\text{val} = 5$ minutes), we build the BoWav and \texttt{psd\_autocorr} features on segments of length $l_\text{pred}$ and then make the prediction. For classifiers whose optimal aggregation method is majority vote (those cross-validated on $l_\text{val} = 50$ minutes), we build the BoWav and \texttt{psd\_autocorr} features on segments of length $l_\text{train}$, make the prediction, and then aggregate the $\lfloor l_\text{pred}/l_\text{train} \rfloor$ predictions, for $l_\text{pred} \ge l_\text{train}$. We compute the Brain F1 score on each test subject, and report the mean and standard deviation across subjects.  
	
	\subsection{Within-Dataset Generalization}  
	\label{subsec:within-dataset-results}  
	
	We evaluate within-dataset generalization on the 7 held-out Emotion Study subjects, whose ICs were used neither to learn the codebooks nor to train the classifiers. \Cref{tab:emotion-f1} reports the Brain F1 at the 5- and 50-minute prediction windows; the F1 curves are in Supplementary Material, \cref{app:f1-curves}\footnote{ICLabel's training pool came from recordings stored at the Swartz Center for Computational Neuroscience~\cite{Pion-Tonachini2019}, where the Emotion Study was recorded~\cite{Onton2022}, so ICLabel may have been trained on ICs from this dataset, which would favor it here. Cue and EPIC were recorded independently in Europe.}.  
	
	ICLabel's mean Brain F1 stays between 0.84 and 0.90 across prediction windows, whereas the BoWav and \texttt{psd\_autocorr} classifiers improve with more data. The BoWav classifiers exceed ICLabel from 3--5 minutes of data, and at 50 minutes they outperform all other methods, with the logistic regression reaching $0.98 \pm 0.02$. With only 9 seconds, BoWav is weakest ($0.65 \pm 0.10$ for the logistic regression cross-validated on 5-minute segments), since its counts come from only six 1.5-second windows. The spectral \texttt{psd\_autocorr} feature, in contrast, already performs well at 9 seconds ($0.85 \pm 0.04$ for the random forest cross-validated on 5-minute segments).  
	
	\begin{table}[htb]  
		\centering  
		\caption{Brain F1 (mean~$\pm$~std over 7 held-out test subjects) on the Imagined Emotion Study dataset. Each $l_\mathrm{val}$ is paired with the prediction window of the same length ($5$\,min for $l_\mathrm{val}=5$\,min, $50$\,min for $l_\mathrm{val}=50$\,min). Best result in bold. The all-Brain baseline labels every IC as Brain.}  
		\label{tab:emotion-f1}  
		\small  
		\setlength{\tabcolsep}{4pt}  
		\resizebox{\columnwidth}{!}{%
			\begin{tabular}{llcc}  
				\toprule  
				& & \multicolumn{2}{c}{Brain F1} \\  
				\cmidrule(lr){3-4}  
				Feature & Classifier & $l_\text{val} = 5$\,min & $l_\text{val} = 50$\,min \\  
				\midrule  
				\multirow{2}{*}{\texttt{bowav}}  
				& Logistic       & $0.92 \pm 0.06$ & $\mathbf{0.98 \pm 0.02}$ \\  
				& Random Forest  & $0.90 \pm 0.09$ & $0.97 \pm 0.03$ \\  
				\midrule  
				\multirow{2}{*}{\texttt{psd\_autocorr}}  
				& Logistic       & $0.87 \pm 0.08$ & $0.90 \pm 0.07$ \\  
				& Random Forest  & $\mathbf{0.93 \pm 0.06}$ & $0.96 \pm 0.05$ \\  
				\midrule  
				ICLabel & & $0.88 \pm 0.05$ & $0.89 \pm 0.07$ \\
				\midrule
				All-Brain baseline & & \multicolumn{2}{c}{$0.72 \pm 0.09$} \\  
				\bottomrule  
			\end{tabular}%
		}  
	\end{table}  
	
	\subsection{Covariate Shift Correction via Feature Reweighting}  
	\label{subsec:idf-calibration-results}  
	
	Before evaluating cross-dataset generalization, we validate the feature reweighting (\cref{subsec:idf-calibration}) on both target datasets. To measure separability independently of the decision threshold, we use the aggregated brain-class posterior $p_{\mathrm{brain}}$ as the score of a brain-vs-non-brain detector and compute the area under the ROC curve (AUC) over the expert-labeled ICs. Each IC is scored over its first $l_\text{val}$ minutes on Cue and over all 10 minutes on EPIC.  
	
\begin{figure}[htb]  
		\centering  
		\includegraphics[width=\linewidth]{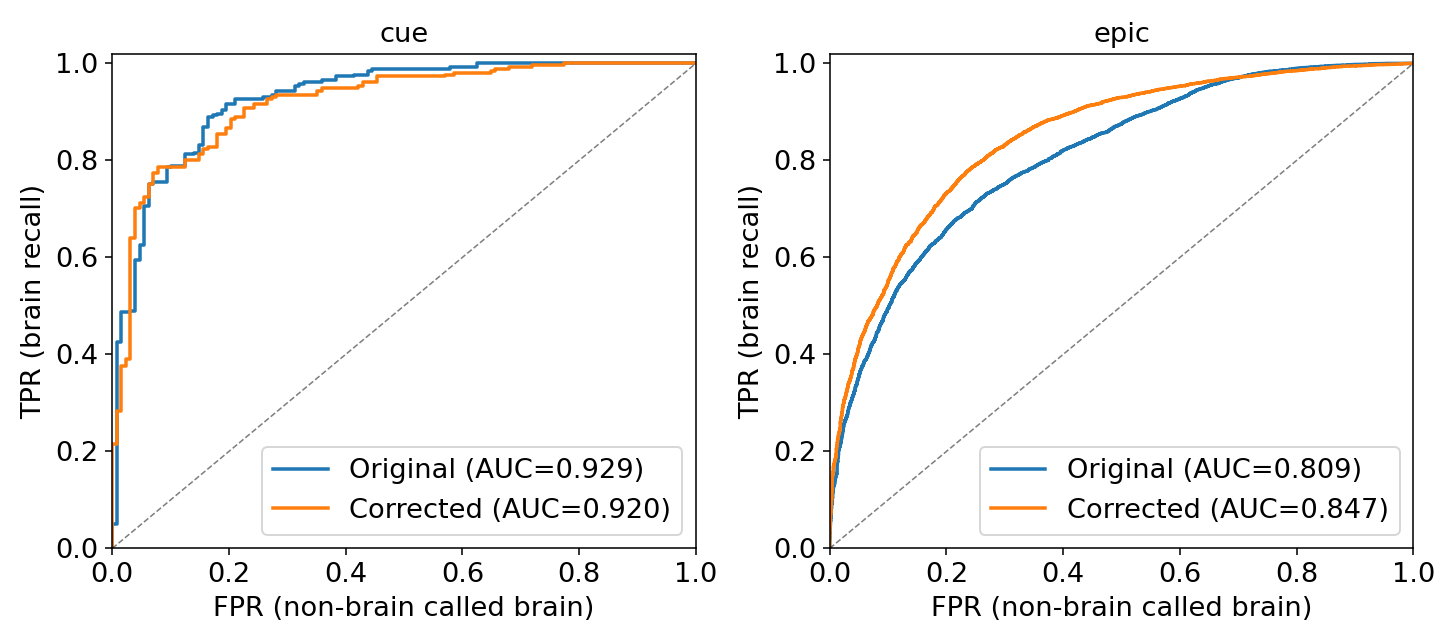}  
		\caption{Brain-vs-non-brain ROC on Cue (left) and EPIC (right) for the  
			random forest ($l_\text{val}=5$~min), comparing the original source  
			IDF with the corrected (reweighted) IDF. The detector score is the   
			aggregated brain-class posterior.}  
		\label{fig:idf-calib-roc}  
	\end{figure}

	\cref{fig:idf-calib-roc} shows the ROC curves of the random forest for the original and corrected IDF, and \cref{tab:idf-auc} reports the AUC for all four classifiers. The reweighting improves the AUC on EPIC in every setting and leaves it essentially unchanged on Cue, where the source IDF already separates the classes well. We therefore use the $\sqrt{\rho_t}$ reweighting, which has no tunable parameters, in all cross-dataset BoWav experiments below.
	

	\begin{table}[htb]  
		\centering  
		\caption{Brain-vs-non-brain AUC (detector score $=$ aggregated $p_{\mathrm{brain}}$) for the original source IDF and the corrected (reweighted) IDF, pooled over all expert-labeled  
			ICs (Cue: 389 ICs from 12 subjects; EPIC: 16,334 ICs from 910 EEG segments).  
			Best EPIC value per row in bold.}  
		\label{tab:idf-auc}  
		\small  
		\setlength{\tabcolsep}{5pt}  
		\begin{tabular}{llcccc}  
			\toprule  
			& & \multicolumn{2}{c}{Cue AUC} & \multicolumn{2}{c}{EPIC AUC} \\  
			\cmidrule(lr){3-4}\cmidrule(lr){5-6}  
			Classifier & $l_\text{val}$ & Original & Corrected & Original & Corrected \\  
			\midrule  
			\multirow{2}{*}{RF}  
			&  5 & 0.93 & 0.92 & 0.809 & \textbf{0.847} \\  
			& 50 & 0.94 & 0.94 & 0.795 & \textbf{0.841} \\  
			\multirow{2}{*}{Logistic}  
			&  5 & 0.91 & 0.90 & 0.821 & \textbf{0.855} \\  
			& 50 & 0.92 & 0.92 & 0.818 & \textbf{0.853} \\  
			\bottomrule  
		\end{tabular}  
	\end{table}  
	
	\subsection{Out-of-Dataset Generalization}  
	\label{subsec:out-of-dataset-results}

\begin{figure}[htb]  
		\centering  
		\includegraphics[width=1\linewidth]{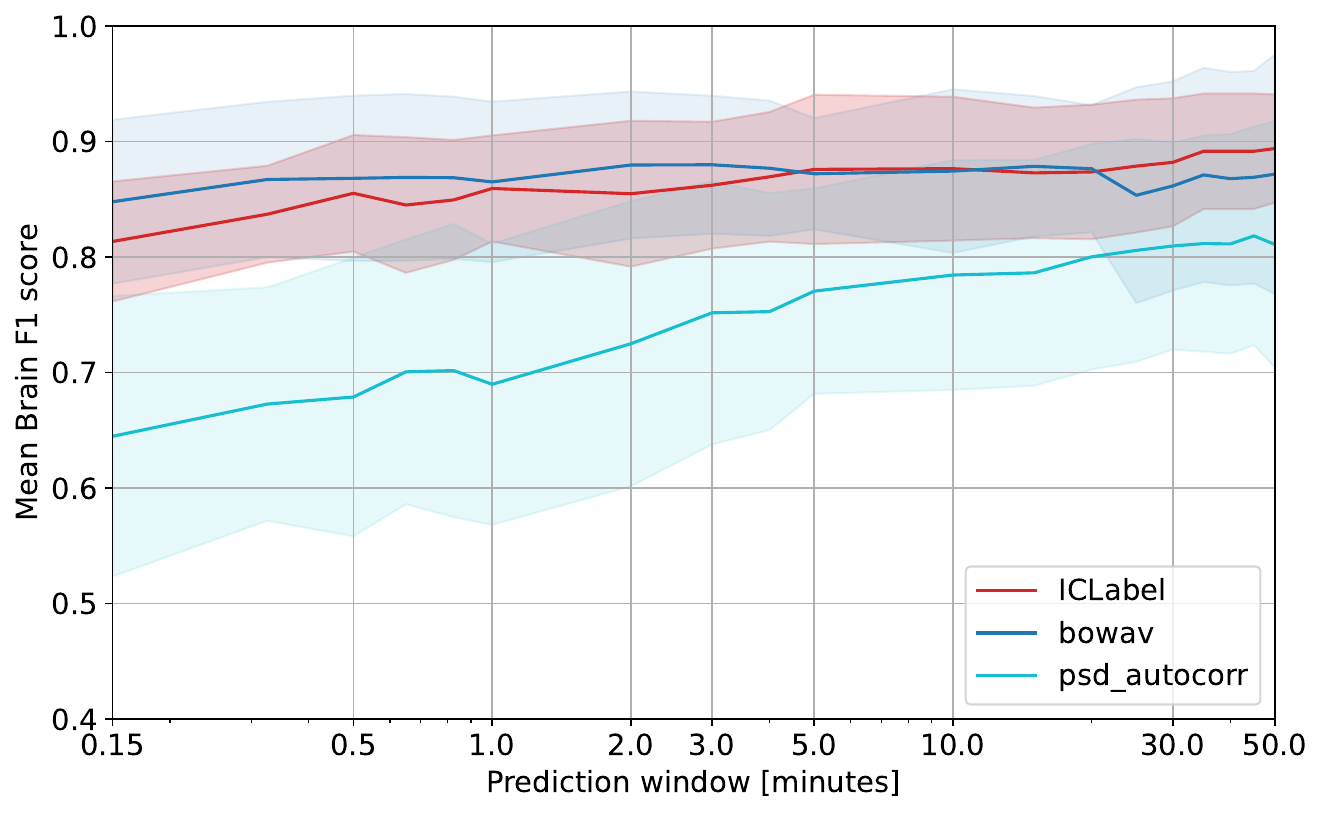}  
		\caption{Brain F1 (mean $\pm$ std) on Cue. Random forest classifier cross-validated with segment length $l_\mathrm{val} = 5$ minutes.}  
		\label{fig:randomforest-5min-cue}  
	\end{figure}

\begin{figure}[htb]  
		\centering  
		\includegraphics[width=1\linewidth]{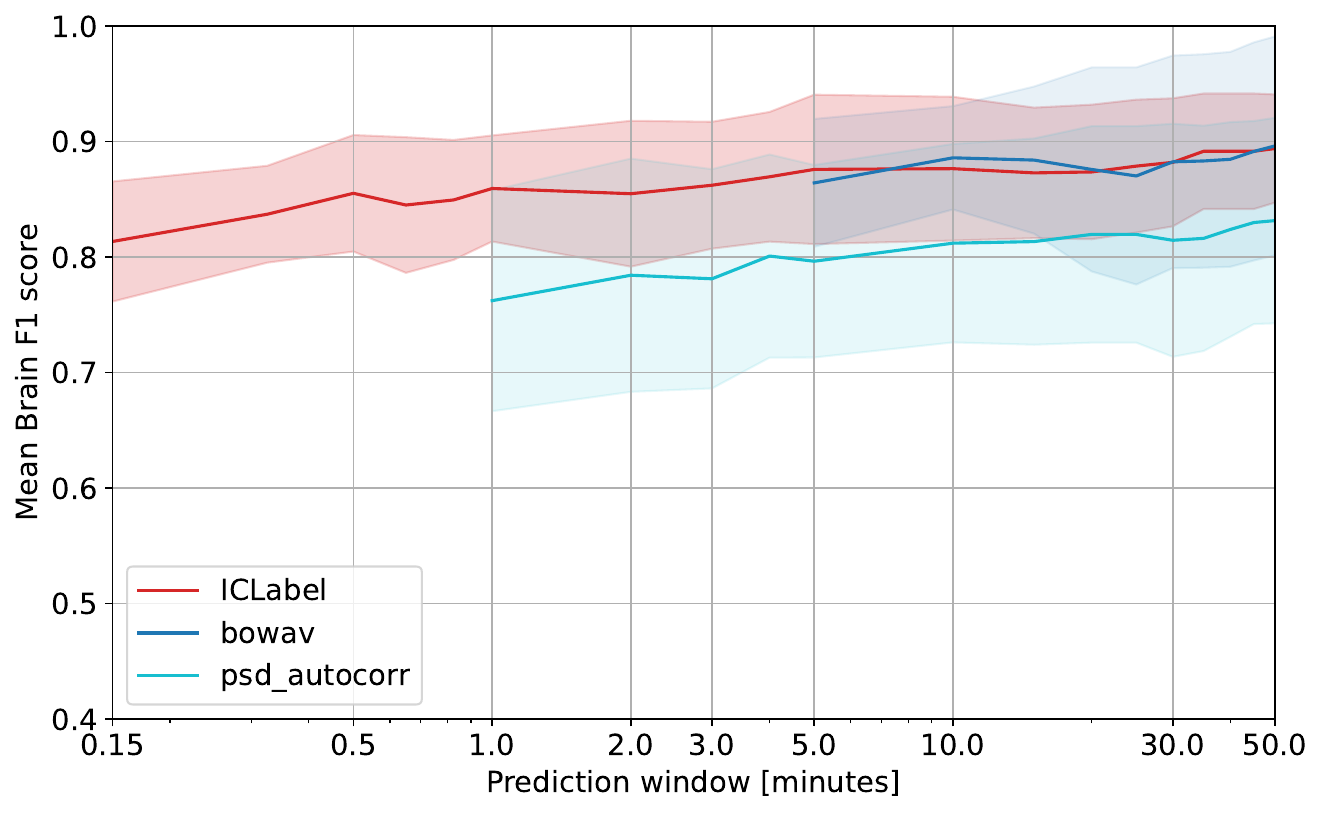}  
		\caption{Brain F1 (mean $\pm$ std) on Cue. Random forest classifier cross-validated with segment length $l_\mathrm{val} = 50$ minutes.}  
		\label{fig:randomforest-50min-cue}  
	\end{figure}

	We used the Cue and EPIC datasets to test the out-of-dataset generalization of BoWav classifiers. \Cref{tab:cue-f1} reports the Brain F1 score on Cue at the 5- and 50-minute prediction windows, and \Cref{fig:randomforest-5min-cue,fig:randomforest-50min-cue} show the F1 curves of the random forest classifiers as a function of the prediction window. The corresponding curves for the logistic regression classifiers are in Supplementary Material, \cref{app:f1-curves}.  
	
	\begin{table}[htb]  
		\centering  
		\caption{Brain F1 (mean~$\pm$~std over 12 subjects) on the Cue dataset. Each $l_\mathrm{val}$ is paired with the prediction window of the same length ($5$\,min for $l_\mathrm{val}=5$\,min, $50$\,min for $l_\mathrm{val}=50$\,min). Best result in bold. The all-Brain baseline labels every IC as Brain.}  
		\label{tab:cue-f1}  
		\small  
		\setlength{\tabcolsep}{4pt}  
		\resizebox{\columnwidth}{!}{%
			\begin{tabular}{llcc}  
				\toprule  
				& & \multicolumn{2}{c}{Brain F1} \\  
				\cmidrule(lr){3-4}  
				Feature & Classifier & $l_\text{val} = 5$\,min & $l_\text{val} = 50$\,min \\  
				\midrule  
				\multirow{2}{*}{\texttt{bowav}}  
				& Logistic       & $\mathbf{0.88 \pm 0.04}$ & $0.87 \pm 0.08$ \\  
				& Random Forest  & $0.87 \pm 0.05$ & $\mathbf{0.90 \pm 0.09}$ \\  
				\midrule  
				\multirow{2}{*}{\texttt{psd\_autocorr}}  
				& Logistic       & $0.60 \pm 0.21$ & $0.70 \pm 0.16$ \\  
				& Random Forest  & $0.77 \pm 0.09$ & $0.83 \pm 0.09$ \\  
				\midrule  
				ICLabel & & $\mathbf{0.88 \pm 0.06}$ & $0.89 \pm 0.05$ \\
				\midrule
				All-Brain baseline & & \multicolumn{2}{c}{$0.79 \pm 0.11$} \\  
				\bottomrule  
			\end{tabular}%
		}  
	\end{table}  
	
	Unlike the Emotion Study and Cue datasets, the EPIC ICs are provided as  
	fixed ten-minute segments, so we evaluate each classifier at a single  
	$10$-minute prediction window rather than over a range of window lengths.  
	\cref{tab:epic-f1} reports the Brain F1 (mean~$\pm$~std over the $910$  
	segments) for the four BoWav and four \texttt{psd\_autocorr} classifiers and  
	for ICLabel. The best BoWav classifier (logistic,  
	$l_\text{val}=5$~min) attains $0.855 \pm 0.109$, exceeding ICLabel  
	($0.706 \pm 0.134$) despite using only single-channel waveform features and  
	none of ICLabel's spatial or spectral inputs, and even though the EPIC labels were derived by correcting ICLabel's own predictions (\cref{subsec:datasets}). The BoWav classifiers also  
	generally outperform their \texttt{psd\_autocorr} counterparts, and---unlike on  
	the source and Cue data---the logistic classifiers transfer better to EPIC  
	than the random forests.  
	
	\begin{table}[htb]  
		\centering  
		\caption{Brain F1 (mean~$\pm$~std over 910 ten-minute EPIC segments) at a  
			$10$-minute prediction window. Best result in bold. The all-Brain baseline labels every IC as Brain.}  
		\label{tab:epic-f1}  
		\small  
		\setlength{\tabcolsep}{4pt}  
		\resizebox{\columnwidth}{!}{%
			\begin{tabular}{llcc}  
				\toprule  
				& & \multicolumn{2}{c}{Brain F1 ($l_\text{val}$)} \\  
				\cmidrule(lr){3-4}  
				Feature & Classifier & 5\,min & 50\,min \\  
				\midrule  
				\multirow{2}{*}{\texttt{bowav}}  
				& Logistic       & $\mathbf{0.855 \pm 0.109}$ & $0.816 \pm 0.126$ \\  
				& Random Forest  & $0.672 \pm 0.184$ & $0.804 \pm 0.126$ \\  
				\midrule  
				\multirow{2}{*}{\texttt{psd\_autocorr}}  
				& Logistic       & $0.622 \pm 0.287$ & $0.672 \pm 0.271$ \\  
				& Random Forest  & $0.711 \pm 0.230$ & $0.708 \pm 0.231$ \\  
				\midrule  
				ICLabel & & \multicolumn{2}{c}{$0.706 \pm 0.134$} \\
				\midrule
				All-Brain baseline & & \multicolumn{2}{c}{$0.810 \pm 0.130$} \\  
				\bottomrule  
			\end{tabular}%
		}  
	\end{table}  
	
	\subsection{Feature Importance Analysis}  
	\label{subsec:feature-importance-results}  
	
	We apply the feature importance analysis (\Cref{subsec:feature-importance}) to the random forest ($l_\text{val}=5$~min) on Cue; the other classifiers and datasets are in Supplementary Material, \cref{app:shap-all}. \Cref{fig:shap-positive,fig:shap-negative} show the top ten positive and negative Brain-class SHAP centroids.  
	
	\textbf{SHAP-Positive Centroids:} Six of the top ten centroids come from the Brain codebook, three from Line Noise (516, 537, 517), and one from Heart (507). All but the Heart centroid are alpha oscillations peaking near 10~Hz, including the three from the Line Noise codebook. On the source training data, these three occur mostly in brain ICs (76--89\% of their occurrences) and are nearly absent from ICs labeled Line Noise. Because the classifier learns each centroid's association with Brain from the data, a centroid's codebook label does not constrain its role. The Heart centroid (peak at 1.2~Hz) was learned as Brain evidence on the source data, where it is 5.7 times more frequent in Brain segments. On Cue it is common in all ICs, even after the reweighting, but still 1.5 times more frequent in Brain segments, which is enough to rank it ninth.  
	
	\textbf{SHAP-Negative Centroids:} Six of the top ten centroids are sharp biphasic spikes from non-brain codebooks: Channel Noise (680, 759), Other (859, 772), and Muscle (164, 139); those from the Channel Noise and Other codebooks are likely electrode pops. The other four come from the Brain (29, 72, 74) and Heart (410) codebooks, but have the spectral and temporal characteristics of muscle artifacts: irregular waveforms with 76--93\% of their 1--100~Hz power above 20~Hz, against about 1\% for the alpha centroids of the positive group. On the source training data, all ten are most frequent in Muscle ICs, and all ten occur much less often in Brain than in non-Brain segments on Cue (e.g., 0.005 vs.\ 0.045 for centroid 680).

	\begin{figure*}[p]  
		\centering  
		\includegraphics[width=\textwidth]{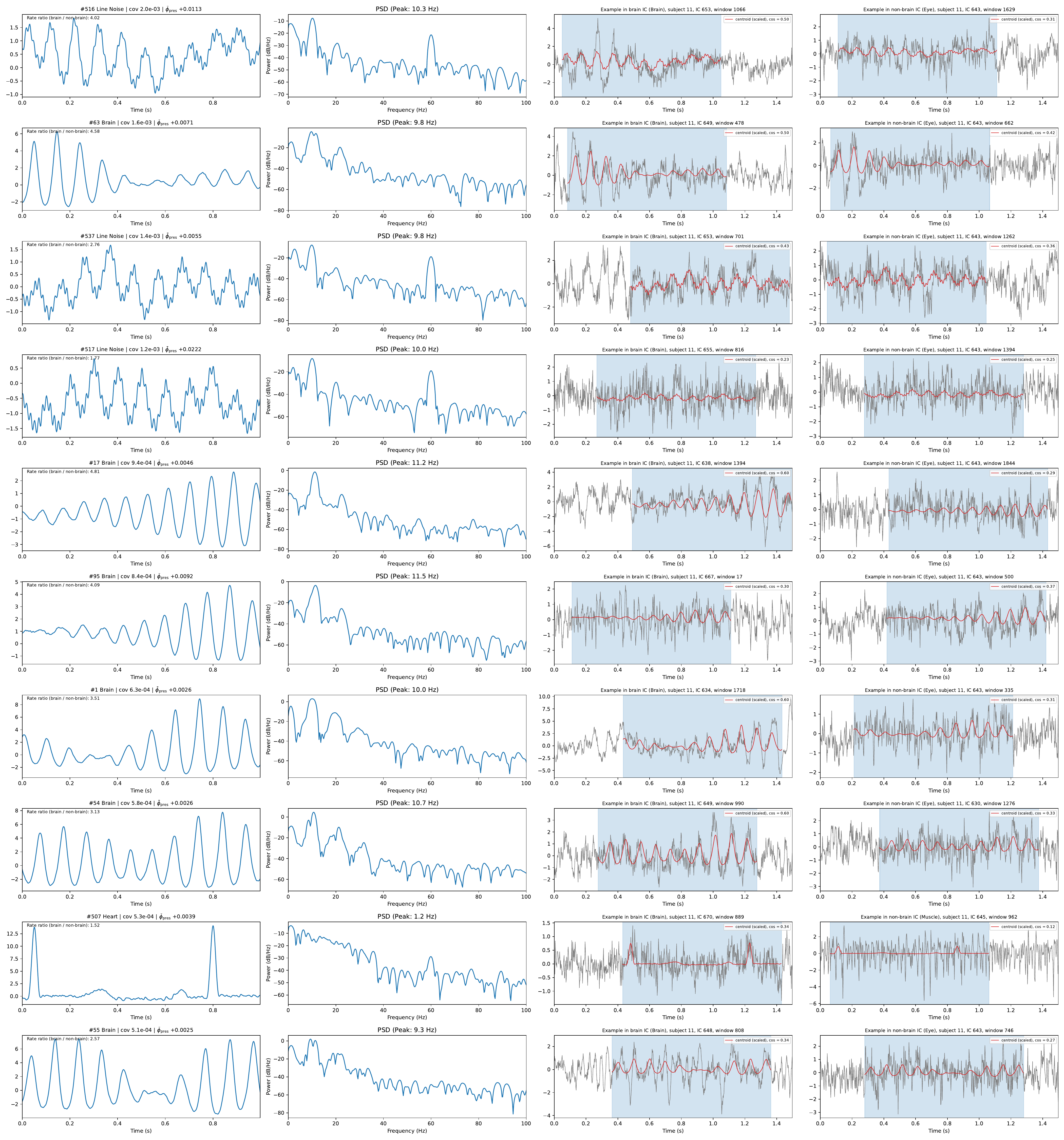}  
		\caption{Top-10 SHAP-positive  centroids for the Brain class (random forest, $l_\text{val}=5$~min, Cue dataset): features with $\bar{\phi}_t \ge 0$ (mean SHAP over the segments in which the centroid is present), ranked by the covariance between their SHAP values and the brain indicator. Waveform panels are titled with the centroid index, codebook, covariance $c_t$, and $\bar{\phi}_t$, and report the ratio of the centroid's mean occurrence rate in Brain to that in non-Brain segments over all the Cue segments. Columns: centroid waveform, PSD, and example window matched to the centroid in a brain and in a non-brain annotated IC of Cue subject 11 (shaded: matched segment; red: centroid, rescaled to the segment, with their cosine similarity).}  
		\label{fig:shap-positive}  
	\end{figure*}  
	
	\begin{figure*}[p]  
		\centering  
		\includegraphics[width=\textwidth]{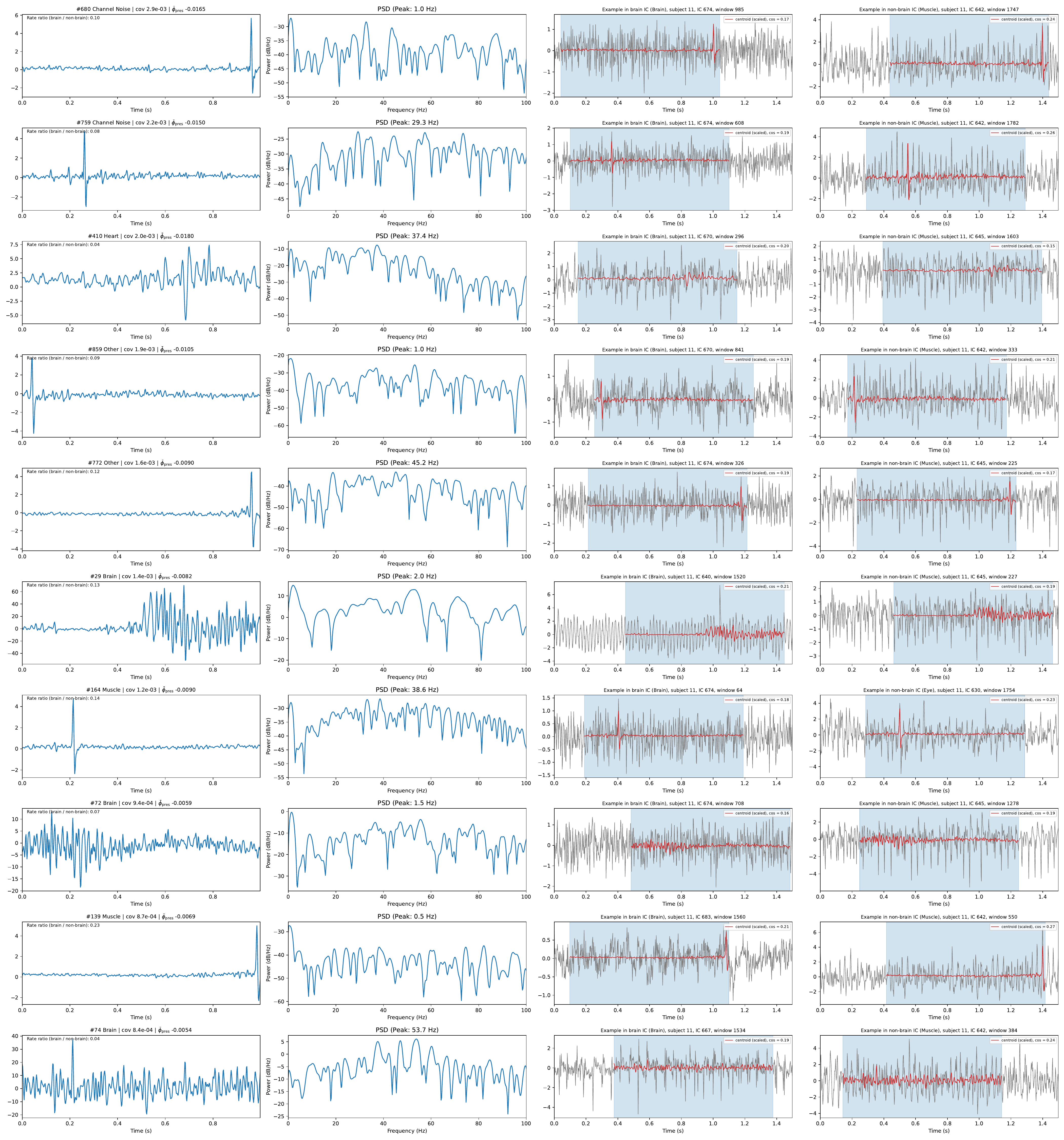}  
		\caption{Top-10 SHAP-negative centroids for the Brain class (random forest, $l_\text{val}=5$~min, Cue dataset): features with $\bar{\phi}_t < 0$, ranked by the covariance between their SHAP values and the brain indicator. Layout as in \Cref{fig:shap-positive}.}  
		\label{fig:shap-negative}  
	\end{figure*}  
	
	\section{Discussion}  
	\label{sec:discussion}
	
	\textbf{Data Efficiency:} ICLabel was trained on 5,937 crowd-labeled independent components drawn from a pool\footnote{The number of recordings contributing labeled ICs is not reported in \cite{Pion-Tonachini2019}; in the publicly released ICLabel labels \cite{pion2019iclabel}, there are 9,045 labeled ICs coming from 642 recordings (median 12 labeled ICs per recording; our analysis).} of 203,307 ICs across 6,352 EEG recordings (individual ICA decompositions) collected from many experiments, amplifiers, and electrode montages \cite{Pion-Tonachini2019}. In contrast, our BoWav classifiers were trained on a comparable number of ICs (5,786) from only 27 recordings, one per subject, of a single dataset recorded under one paradigm and setup \cite{Onton2022}. Moreover, only 935 (16\%) of our training ICs carry expert labels, covering only the Brain, Muscle, and Eye classes; the remaining 4,851 are labeled with ICLabel's own predictions, so most of our supervision is inherited from the baseline itself. Despite this narrower training data, the BoWav classifiers match ICLabel on Cue (\cref{tab:cue-f1}) and outperform it on held-out Emotion Study subjects (\cref{tab:emotion-f1}) and on EPIC (\cref{tab:epic-f1}).
	
	\textbf{Waveform Morphology Transfers Across Datasets:} Within the source dataset, the best BoWav and \texttt{psd\_autocorr} classifiers are within about 0.03 of each other from 3 minutes of data on, and BoWav is the best from 20 minutes on (up to 0.98); \texttt{psd\_autocorr} is clearly ahead only below 3 minutes, where BoWav counts few windows. Across datasets, BoWav transfers better: on Cue, the BoWav classifiers reach a Brain F1 of 0.87--0.88 at 5 minutes, against 0.60--0.77 for \texttt{psd\_autocorr} (\Cref{tab:cue-f1}), and on EPIC three of the four BoWav classifiers (0.80--0.86) exceed every \texttt{psd\_autocorr} classifier (0.62--0.71; \Cref{tab:epic-f1}). The same types of waveforms drive the predictions on all three datasets: alpha-band oscillations make up 5--10 of the top-10 positive centroids in every combination, and sharp spikes, broadband bursts, and slow waves the negative ones (\Cref{fig:shap-positive,fig:shap-negative}; Supplementary Material, \cref{app:shap-all}).
	
	\textbf{Choice of Classifier:} Across the three datasets, the logistic regression on BoWav cross-validated on 5-minute segments is the most consistent classifier. On the Emotion Study, it exceeds the logistic regression on \texttt{psd\_autocorr} features, cross-validated in the same way, from about 1 minute of data, and ICLabel from 3 minutes (Supplementary Material, \cref{fig:logistic-5min-emotion}). On Cue, it exceeds the \texttt{psd\_autocorr} logistic regression at all prediction windows and is within 0.015 of ICLabel from 1 minute on (Supplementary Material, \cref{fig:logistic-5min-cue}). On EPIC, it attains 0.855, against 0.622 for the \texttt{psd\_autocorr} logistic regression and 0.706 for ICLabel, the best result of all classifiers. Being linear, it is also the simplest of the classifiers we evaluated. Its SHAP explanations (Supplementary Material, \cref{app:shap-all}) rely more on slow waves for non-Brain evidence than those of the random forest, and on the target datasets some of its top centroids act against their target rate ratios, a sign of residual covariate shift.
	
	\textbf{Feature Reweighting:} The reweighting needs no labels and no tunable parameters. The EPIC AUC rises from 0.80--0.82 to 0.84--0.86, while Cue is unchanged (\Cref{tab:idf-auc}).
	
	\textbf{Prediction Window:} Because its counts come from 1.5-s windows, BoWav needs a few minutes of data to surpass ICLabel (3--5 minutes within the source dataset), whereas spectral features are informative from about 9 seconds. A combination of the two could label ICs early and refine the labels as data accumulate.
	
	\textbf{Interpretability:} The SHAP analysis shows that the classifiers rely mostly on physiologically plausible waveforms: alpha oscillations as Brain evidence, and sharp spikes, broadband muscle-like bursts, and slow waves as non-Brain evidence. The centroids also encode waveform shape beyond the spectrum: many alpha centroids are bursts that wax and wane within the 1-s centroid, or have nonsinusoidal cycles, which a power spectrum retains only as weak harmonics~\cite{Cole2017}. Not every positive centroid is brain-like: the Heart centroids 507 and 402 are Brain evidence on Cue and EPIC, and this might be simply because those centroids are the best match in some Brain IC windows. Because each centroid's association with each class is learned from the data, codebooks learned from ICLabel-labeled ICs still yield valid features, and the explanations can be audited at the waveform level.
	
	\textbf{Limitations and Future Work:} First, the assignment of windows to centroids uses the cosine similarity of the raw waveforms, which is invariant to amplitude but not to a constant offset. Although the Emotion Study recordings were high-pass filtered,  about 59\% of the source centroids have most of their power in their mean. Using the Pearson correlation instead of cosine would remove the effect of the offset, as in shape-based time-series clustering~\cite{paparrizos2015kshape}. Second, the cosine similarity depends on the sign of the IC, which ICA leaves undetermined~\cite{Hyvarinen2000}, so windows of a sign-flipped IC may be assigned to different centroids. A simple remedy is using the absolute value of the correlation for matching, and keeping track of the signs during dictionary learning updates. Third, a centroid can be shifted by at most $L-P=0.5$~s, so a transient is learned as several centroids that differ only in its position (e.g., the spike centroids 859, 759, and 680 of \Cref{fig:shap-negative}); a wider shift range could address this. Fourth, the classifiers were trained on a single dataset of 27 subjects, with 84\% of the training ICs labeled by ICLabel. Cross-validation across datasets, training on each dataset and testing on the others, is left for future work. Fifth, two caveats apply to the evaluation. The EPIC labels were derived by correcting ICLabel's predictions (\Cref{subsec:datasets}), and ICLabel may have been trained on Emotion Study ICs (\Cref{subsec:within-dataset-results}); both favor ICLabel. Moreover, the expert labels are tied to the decomposition they were made on: all three datasets were decomposed with variants of Infomax ICA (\Cref{subsec:datasets}), and a different ICA algorithm would yield different ICs, whose expert labels would have to be regenerated to evaluate the classifier on them. This limitation is shared by any IC classifier, including ICLabel. Finally, we selected and evaluated the classifiers by their Brain F1, the harmonic mean of brain precision and recall, which penalizes both discarding brain ICs and retaining artifacts. Because brain ICs are the majority (56--70\%) of the expert-labeled ICs on which all methods are evaluated, labeling every IC as Brain already attains a Brain F1 of 0.72--0.81 (\Cref{tab:emotion-f1,tab:cue-f1,tab:epic-f1}); for a threshold-free comparison, Supplementary Material, \cref{tab:auc-all} reports the AUC of all methods. A multi-class evaluation, looking at the accuracy of assignment for all artifacts, is left for future work. 
	
	\textbf{Applications to IC Labeling:} BoWav uses no channel locations, so it can label ICs where ICLabel's scalp-map features are unreliable or do not apply, such as low-density clinical montages (EPIC has 19 channels) or around-the-ear EEG, whose ICs have topographies unlike scalp maps~\cite{bleichner2019ear}. Its temporal features can also complement the spatial and spectral features of existing IC classifiers.
	
	\textbf{Applications Beyond IC Labeling:} Because BoWav summarizes a time series by the occurrence rates of interpretable waveforms, it can also serve to discover waveform-level biomarkers, as in the genotypic classification of mouse EEG~\cite{achuri_interpretable_2025}.  For example, the occurrence and co-occurrence rates of alpha and mu waveform types in brain ICs could test whether waveform statistics track development or neurodevelopmental conditions, extending cycle-by-cycle analyses that found developmental changes in alpha and mu waveform shape but no sensitivity to ADHD or autism~\cite{bender2025resting}.
	
	
	\section{Conclusion}
	\label{sec:conclusion}
	
	We presented a comprehensive study of the Bag-of-Waves (BoWav) representation for classifying EEG independent components from their time series alone. BoWav represents an IC by the occurrence rates of prototypical waveforms learned with shift-invariant k-means, and an unsupervised, per-subject reweighting adapts its source-trained feature weights to a new dataset without labels. Trained on 27 subjects of a single dataset, with expert labels for only 16\% of its ICs and no spatial information, the BoWav classifiers outperformed ICLabel on held-out subjects of the training dataset given a few minutes of data, matched it on an independent 64-channel dataset recorded in Europe, and outperformed it on 19-channel clinical recordings of patients with epilepsy (Brain F1 0.855 vs.\ 0.706). The reweighting improved brain/non-brain separability where ICLabel was the weakest. The results show that BoWav's temporal features can complement the spatial and spectral features of ICLabel, and because BoWav needs neither channel locations nor scalp maps, it is well suited to settings where spatial features are unreliable or unavailable, such as low-density clinical and ear-centered montages. SHAP analysis showed that the classifiers rely on physiologically plausible waveforms: alpha oscillations as evidence of brain activity, and sharp spikes, broadband muscle-like bursts, and slow waves as evidence of artifacts. These results establish waveform morphology as a transferable and interpretable feature for IC classification.
	
	\section*{Acknowledgment}
	This work was supported in part by an Institutional Development Award (IDeA) from the National Institute of General Medical Sciences of the National Institutes of Health under grant number U54-GM104941 (PI: Hicks) and by the State of Delaware. The content is solely the responsibility of the authors and does not necessarily represent the official views of the National Institutes of Health. This research was also supported in part through the use of Information Technologies (IT) resources at the University of Delaware, specifically the high-performance computing resources of the Caviness cluster and the DARWIN computing system (NSF Grant No.~1919839, UDSpace Handle 19716/29071).

	\bibliographystyle{IEEEtran}
	\bibliography{references}

\clearpage  
\renewcommand{\thesection}{S\Roman{section}}  
\renewcommand{\thefigure}{S\arabic{figure}}  
\renewcommand{\thetable}{S\arabic{table}}  
\setcounter{section}{0}  
\setcounter{figure}{0}  
\setcounter{table}{0}  

\begin{center}  
	{\Large\bfseries Supplementary Material}  
\end{center}  

\section{Empirical Validation of the Count-Variance Law}  
\label{app:var-law}  

\begin{figure}[htb]  
	\centering  
	\includegraphics[width=\linewidth]{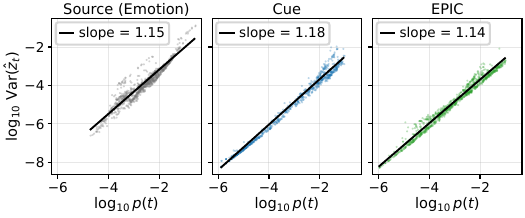}  
	\caption{Per-feature variance versus mean rate for the BoWav features  
		(log--log, one point per active feature), for the source and each target  
		domain. The near-unit slope ($\approx 1.15$) confirms the count-variance  
		law $\mathrm{Var}(\hat{z}_t) \propto p(t)$ that justifies the square-root  
		(variance-matching) correction.}  
	\label{fig:idf-calib-varlaw}  
\end{figure}

The count-variance law $\mathrm{Var}(\hat{z}_t) \propto p(t)$ derived in  
\eqref{eq:count-variance} underlies the variance-matching reweighting of  
\eqref{eq:calibrated-idf}. We confirm it empirically by regressing  
$\log_{10} \mathrm{Var}(\hat{z}_t)$ on  
$\log_{10} p(t)$ across the active features of each domain (808--896 of the 896 features)  
(\cref{fig:idf-calib-varlaw}). Here $p(t)$ and $\mathrm{Var}(\hat{z}_t)$ are computed over the 5-minute segments of all ICs and subjects of each dataset, so $\rho_t$ below is a dataset-level ratio, whereas the reweighting computes it per target subject. The fitted slopes are close to unity in all  
three domains---$1.15$ (source), $1.18$ (Cue), and $1.14$ (EPIC)---confirming the count-variance law, with a slight excess above  
$1$ attributable to over-dispersion from inter-IC heterogeneity (the assignment  
rate for a given centroid genuinely varies across IC types), which the  
independent-binomial model of \eqref{eq:count-variance} does not capture. For a weight $w_t=\rho_t^{\alpha}$, matching the variances requires
$\rho_t^{2\alpha}\,\mathrm{Var}^{\mathrm{tgt}}_t=\mathrm{Var}^{\mathrm{src}}_t$.
Solved per feature, this gives a median exponent of $0.60$--$0.63$. If
$\mathrm{Var}\propto p^{s}$, the expected exponent is $s/2$, which is
$\tfrac12$ under the count-variance law ($s=1$) and $0.57$--$0.59$ for the
fitted slopes. The
square-root correction reduces the residual source--target variance mismatch,
the median $|\ln(\rho_t^{2\alpha}\,\mathrm{Var}^{\mathrm{tgt}}_t/
\mathrm{Var}^{\mathrm{src}}_t)|$, from $3.2$--$4.5$ with no correction and
$2.9$--$3.6$ for the mean-matching $\alpha=1$ to $1.2$--$1.5$ at
$\alpha=\tfrac12$, close to the minimum of $1.0$--$1.1$ reached at
$\alpha=0.62$--$0.66$; the raw ratio thus over-corrects.  

\section{Within-Dataset Sanity Check of the Feature Reweighting}  
\label{app:idf-sanity}  

The variance-matching $\sqrt{\rho_t}$ reweighting of  
\cref{subsec:idf-calibration} is designed to correct the covariate shift  
that arises when the source-trained BoWav classifier is transferred to a  
\emph{different} target dataset. As a sanity check, we apply the identical  
reweighting procedure within the source domain, using as ``target'' the  
held-out test subjects of the same Imagined Emotion Study dataset used for  
training. Because source and target are drawn from the same dataset, there is  
no genuine cross-dataset shift to correct, and the reweighting factors  
$\sqrt{\rho_t}$ should sit near unity; consequently, the reweighting should not  
fundamentally alter within-dataset performance.  

\begin{figure}[htb]  
	\centering  
	\includegraphics[width=\linewidth]{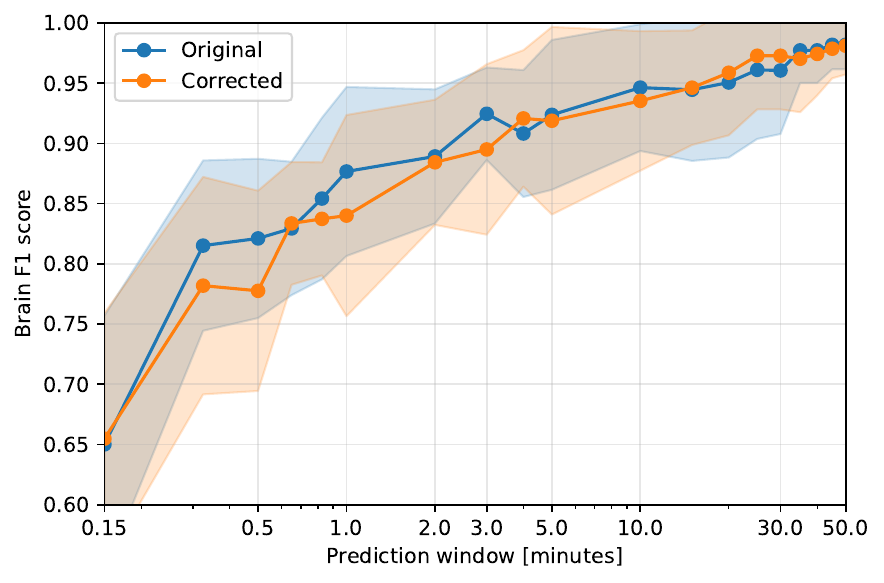}  
	\caption{Within-dataset sanity check on held-out Imagined Emotion Study test  
		subjects. Brain F1 (mean $\pm$ std over subjects) for the logistic  
		regression classifier ($l_\text{val}=5$~min), comparing the uncorrected  
		source IDF (``Original'') with the variance-matching reweighting  
		(``Corrected'').}  
	\label{fig:idf-sanity-logistic-5min}  
\end{figure}

\begin{figure}[htb]  
	\centering  
	\includegraphics[width=\linewidth]{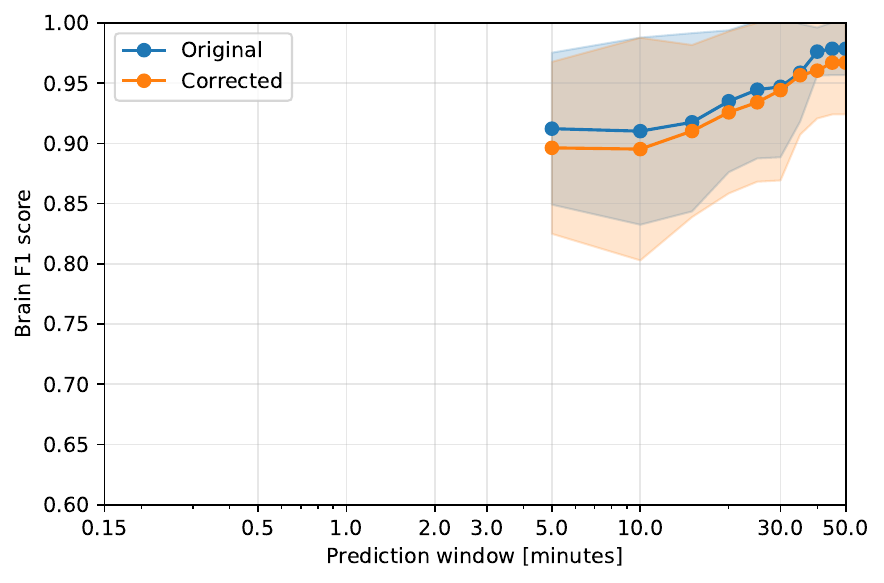}  
	\caption{Within-dataset sanity check on held-out Imagined Emotion Study test  
		subjects. Brain F1 (mean $\pm$ std over subjects) for the logistic  
		regression classifier ($l_\text{val}=50$~min), ``Original'' versus  
		``Corrected''.}  
	\label{fig:idf-sanity-logistic-50min}  
\end{figure}

\begin{figure}[htb]  
	\centering  
	\includegraphics[width=\linewidth]{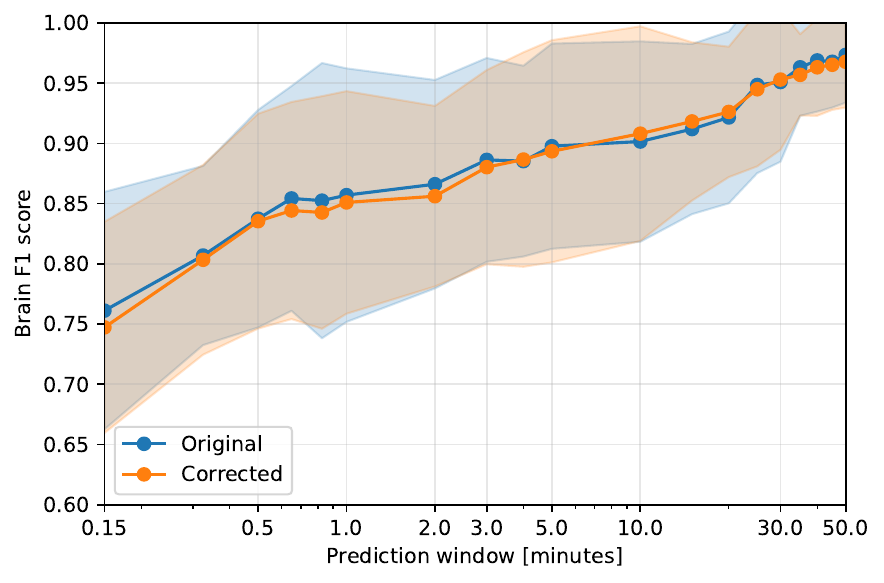}  
	\caption{Within-dataset sanity check on held-out Imagined Emotion Study test  
		subjects. Brain F1 (mean $\pm$ std over subjects) for the random forest  
		classifier ($l_\text{val}=5$~min), ``Original'' versus ``Corrected''.}  
	\label{fig:idf-sanity-rf-5min}  
\end{figure}

\begin{figure}[htb]  
	\centering  
	\includegraphics[width=\linewidth]{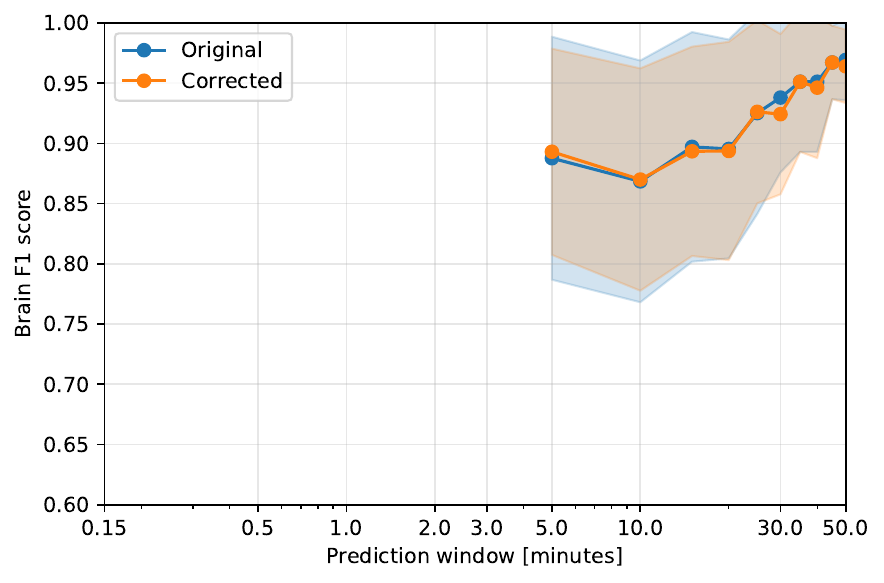}  
	\caption{Within-dataset sanity check on held-out Imagined Emotion Study test  
		subjects. Brain F1 (mean $\pm$ std over subjects) for the random forest  
		classifier ($l_\text{val}=50$~min), ``Original'' versus ``Corrected''.}  
	\label{fig:idf-sanity-rf-50min}  
\end{figure}

\crefrange{fig:idf-sanity-logistic-5min}{fig:idf-sanity-rf-50min}  
compare the ``Original'' (uncorrected source IDF) and ``Corrected''  
(variance-matching reweighting) Brain F1 as a function of the prediction window,  
for both classifiers and both cross-validation segment lengths  
($l_\text{val} \in \{5, 50\}$~min). The two curves overlap across the entire  
range of prediction windows and their per-subject standard-deviation bands  
coincide everywhere. The mean absolute change in Brain F1 is $0.004$--$0.013$  
across the four settings, and the largest single-window change is  
$0.044$ (a $5.3\%$ relative change), occurring only at the shortest sub-minute  
prediction window for the logistic classifier, where the estimate is built from  
just a handful of $1.5$-second waveforms and is intrinsically noisy. We conclude  
that the feature reweighting introduces no fundamental change in performance  
when applied within the training dataset, consistent with its intended role as a  
cross-dataset covariate-shift correction rather than a within-dataset  
performance adjustment.  

\section{Brain F1 as a Function of the Prediction Window}  
\label{app:f1-curves}  

\begin{figure}[htb]  
	\centering  
	\includegraphics[width=1\linewidth]{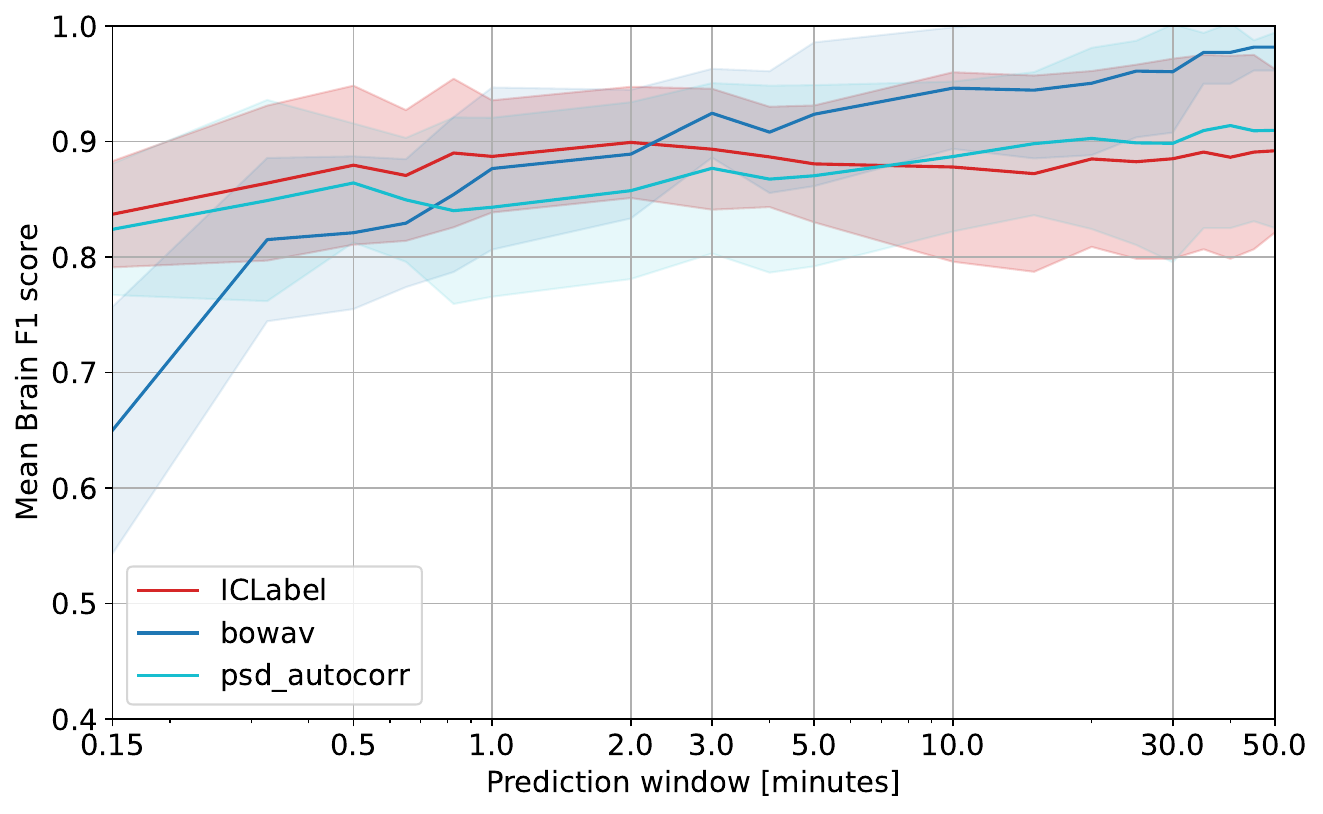}  
	\caption{Brain F1 (mean $\pm$ std) on test Imagined Emotion Study subjects. Logistic regression classifier cross-validated with segment length $l_\text{val} = 5$ minutes.}  
	\label{fig:logistic-5min-emotion}  
\end{figure}

\begin{figure}[htb]  
	\centering  
	\includegraphics[width=1\linewidth]{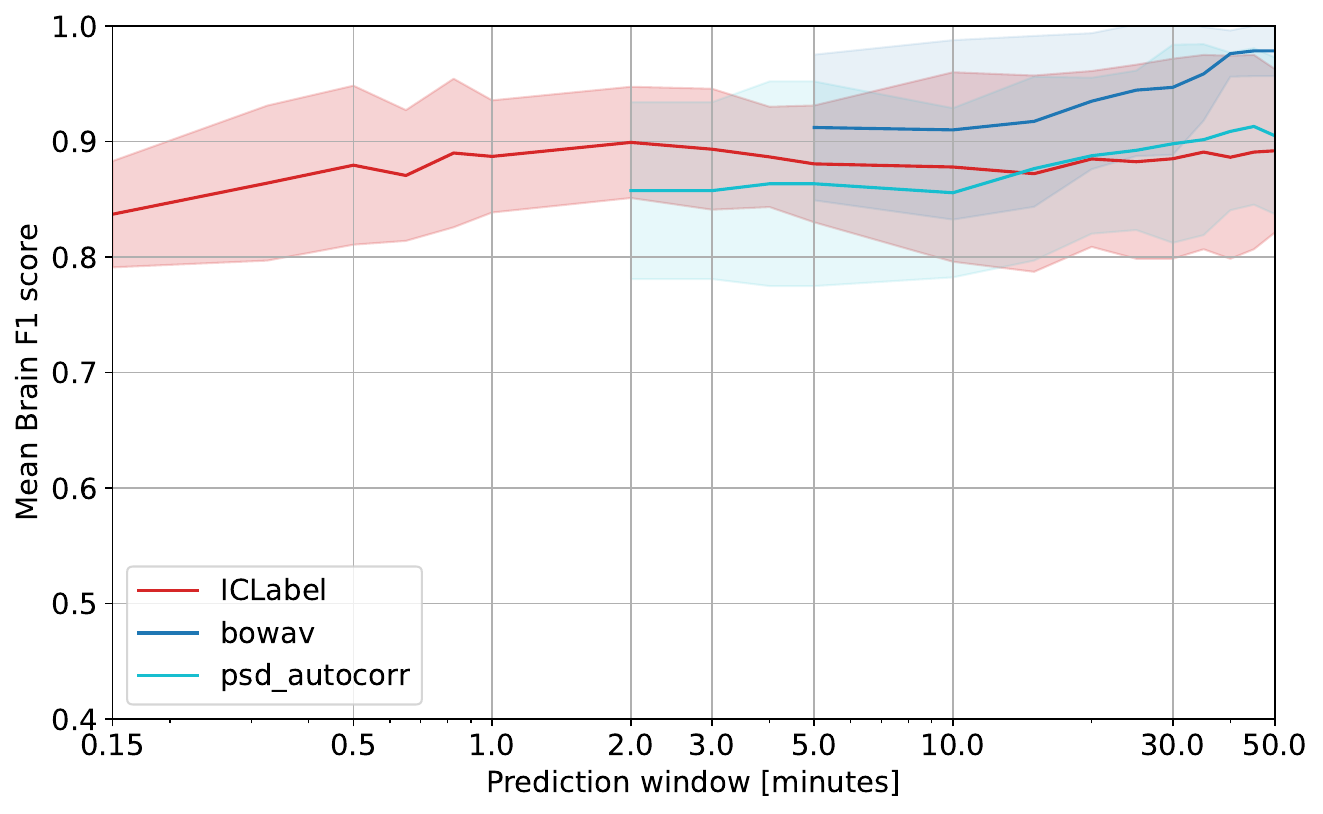}  
	\caption{Brain F1 (mean $\pm$ std) on test Imagined Emotion Study subjects. Logistic regression classifier cross-validated with segment length $l_\text{val} = 50$ minutes.}  
	\label{fig:logistic-50min-emotion}  
\end{figure}

\begin{figure}[htb]  
	\centering  
	\includegraphics[width=1\linewidth]{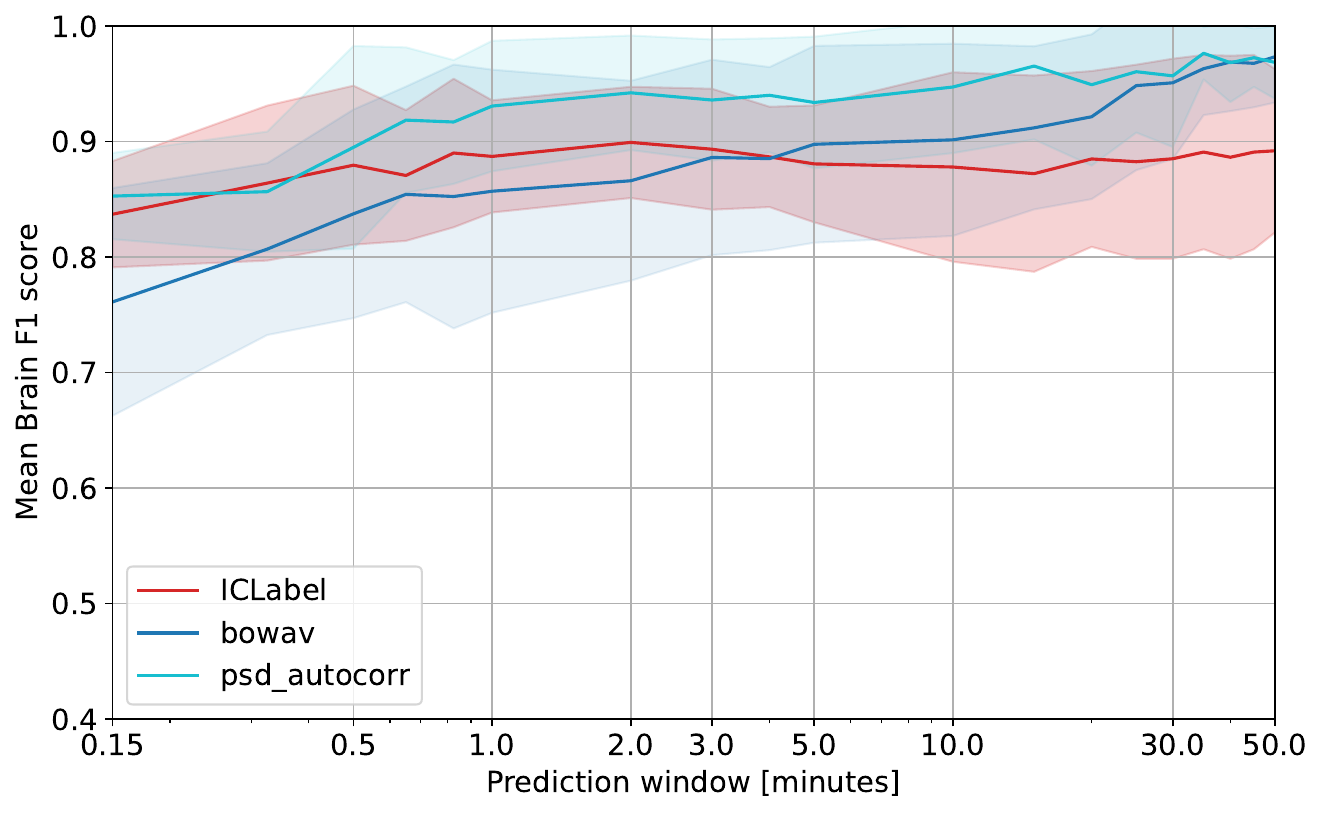}  
	\caption{Brain F1 (mean $\pm$ std) on test Imagined Emotion Study subjects. Random forest classifier cross-validated with segment length $l_\text{val} = 5$ minutes.}  
	\label{fig:randomforest-5min-emotion}  
\end{figure}

\begin{figure}[htb]  
	\centering  
	\includegraphics[width=1\linewidth]{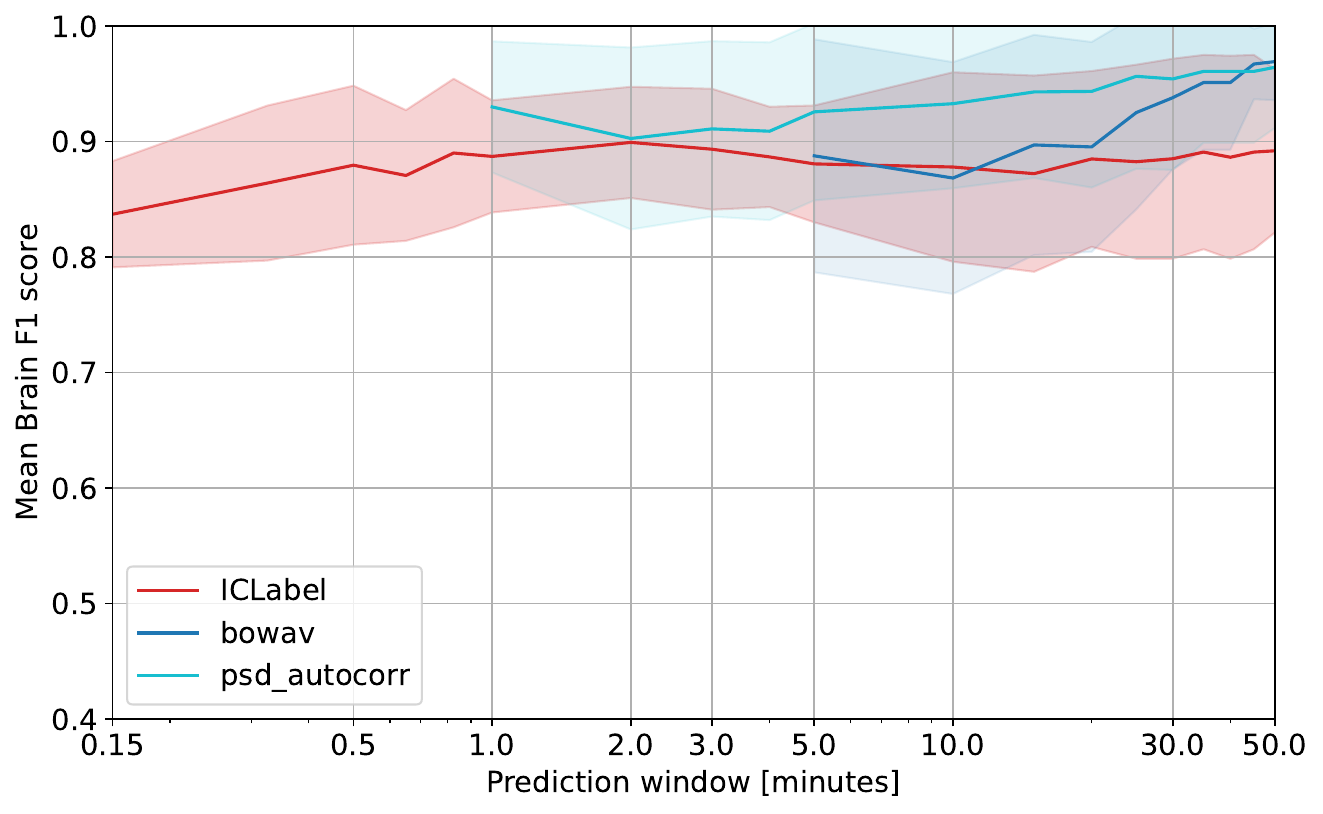}  
	\caption{Brain F1 (mean $\pm$ std) on test Imagined Emotion Study subjects. Random forest classifier cross-validated with segment length $l_\text{val} = 50$ minutes.}  
	\label{fig:randomforest-50min-emotion}  
\end{figure}

\begin{figure}[htb]  
	\centering  
	\includegraphics[width=1\linewidth]{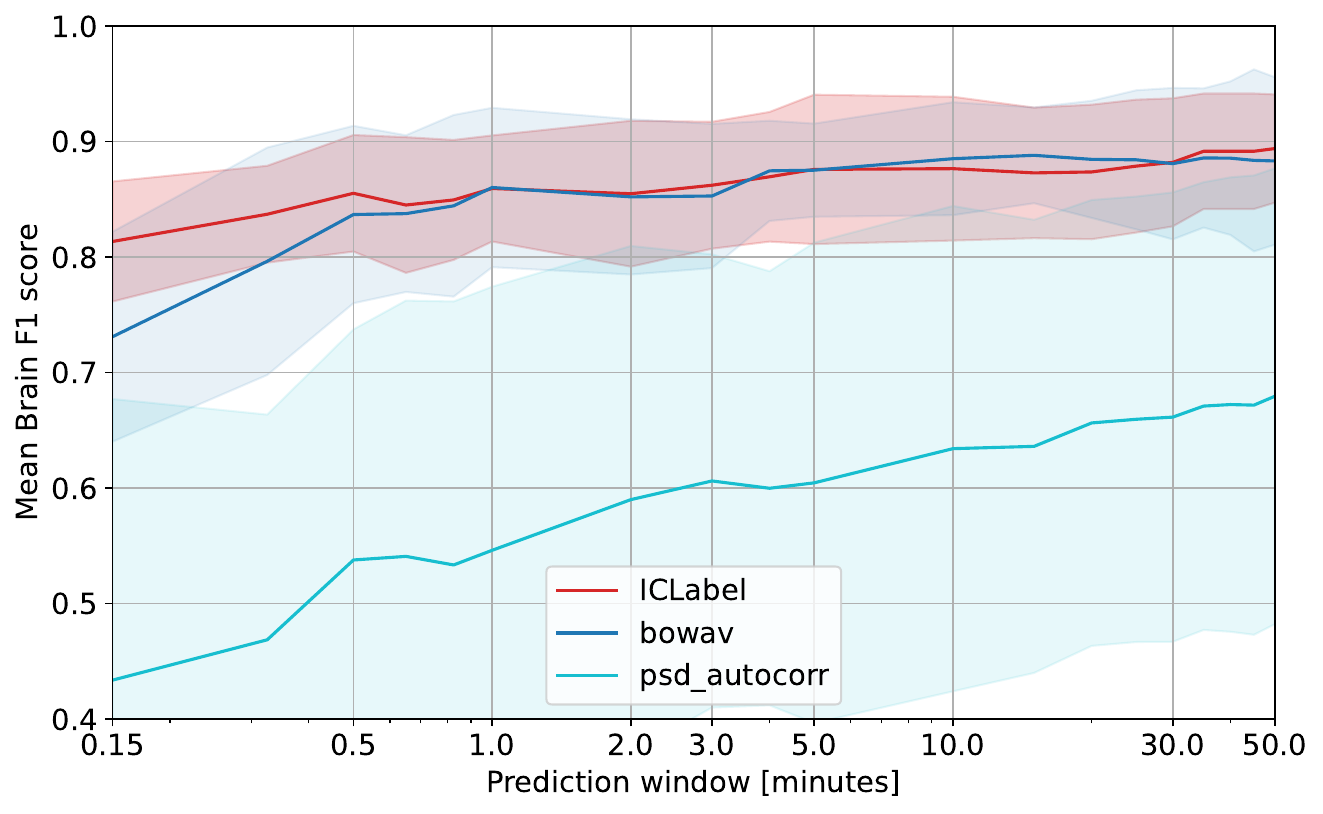}  
	\caption{Brain F1 (mean $\pm$ std) on Cue. Logistic regression classifier cross-validated with segment length $l_\text{val} = 5$ minutes.}  
	\label{fig:logistic-5min-cue}  
\end{figure}

\begin{figure}[htb]  
	\centering  
	\includegraphics[width=1\linewidth]{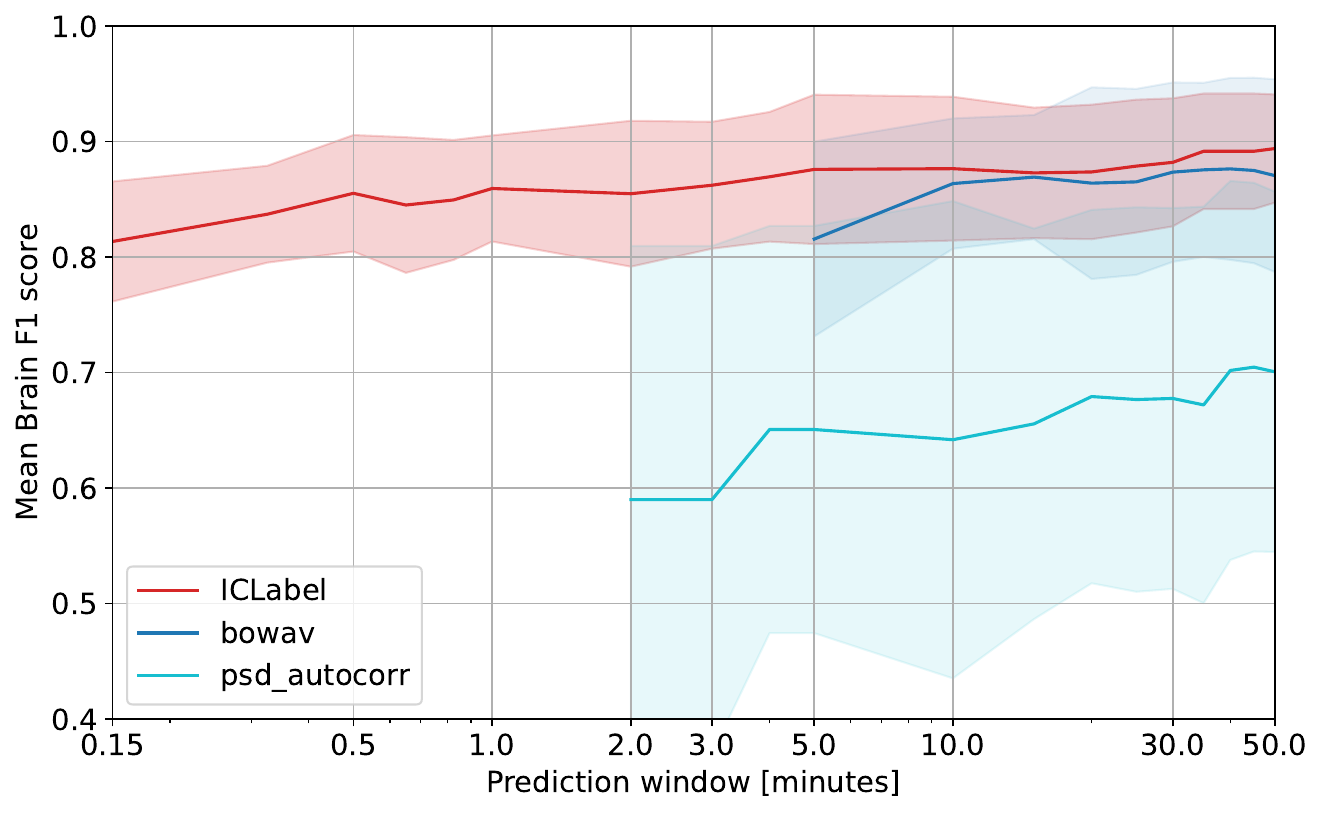}  
	\caption{Brain F1 (mean $\pm$ std) on Cue. Logistic regression classifier cross-validated with segment length $l_\text{val} = 50$ minutes.}  
	\label{fig:logistic-50min-cue}  
\end{figure}

\Cref{fig:logistic-5min-emotion,fig:logistic-50min-emotion,fig:randomforest-5min-emotion,fig:randomforest-50min-emotion} show the Brain F1 score on the test subjects of the Emotion Study dataset, and \Cref{fig:logistic-5min-cue,fig:logistic-50min-cue} show the Brain F1 score of the logistic regression classifiers on Cue, as a function of the length of the prediction window.  

\section{Threshold-Free Comparison of All Methods}
\label{app:auc-all}

\Cref{tab:auc-all} reports, for every method and dataset, the area under the brain-vs-non-brain ROC curve (AUC), which does not depend on a decision threshold or on the class balance. The ICs and prediction windows are those of \Cref{tab:emotion-f1,tab:cue-f1,tab:epic-f1}.

\begin{table}[htb]
	\centering
	\caption{Brain-vs-non-brain AUC (mean~$\pm$~bootstrap standard error over 2,000 resamples of ICs), pooled over the expert-labeled ICs of each dataset, at the prediction windows of \Cref{tab:emotion-f1,tab:cue-f1,tab:epic-f1} (EPIC: 10~minutes for all methods). The score is the Brain-class probability for the random forests and ICLabel, and the Brain log-odds for the logistic regressions, whose probabilities saturate for \texttt{psd\_autocorr}. Best value per column in bold.}
	\label{tab:auc-all}
	\small
	\setlength{\tabcolsep}{3pt}
	\resizebox{\columnwidth}{!}{%
		\begin{tabular}{llccc}
			\toprule
			Method & $l_\text{val}$ & Emotion Study & Cue & EPIC \\
			\midrule
			\multirow{2}{*}{BoWav, logistic} & 5 & $0.976 \pm 0.008$ & $0.899 \pm 0.017$ & $\mathbf{0.855 \pm 0.003}$ \\
			& 50 & $\mathbf{0.999 \pm 0.001}$ & $0.923 \pm 0.016$ & $0.853 \pm 0.003$ \\
			\multirow{2}{*}{BoWav, random forest} & 5 & $0.972 \pm 0.009$ & $0.920 \pm 0.015$ & $0.847 \pm 0.003$ \\
			& 50 & $0.997 \pm 0.002$ & $0.936 \pm 0.014$ & $0.841 \pm 0.003$ \\
			\midrule
			\multirow{2}{*}{\texttt{psd\_autocorr}, logistic} & 5 & $0.953 \pm 0.012$ & $0.916 \pm 0.017$ & $0.817 \pm 0.004$ \\
			& 50 & $0.992 \pm 0.004$ & $0.924 \pm 0.016$ & $0.822 \pm 0.004$ \\
			\multirow{2}{*}{\texttt{psd\_autocorr}, random forest} & 5 & $0.989 \pm 0.006$ & $0.924 \pm 0.014$ & $0.828 \pm 0.004$ \\
			& 50 & $0.995 \pm 0.003$ & $0.926 \pm 0.016$ & $0.818 \pm 0.003$ \\
			\midrule
			\multirow{2}{*}{ICLabel} & 5\,min window & $0.989 \pm 0.005$ & $0.946 \pm 0.011$ & \multirow{2}{*}{$0.812 \pm 0.004$} \\
			& 50\,min window & $0.993 \pm 0.004$ & $\mathbf{0.950 \pm 0.011}$ & \\
			\bottomrule
		\end{tabular}%
	}
\end{table}

\section{Feature Importance for All Classifiers and Datasets}  
\label{app:shap-all}  

This section shows the top-10 positive and negative Brain-class SHAP centroids (\cref{subsec:feature-importance}) for the remaining combinations of classifier and evaluation dataset, ordered by dataset (Emotion Study, Cue, EPIC), then classifier (logistic regression, random forest), then $l_\text{val}$ (5 and 50~min). For the classifiers validated on 50-minute segments (majority vote), the explained model is the per-segment classifier. The layout is as in \cref{fig:shap-positive}, and the rate ratios are computed over all segments of the corresponding evaluation dataset. The example windows come from a randomly chosen test subject of each dataset, shared by the positive and negative figures: subject 6 for the Emotion Study, subject 11 for Cue, and EEG segment 771 for EPIC. Panels that read ``no matched window'' correspond to centroids to which no window of the selected subject was assigned. For the Emotion Study, a high cosine similarity between a window and a centroid can reflect a matching constant offset rather than a matching waveform: the Emotion Study ICs retain a constant offset from the recordings, and the cosine similarity used for the assignment is not invariant to it.  

\begin{figure*}[p]  
	\centering  
	\includegraphics[width=\textwidth]{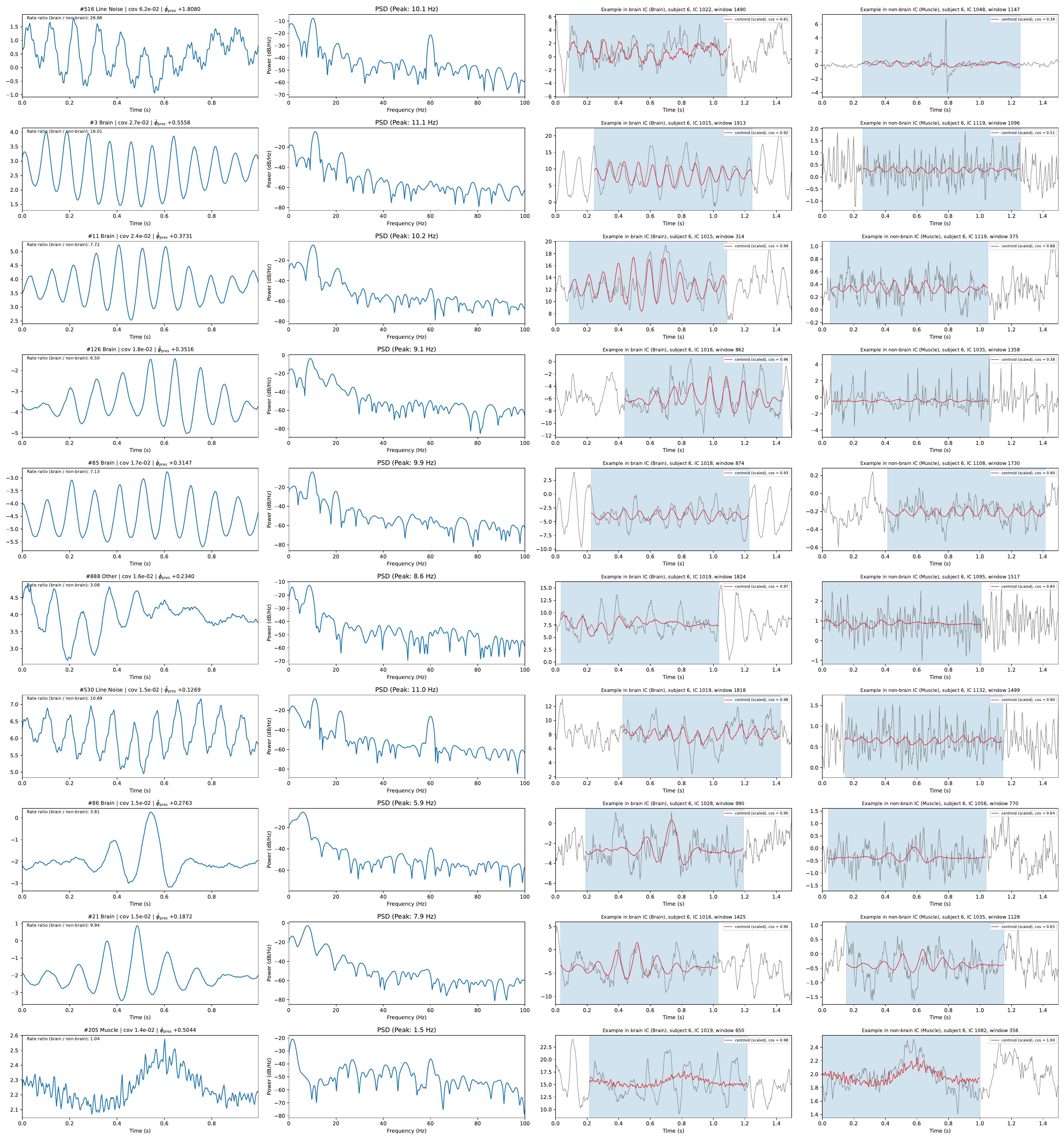}  
	\caption{Top-10 SHAP-positive centroids for the Brain class (logistic regression, $l_\text{val}=5$~min, Emotion Study dataset). Layout as in \cref{fig:shap-positive}.}  
	\label{fig:shap-positive-logistic-emotion_study}  
\end{figure*}

\begin{figure*}[p]  
	\centering  
	\includegraphics[width=\textwidth]{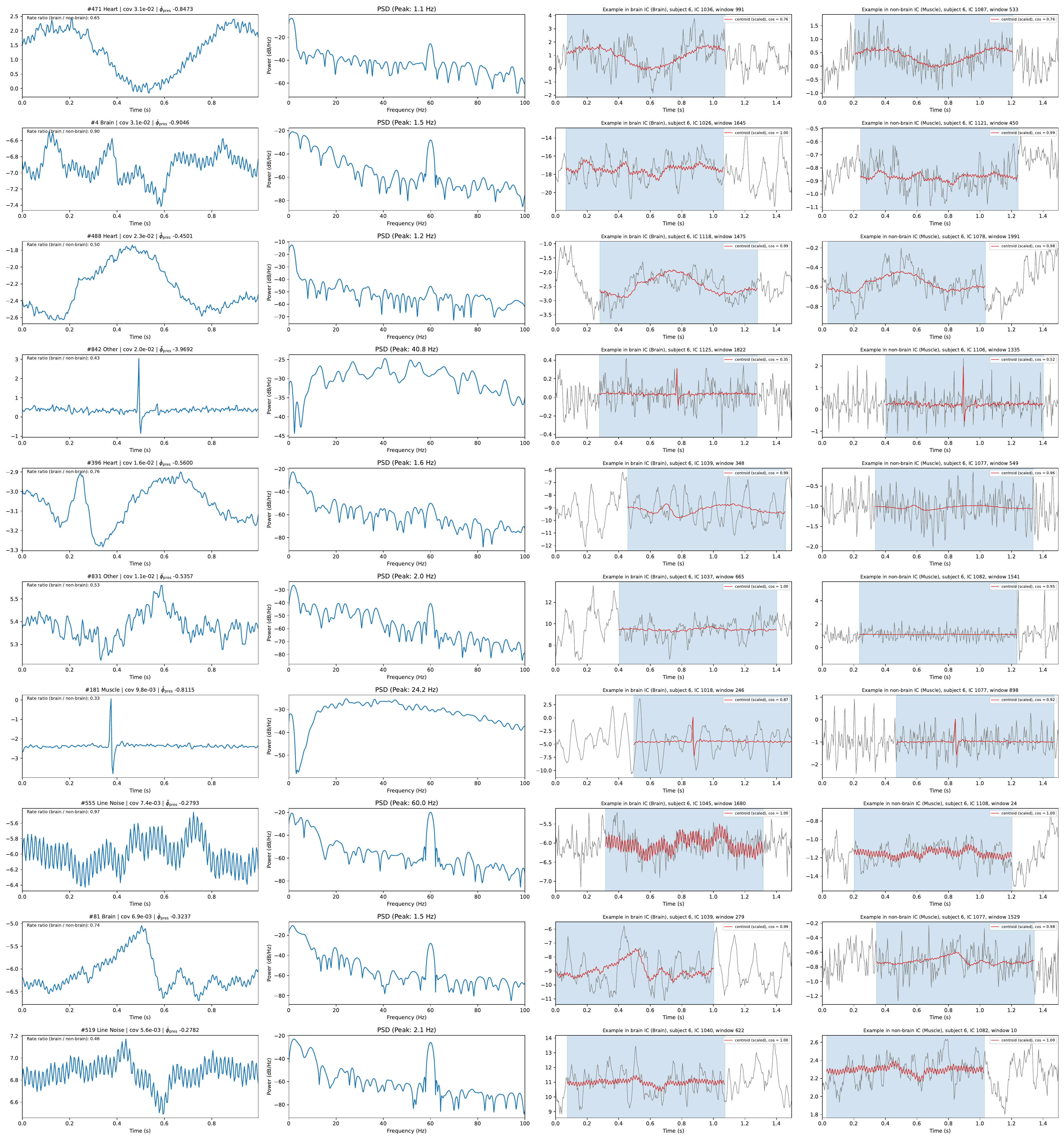}  
	\caption{Top-10 SHAP-negative  centroids for the Brain class (logistic regression, $l_\text{val}=5$~min, Emotion Study dataset). Layout as in \cref{fig:shap-positive}.}  
	\label{fig:shap-negative-logistic-emotion_study}  
\end{figure*}

\begin{figure*}[p]  
	\centering  
	\includegraphics[width=\textwidth]{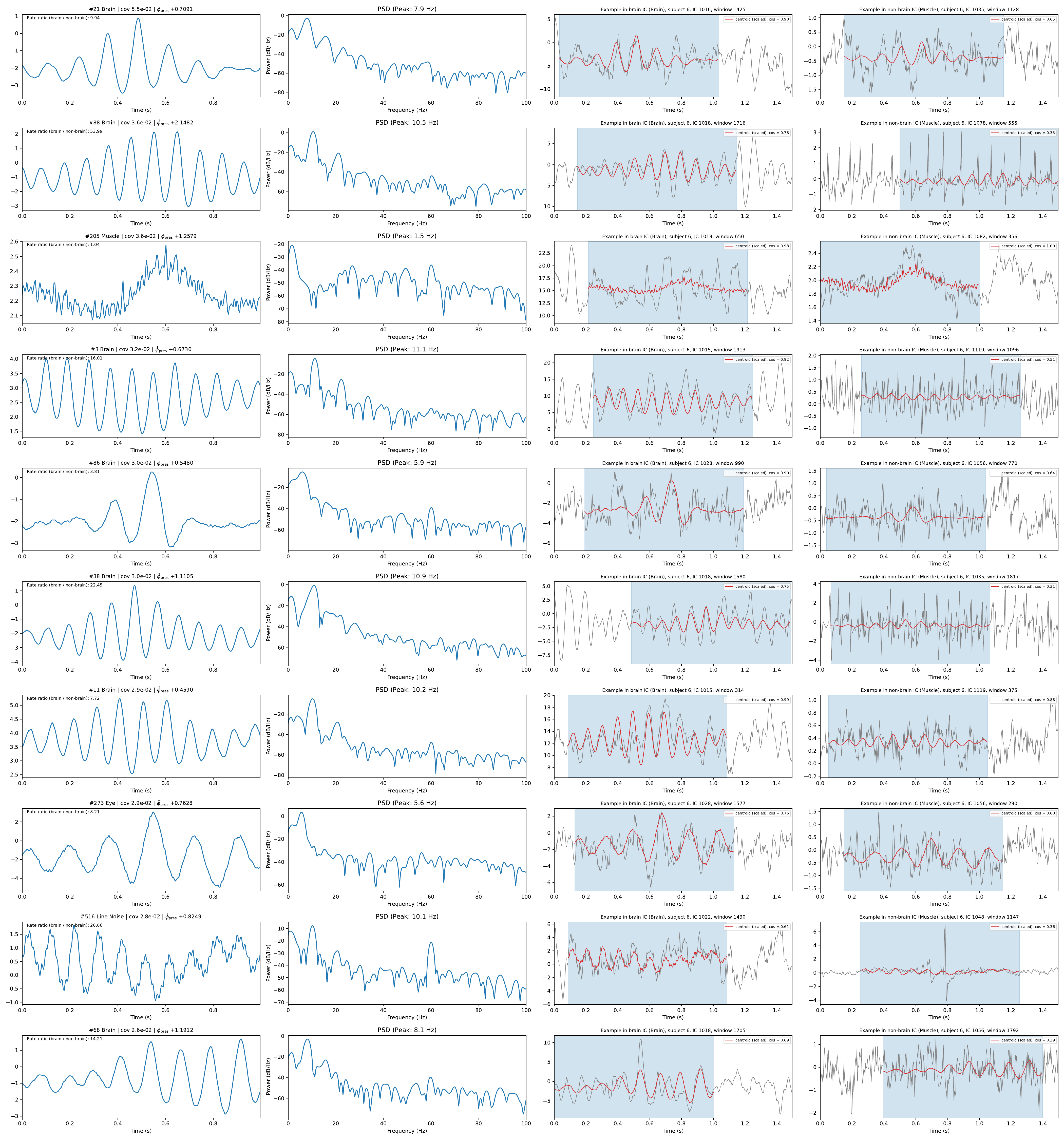}  
	\caption{Top-10 SHAP-positive centroids for the Brain class (logistic regression, $l_\text{val}=50$~min, Emotion Study dataset). Layout as in \cref{fig:shap-positive}.}  
	\label{fig:shap-positive-logistic-emotion_study-50min}  
\end{figure*}

\begin{figure*}[p]  
	\centering  
	\includegraphics[width=\textwidth]{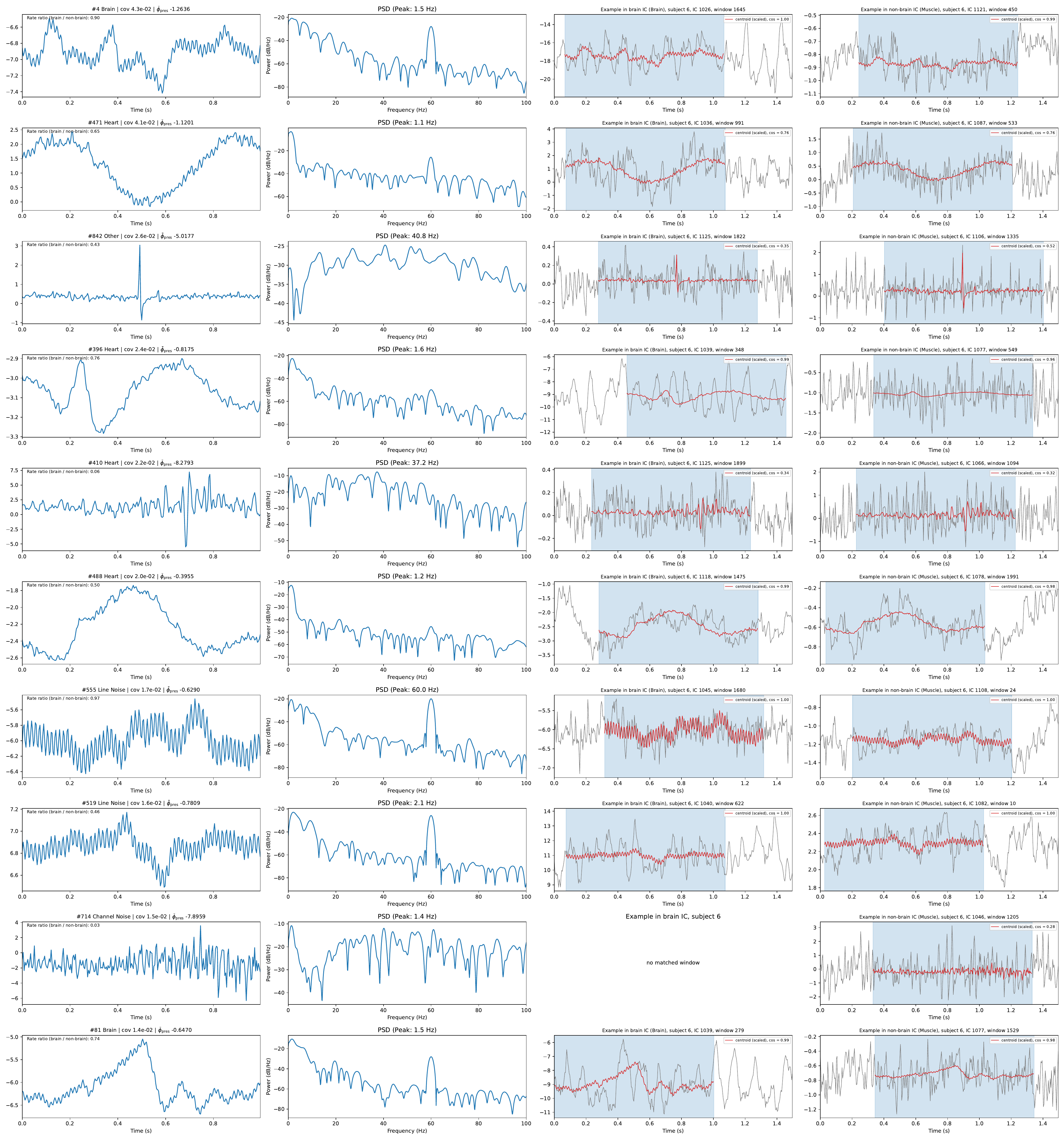}  
	\caption{Top-10 SHAP-negative  centroids for the Brain class (logistic regression, $l_\text{val}=50$~min, Emotion Study dataset). Layout as in \cref{fig:shap-positive}.}  
	\label{fig:shap-negative-logistic-emotion_study-50min}  
\end{figure*}

\begin{figure*}[p]  
	\centering  
	\includegraphics[width=\textwidth]{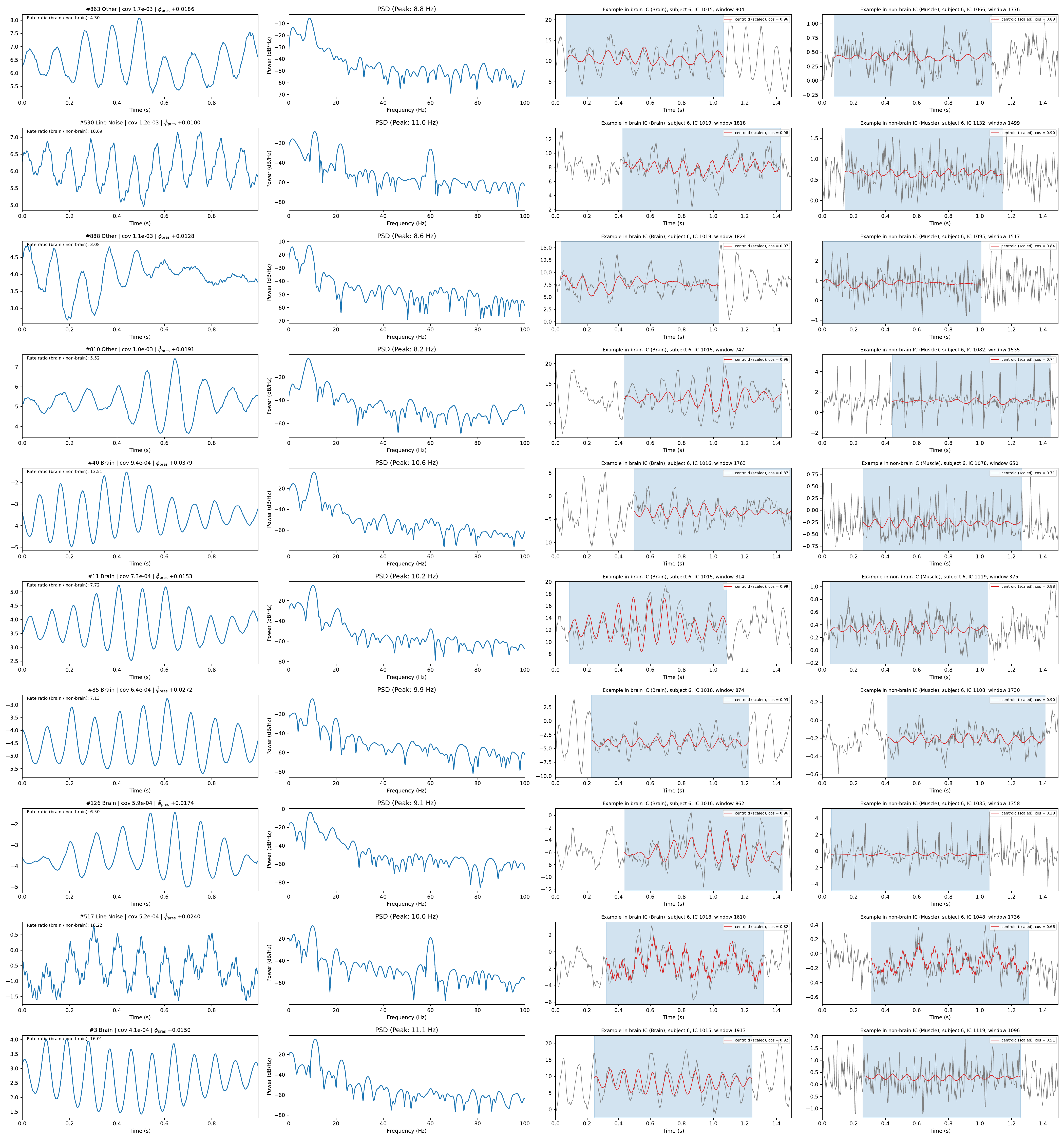}  
	\caption{Top-10 SHAP-positive centroids for the Brain class (random forest, $l_\text{val}=5$~min, Emotion Study dataset). Layout as in \cref{fig:shap-positive}.}  
	\label{fig:shap-positive-random_forest-emotion_study}  
\end{figure*}

\begin{figure*}[p]  
	\centering  
	\includegraphics[width=\textwidth]{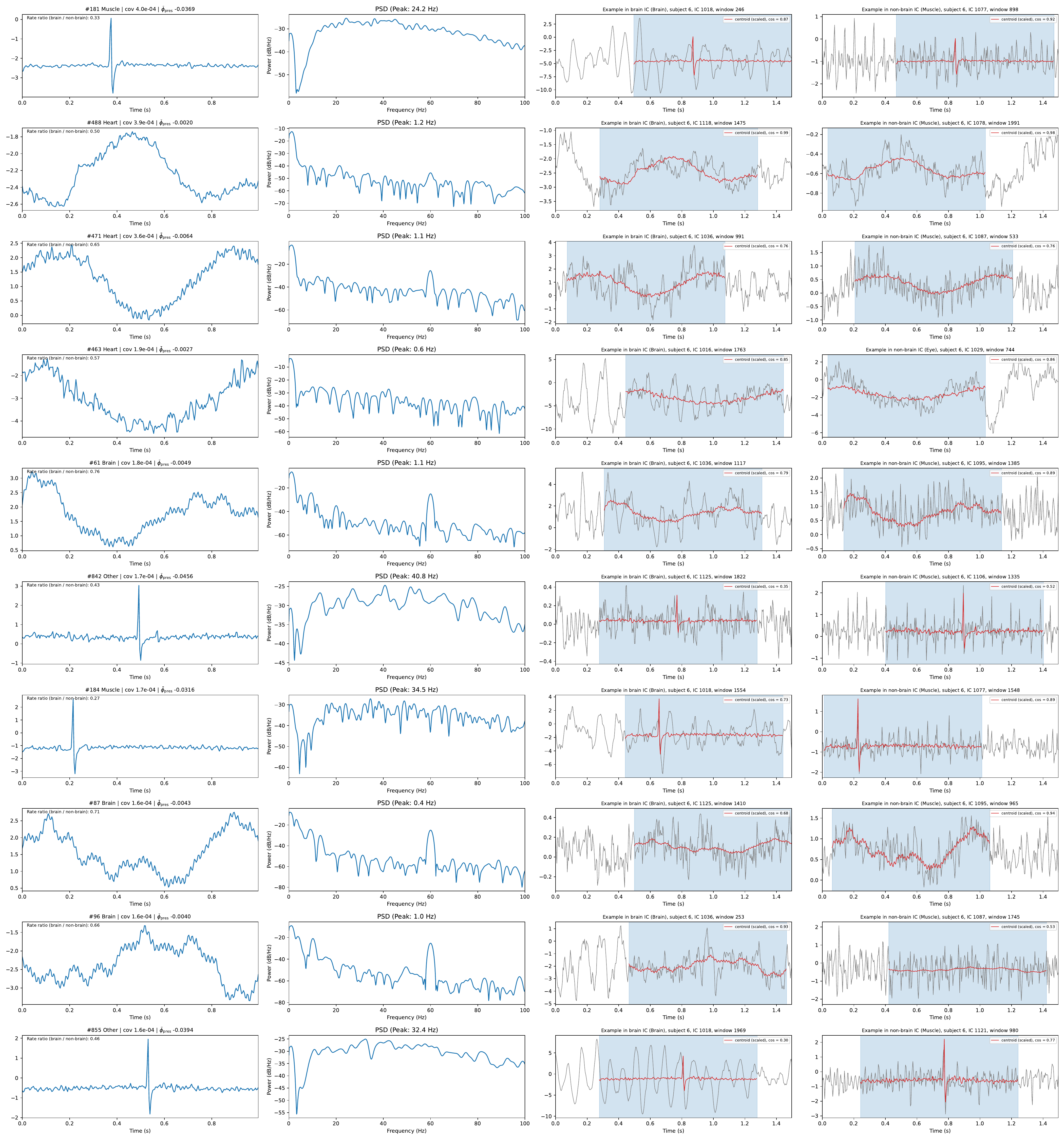}  
	\caption{Top-10 SHAP-negative  centroids for the Brain class (random forest, $l_\text{val}=5$~min, Emotion Study dataset). Layout as in \cref{fig:shap-positive}.}  
	\label{fig:shap-negative-random_forest-emotion_study}  
\end{figure*}

\begin{figure*}[p]  
	\centering  
	\includegraphics[width=\textwidth]{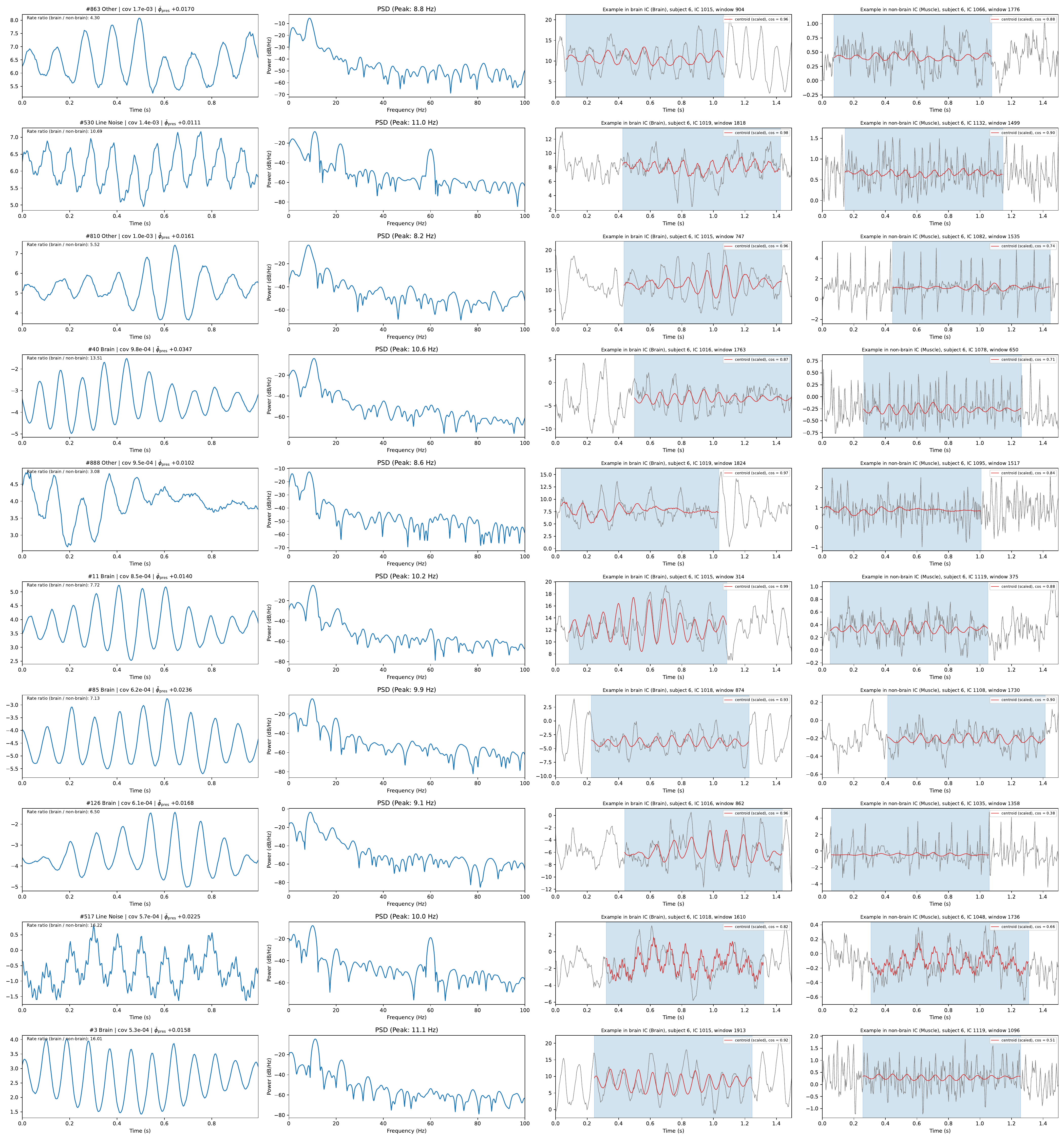}  
	\caption{Top-10 SHAP-positive centroids for the Brain class (random forest, $l_\text{val}=50$~min, Emotion Study dataset). Layout as in \cref{fig:shap-positive}.}  
	\label{fig:shap-positive-random_forest-emotion_study-50min}  
\end{figure*}

\begin{figure*}[p]  
	\centering  
	\includegraphics[width=\textwidth]{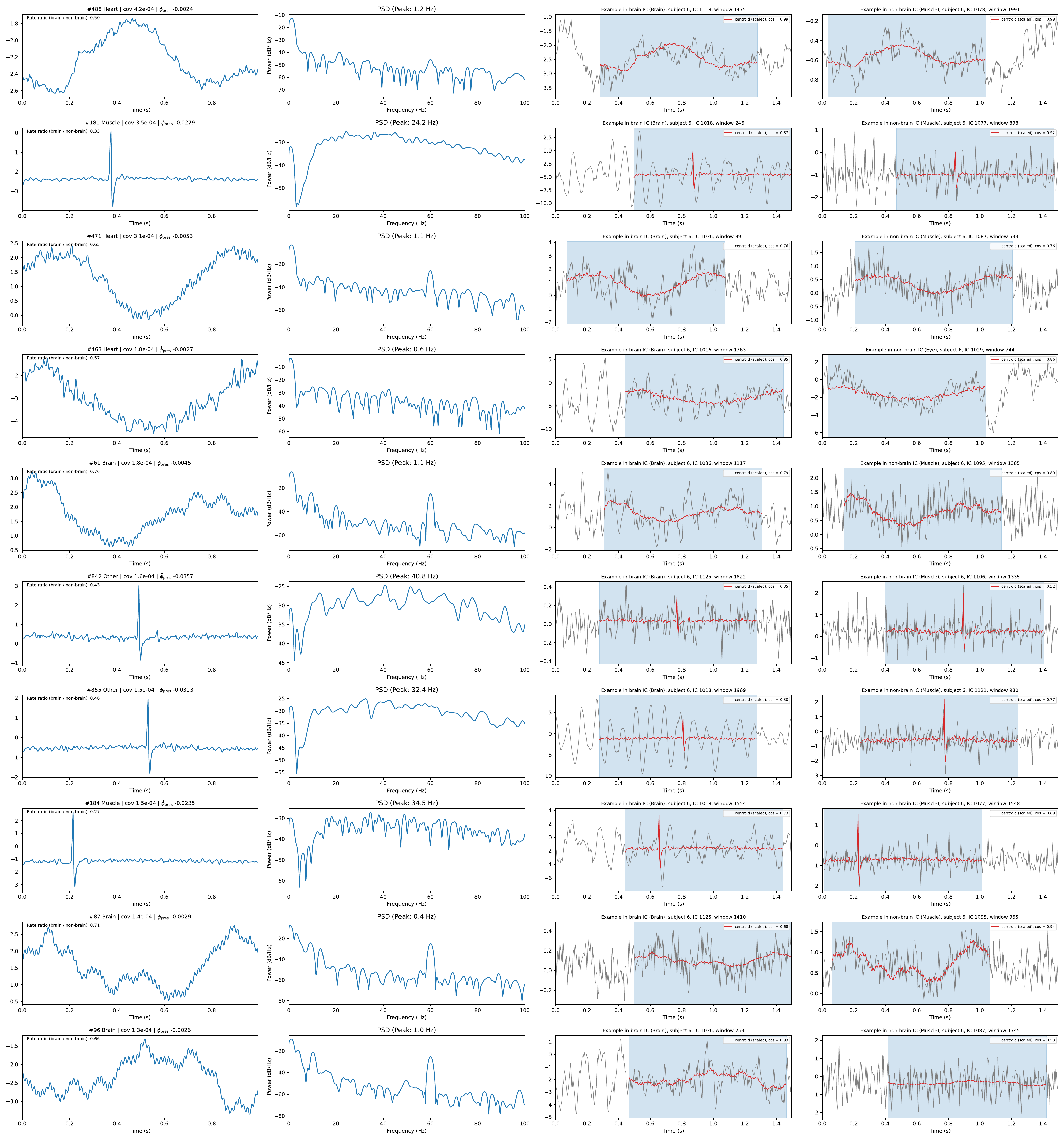}  
	\caption{Top-10 SHAP-negative  centroids for the Brain class (random forest, $l_\text{val}=50$~min, Emotion Study dataset). Layout as in \cref{fig:shap-positive}.}  
	\label{fig:shap-negative-random_forest-emotion_study-50min}  
\end{figure*}

\begin{figure*}[p]  
	\centering  
	\includegraphics[width=\textwidth]{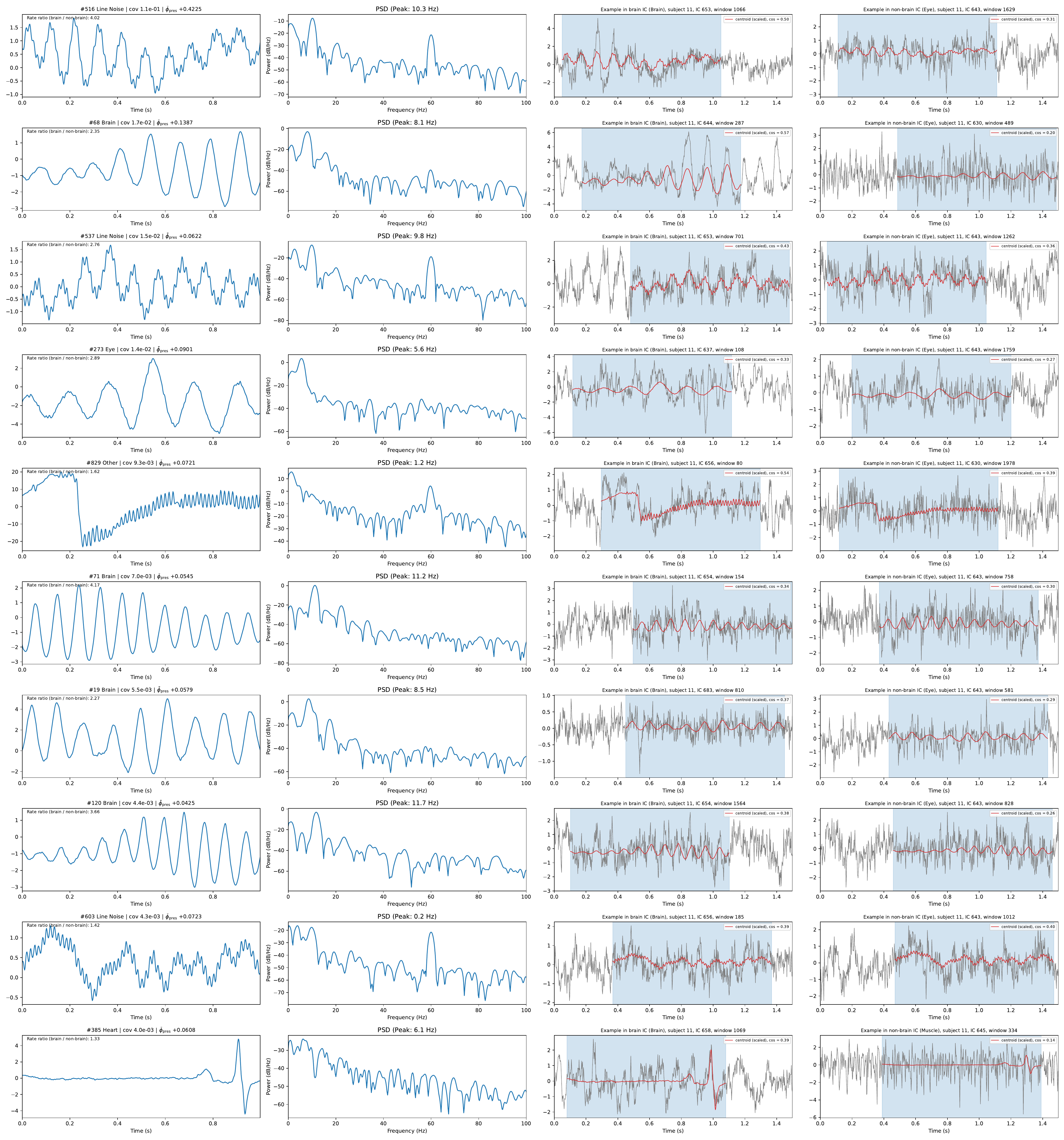}  
	\caption{Top-10 SHAP-positive centroids for the Brain class (logistic regression, $l_\text{val}=5$~min, Cue dataset). Layout as in \cref{fig:shap-positive}.}  
	\label{fig:shap-positive-logistic-cue}  
\end{figure*}

\begin{figure*}[p]  
	\centering  
	\includegraphics[width=\textwidth]{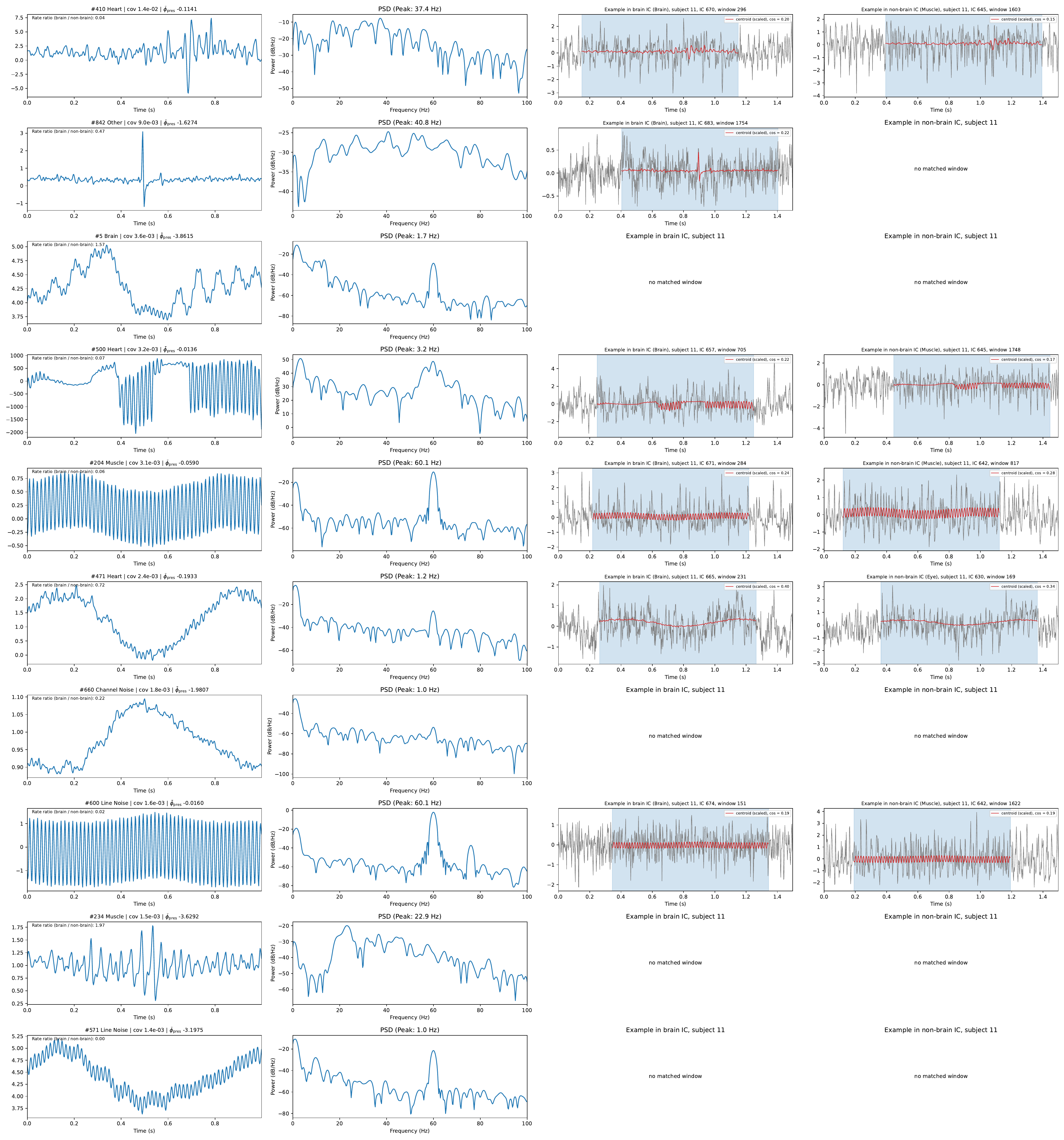}  
	\caption{Top-10 SHAP-negative  centroids for the Brain class (logistic regression, $l_\text{val}=5$~min, Cue dataset). Layout as in \cref{fig:shap-positive}.}  
	\label{fig:shap-negative-logistic-cue}  
\end{figure*}

\begin{figure*}[p]  
	\centering  
	\includegraphics[width=\textwidth]{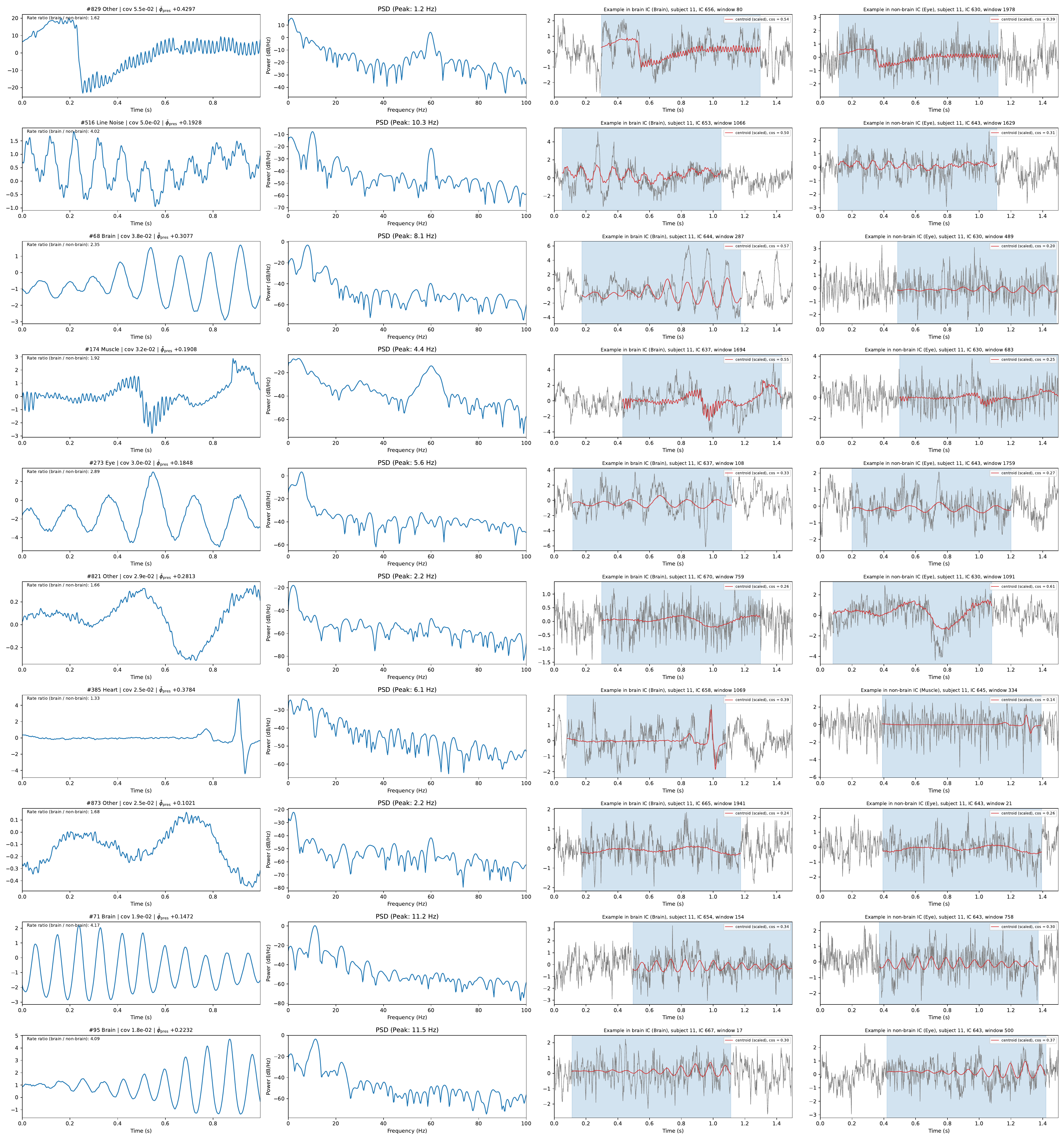}  
	\caption{Top-10 SHAP-positive centroids for the Brain class (logistic regression, $l_\text{val}=50$~min, Cue dataset). Layout as in \cref{fig:shap-positive}.}  
	\label{fig:shap-positive-logistic-cue-50min}  
\end{figure*}

\begin{figure*}[p]  
	\centering  
	\includegraphics[width=\textwidth]{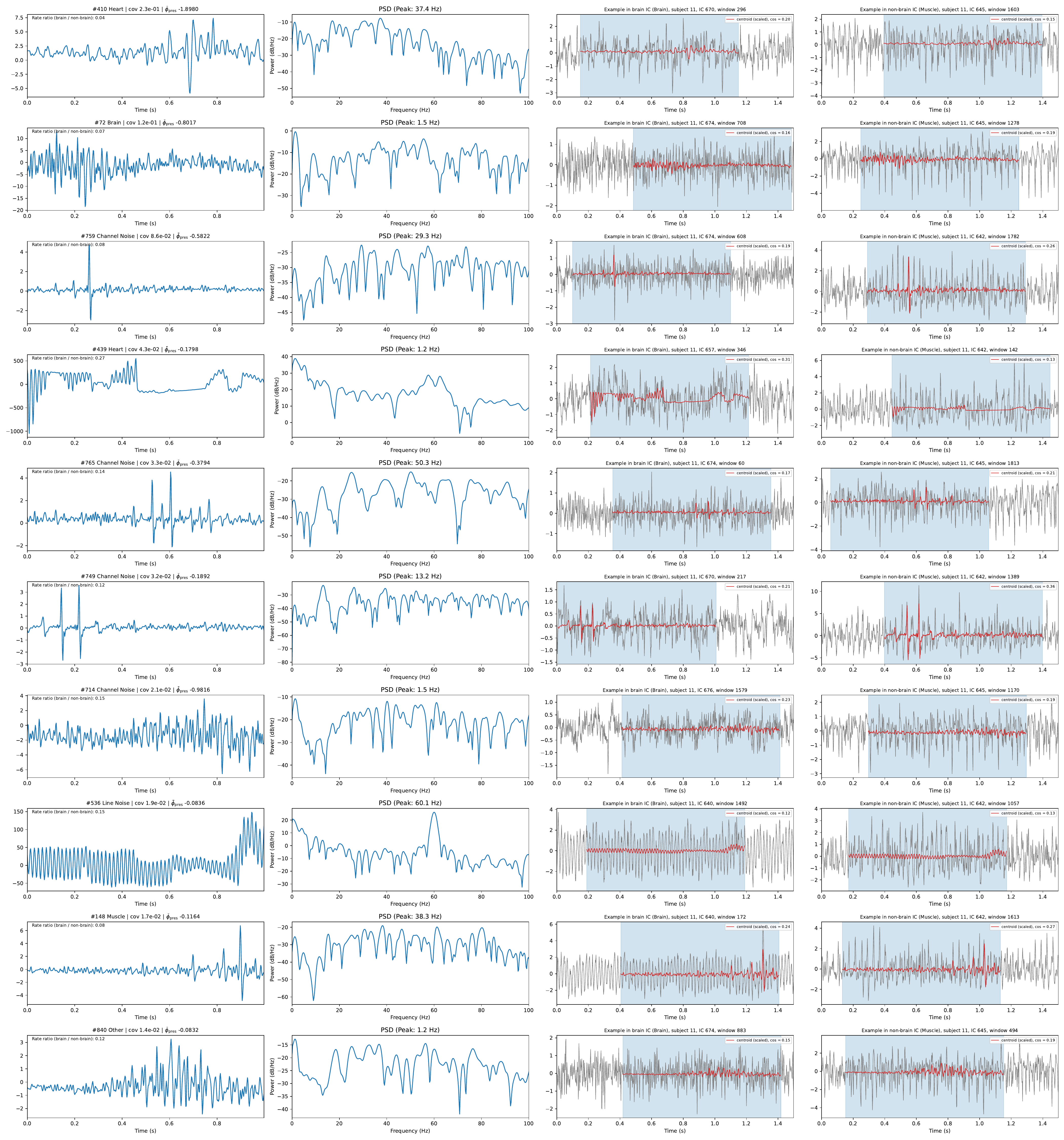}  
	\caption{Top-10 SHAP-negative  centroids for the Brain class (logistic regression, $l_\text{val}=50$~min, Cue dataset). Layout as in \cref{fig:shap-positive}.}  
	\label{fig:shap-negative-logistic-cue-50min}  
\end{figure*}

\begin{figure*}[p]  
	\centering  
	\includegraphics[width=\textwidth]{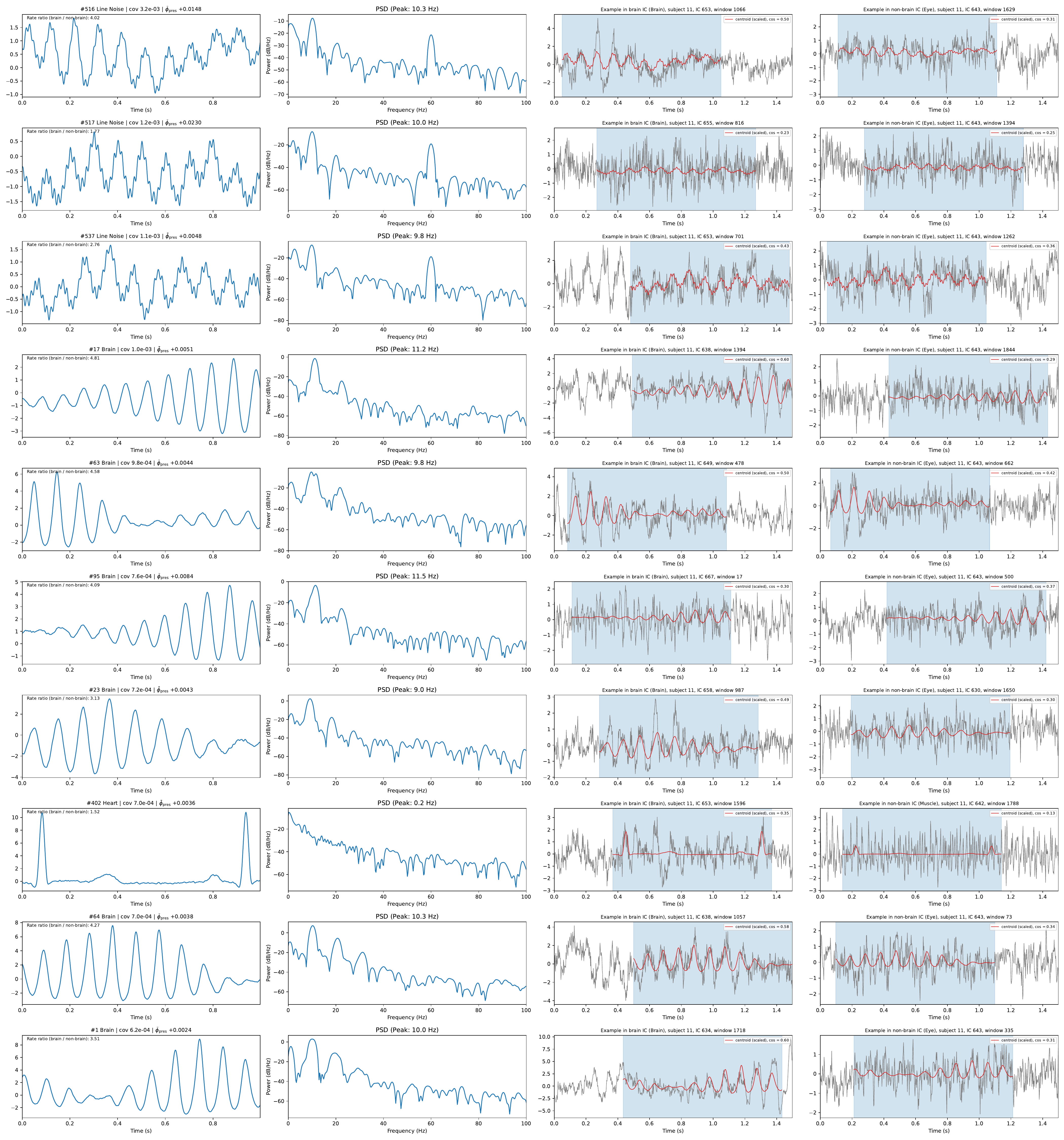}  
	\caption{Top-10 SHAP-positive centroids for the Brain class (random forest, $l_\text{val}=50$~min, Cue dataset). Layout as in \cref{fig:shap-positive}.}  
	\label{fig:shap-positive-random_forest-cue-50min}  
\end{figure*}

\begin{figure*}[p]  
	\centering  
	\includegraphics[width=\textwidth]{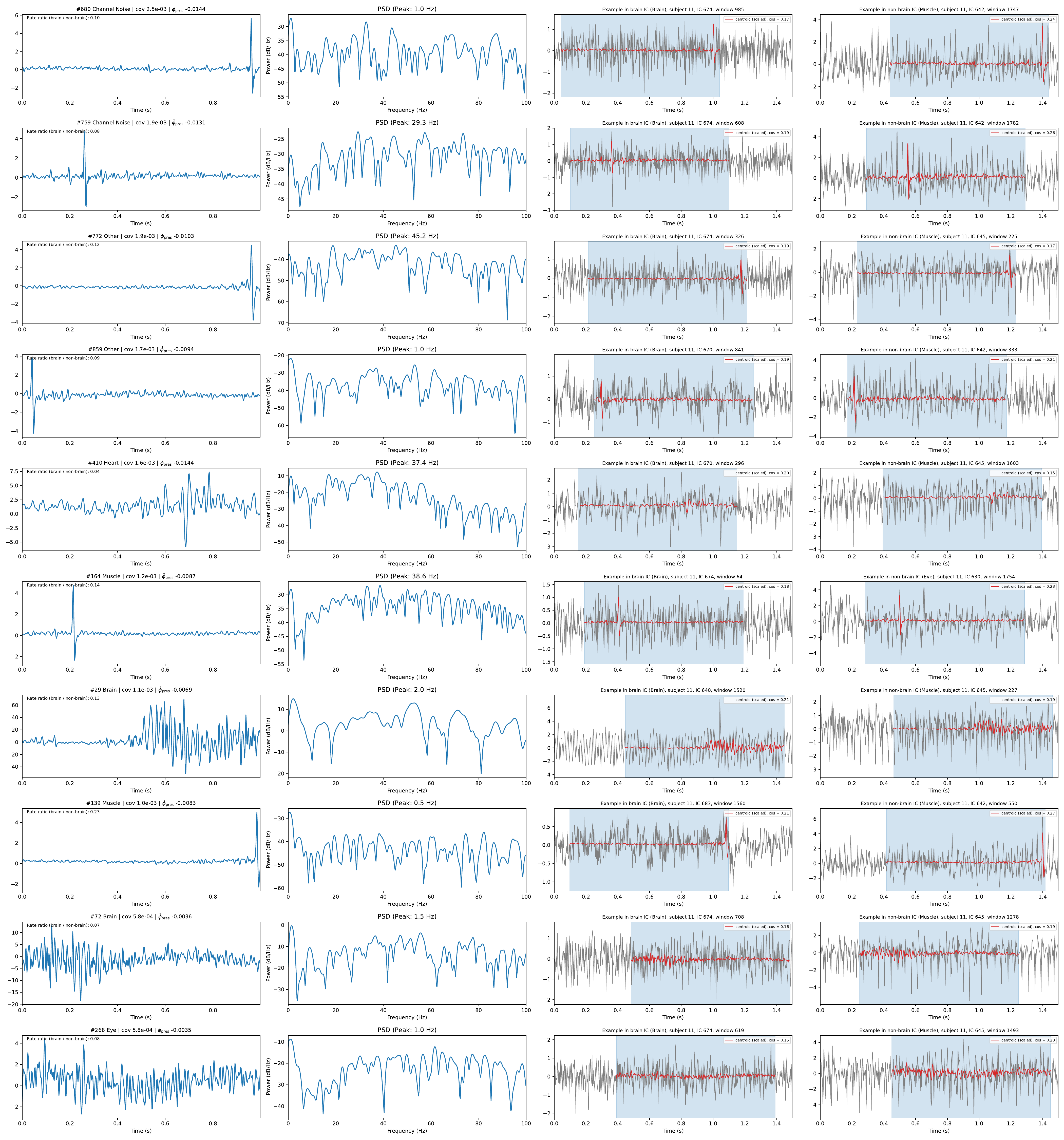}  
	\caption{Top-10 SHAP-negative  centroids for the Brain class (random forest, $l_\text{val}=50$~min, Cue dataset). Layout as in \cref{fig:shap-positive}.}  
	\label{fig:shap-negative-random_forest-cue-50min}  
\end{figure*}

\begin{figure*}[p]  
	\centering  
	\includegraphics[width=\textwidth]{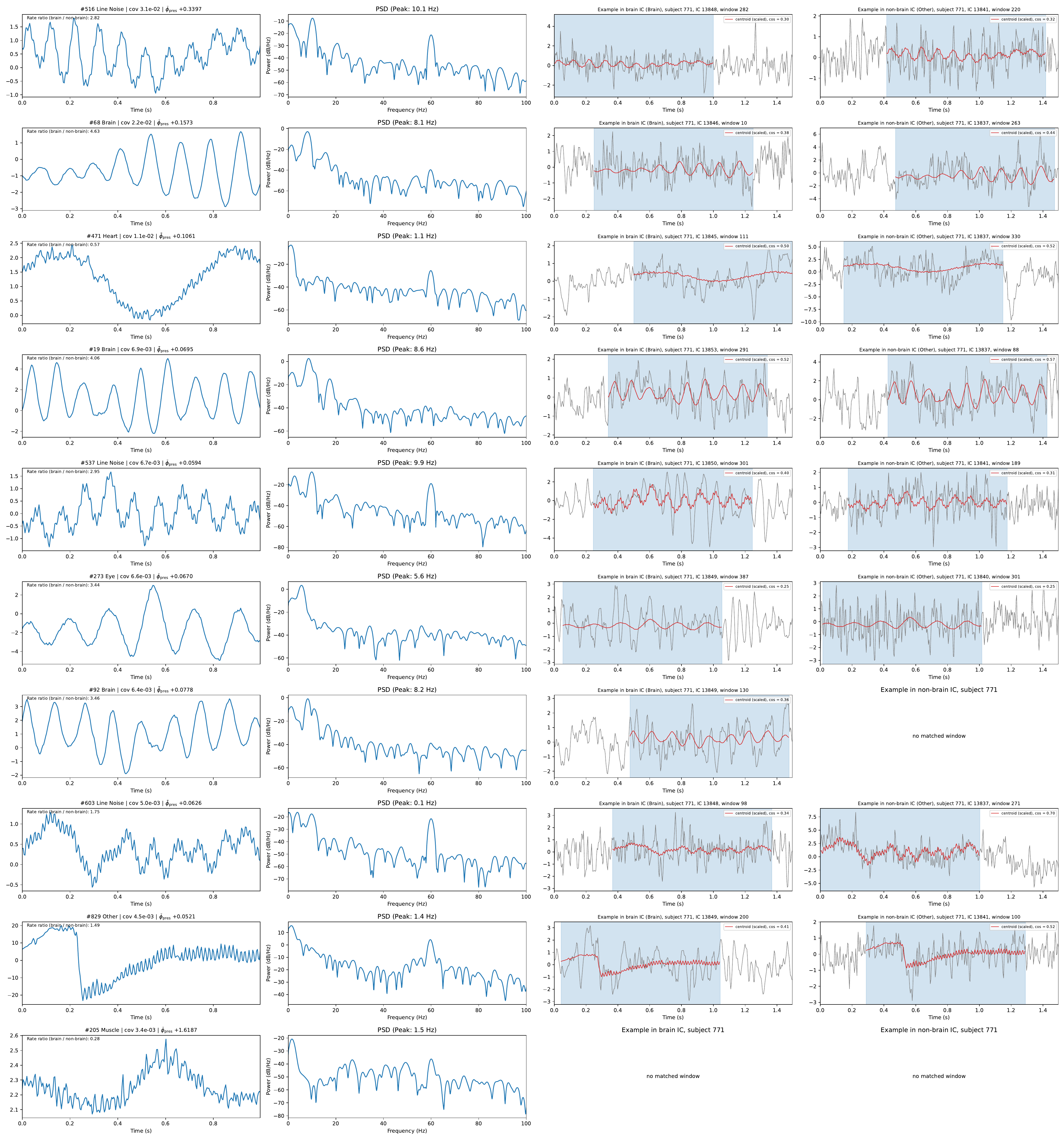}  
	\caption{Top-10 SHAP-positive centroids for the Brain class (logistic regression, $l_\text{val}=5$~min, EPIC dataset). Layout as in \cref{fig:shap-positive}.}  
	\label{fig:shap-positive-logistic-epic}  
\end{figure*}

\begin{figure*}[p]  
	\centering  
	\includegraphics[width=\textwidth]{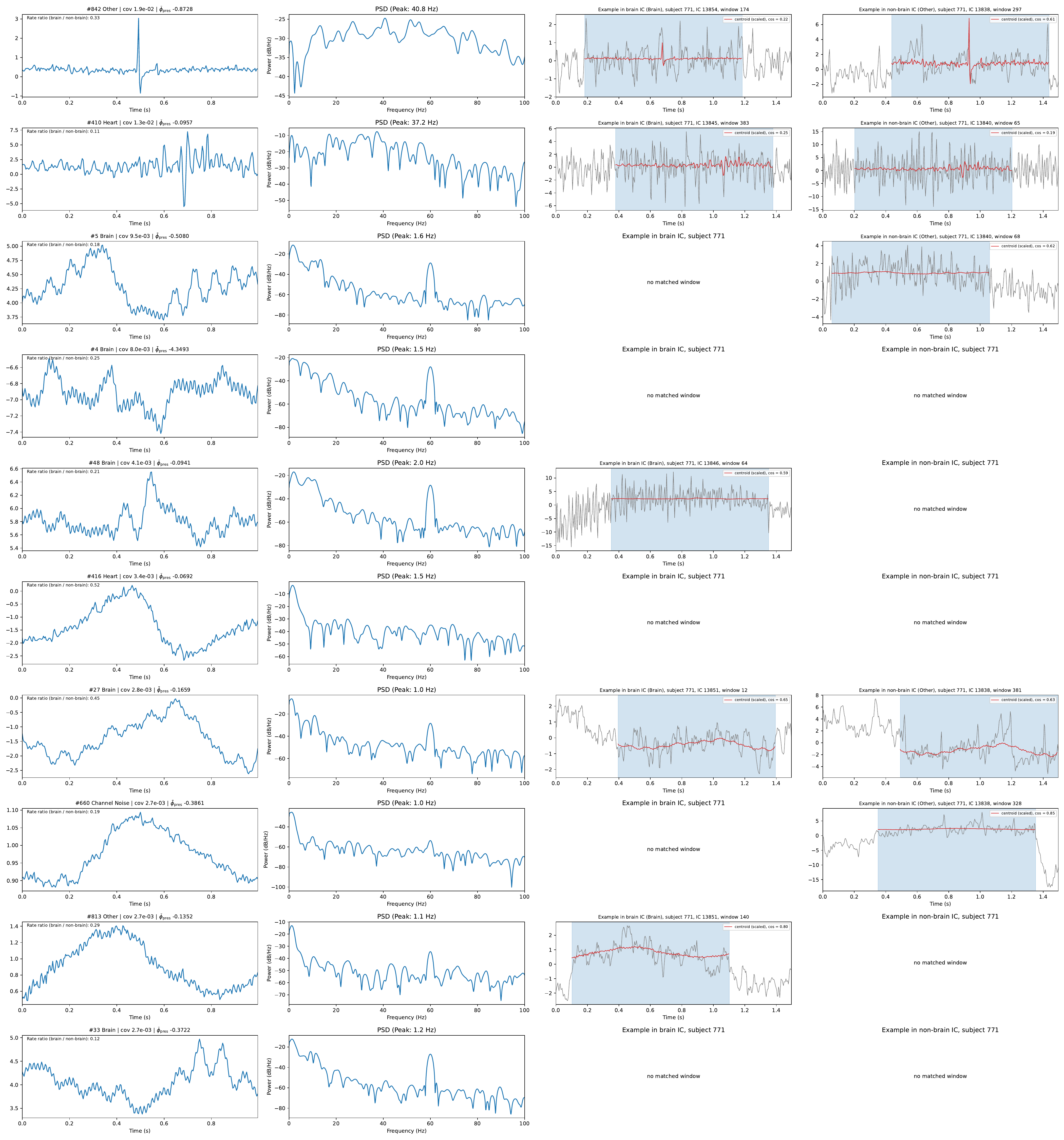}  
	\caption{Top-10 SHAP-negative  centroids for the Brain class (logistic regression, $l_\text{val}=5$~min, EPIC dataset). Layout as in \cref{fig:shap-positive}.}  
	\label{fig:shap-negative-logistic-epic}  
\end{figure*}

\begin{figure*}[p]  
	\centering  
	\includegraphics[width=\textwidth]{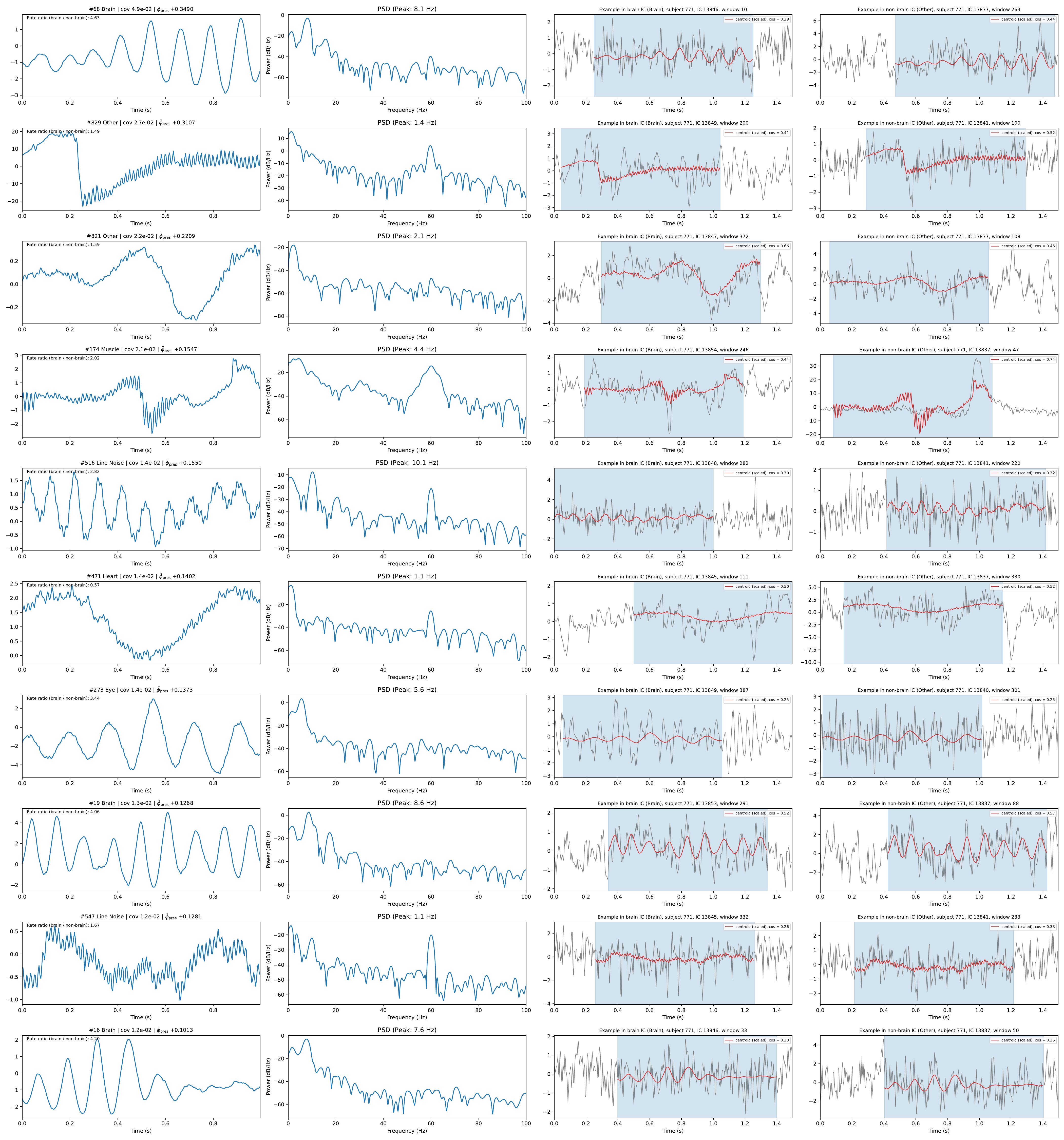}  
	\caption{Top-10 SHAP-positive centroids for the Brain class (logistic regression, $l_\text{val}=50$~min, EPIC dataset). Layout as in \cref{fig:shap-positive}.}  
	\label{fig:shap-positive-logistic-epic-50min}  
\end{figure*}

\begin{figure*}[p]  
	\centering  
	\includegraphics[width=\textwidth]{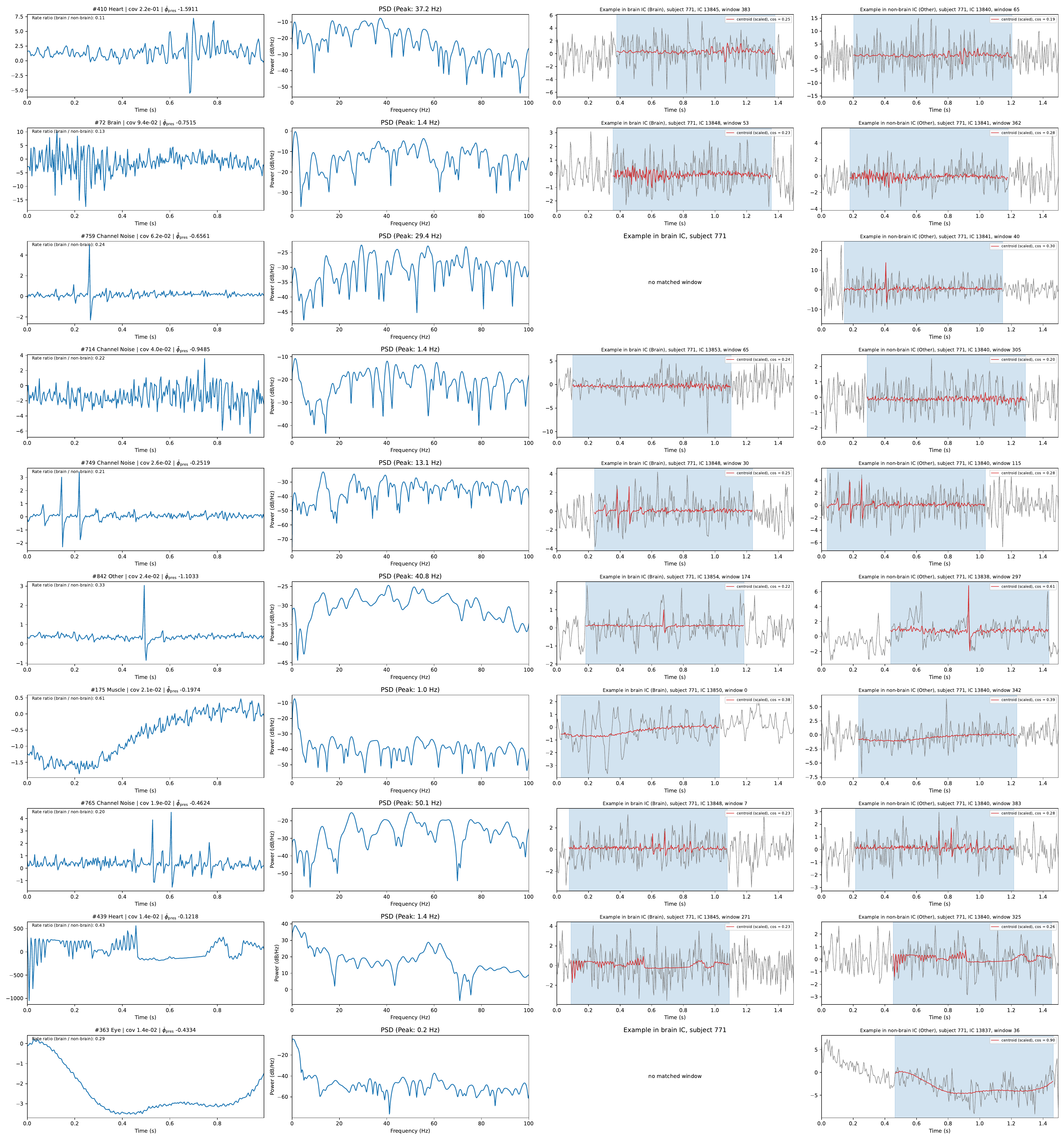}  
	\caption{Top-10 SHAP-negative  centroids for the Brain class (logistic regression, $l_\text{val}=50$~min, EPIC dataset). Layout as in \cref{fig:shap-positive}.}  
	\label{fig:shap-negative-logistic-epic-50min}  
\end{figure*}

\begin{figure*}[p]  
	\centering  
	\includegraphics[width=\textwidth]{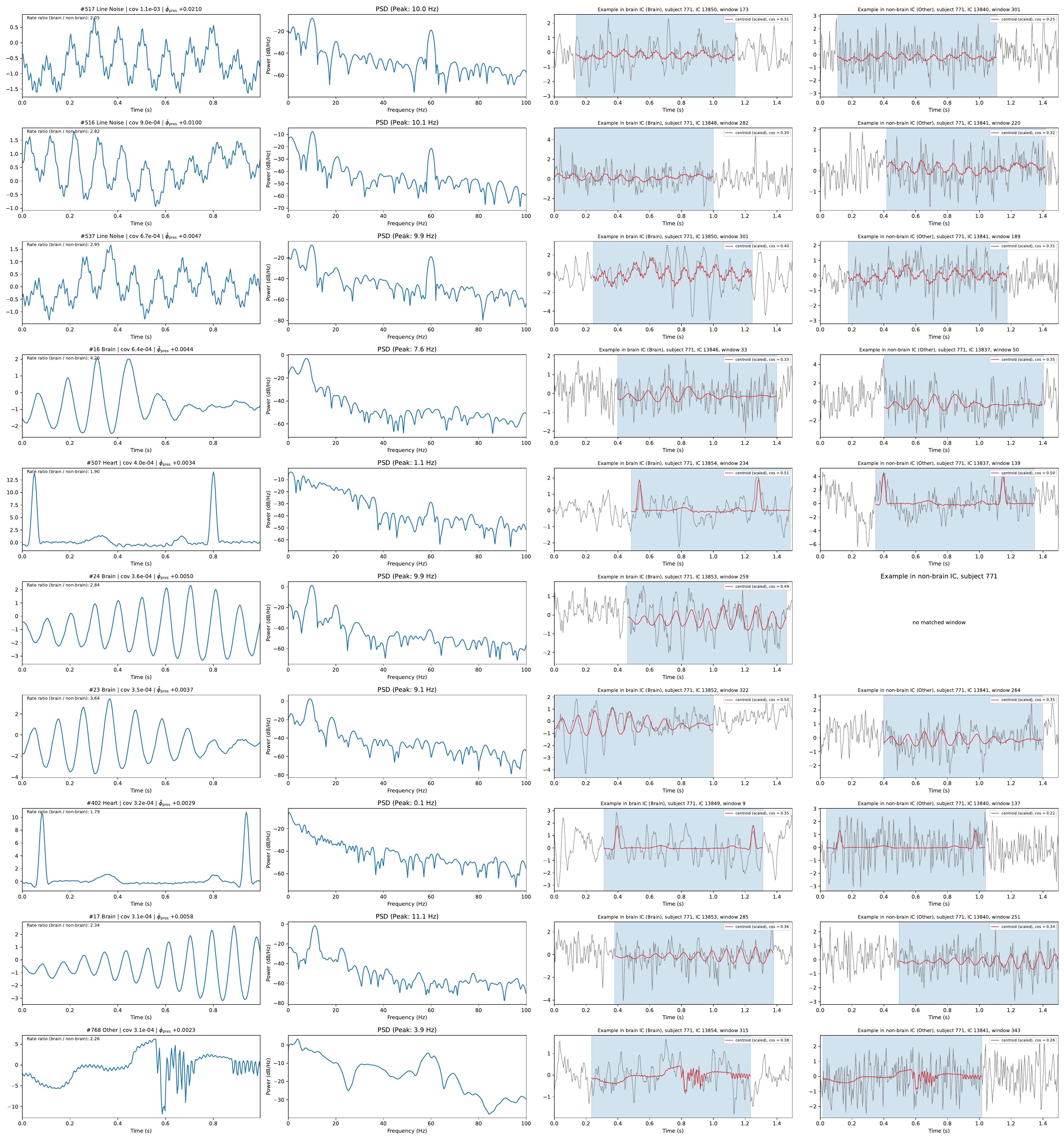}  
	\caption{Top-10 SHAP-positive centroids for the Brain class (random forest, $l_\text{val}=5$~min, EPIC dataset). Layout as in \cref{fig:shap-positive}.}  
	\label{fig:shap-positive-random_forest-epic}  
\end{figure*}

\begin{figure*}[p]  
	\centering  
	\includegraphics[width=\textwidth]{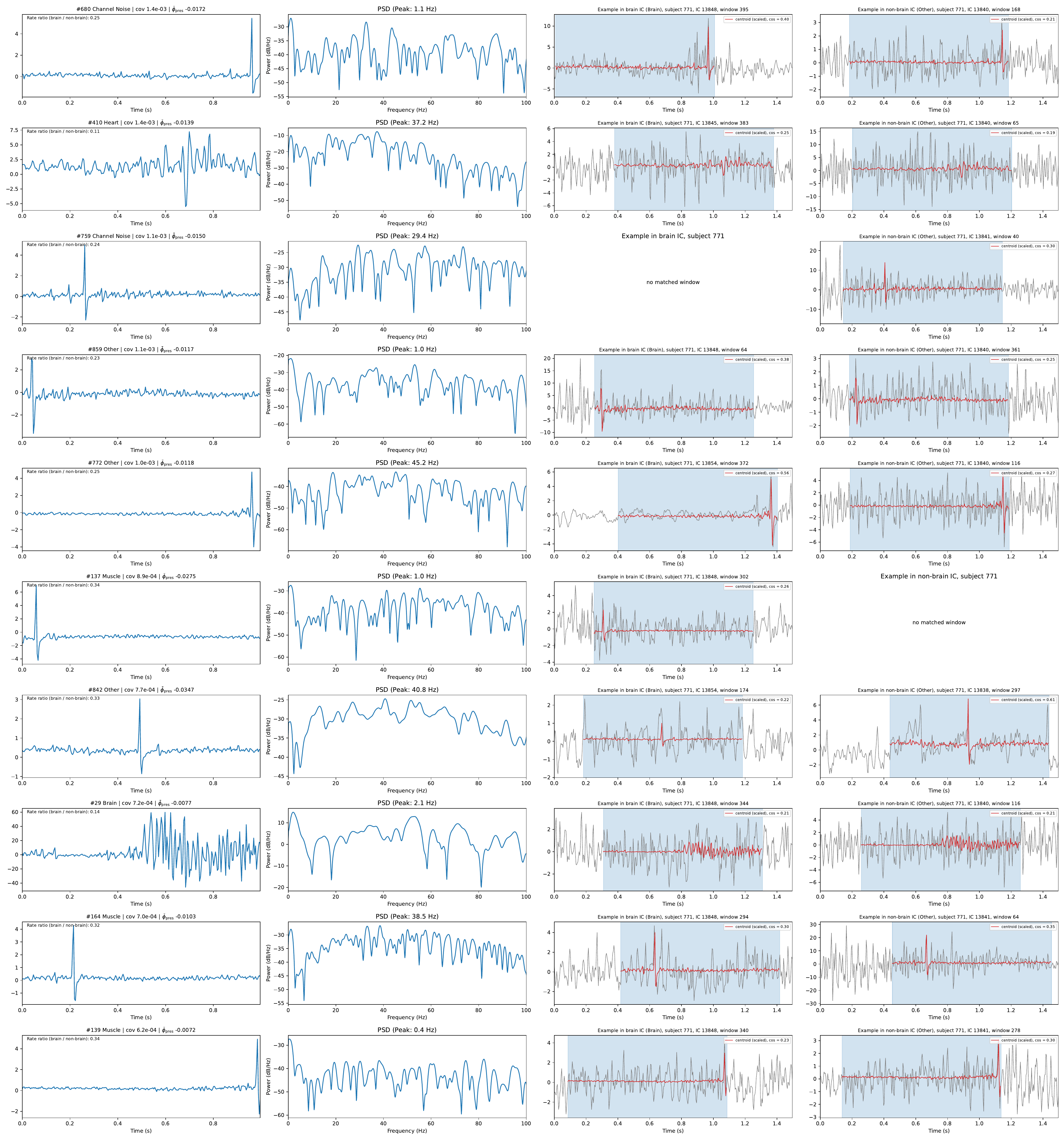}  
	\caption{Top-10 SHAP-negative  centroids for the Brain class (random forest, $l_\text{val}=5$~min, EPIC dataset). Layout as in \cref{fig:shap-positive}.}  
	\label{fig:shap-negative-random_forest-epic}  
\end{figure*}

\begin{figure*}[p]  
	\centering  
	\includegraphics[width=\textwidth]{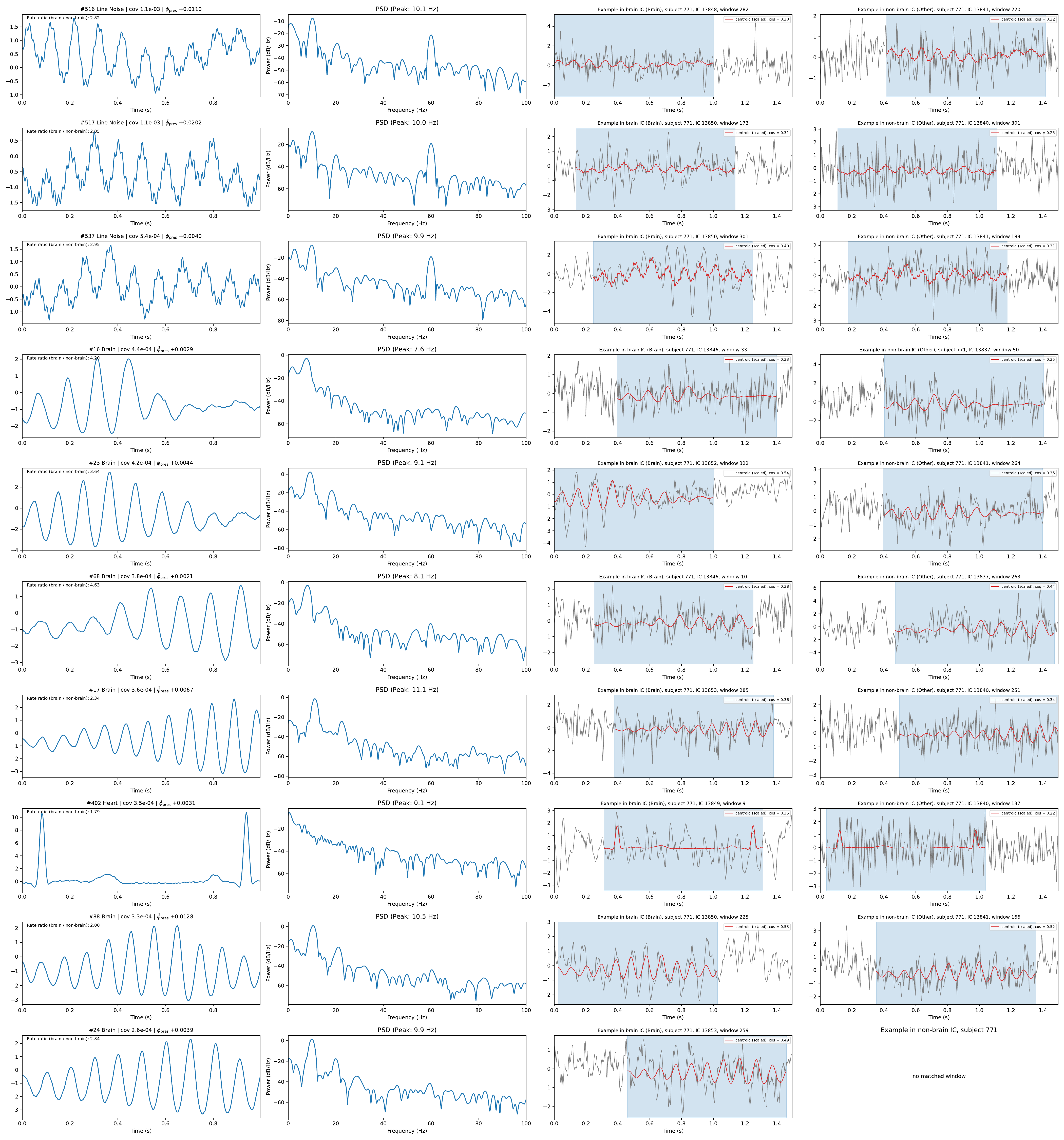}  
	\caption{Top-10 SHAP-positive centroids for the Brain class (random forest, $l_\text{val}=50$~min, EPIC dataset). Layout as in \cref{fig:shap-positive}.}  
	\label{fig:shap-positive-random_forest-epic-50min}  
\end{figure*}

\begin{figure*}[p]  
	\centering  
	\includegraphics[width=\textwidth]{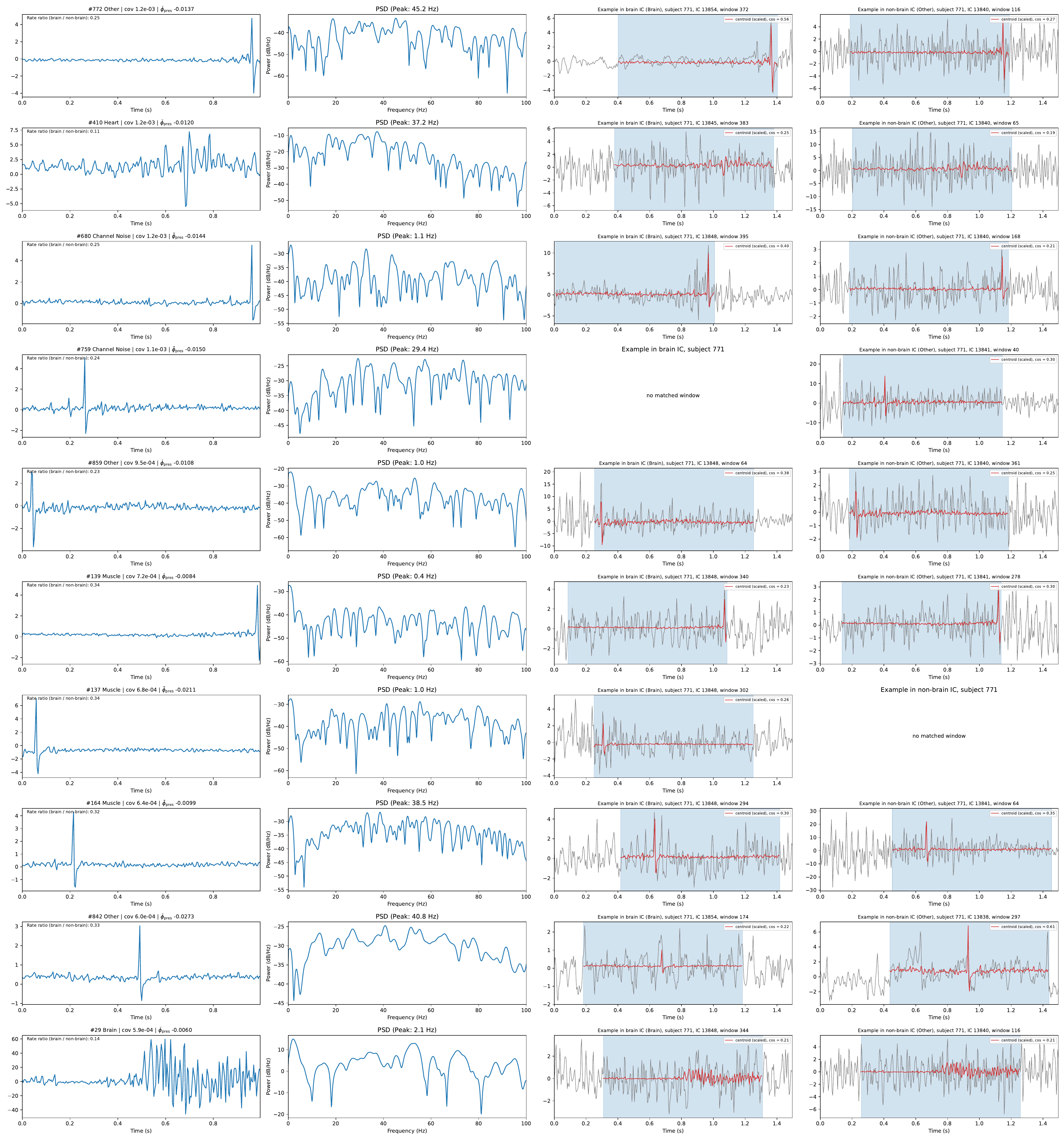}  
	\caption{Top-10 SHAP-negative  centroids for the Brain class (random forest, $l_\text{val}=50$~min, EPIC dataset). Layout as in \cref{fig:shap-positive}.}  
	\label{fig:shap-negative-random_forest-epic-50min}  
\end{figure*}

\end{document}